\documentclass{article}

\usepackage{pagesel}
\usepackage{iclr2027_conference,times}
\iclrfinalcopy   

\usepackage{amsmath,amssymb,amsthm}
\usepackage{mathtools} 
\usepackage{booktabs}
\usepackage{graphicx}
\usepackage{hyperref}
\usepackage{url}
\usepackage{pdflscape} 
\usepackage{float} 
\usepackage{adjustbox}

\usepackage{threeparttable}

\newtheorem{lemma}{Lemma}

\newtheorem{proposition}{Proposition}
\newtheorem*{lemma*}{Lemma}
\newtheorem*{proposition*}{Proposition}

\newcommand{\R}{\mathbb{R}}
\newcommand{\E}{\mathbb{E}}
\newcommand{\cvec}{\mathbf{c}}
\newcommand{\Rmat}{\mathbf{R}}
\newcommand{\ee}{\mathbf{e}}
\newcommand{\Rj}{R_s^2}
\newcommand{\ci}[3]{#1{\tiny\,[#2,\,#3]}}
\definecolor{MyOrange}{cmyk}{0.01,0.5,0.97,0}

\title{COFAT: Correlation-Aware Query Design for Controllable Generation}

\author{
\begin{minipage}{5.3in}
\centering
Mohammed Kamran$^{1,2}$,
Maria Bernathova$^{3}$,
Raoul Varga$^{4}$,
Zsuzsanna Bago-Horvath$^{5,6}$,
Yen Y. Tan$^{7}$,
Georg Langs$^{1,2}$,
Philipp Seeböck$^{1,2}$
\\[0.5em]
\footnotesize
$^{1}$ Computational Imaging Research Lab, Department of Biomedical Imaging and Image-guided Therapy,
Medical University of Vienna, Austria
\\
$^{2}$ Comprehensive Center for AI in Medicine, Medical University of Vienna, Austria
\\
$^{3}$ Breast Health Center, Privatklinik Döbling, Austria
\\
$^{4}$ Department of Biomedical Imaging and Image-guided Therapy,
Medical University of Vienna, Austria
\\
$^{5}$ Department of Pathology, Medical University of Vienna, Austria
\\
$^{6}$ Comprehensive Cancer Center, Medical University of Vienna, Austria
\\
$^{7}$ Department of Obstetrics and Gynecology, Medical University of Vienna, Austria
\\
\texttt{\{mohammed.kamran, philipp.seeboeck\}@meduniwien.ac.at}
\end{minipage}
}

\begin{document}
\maketitle
\begin{abstract}

Conditional generative models should not only produce realistic samples but also reliably follow the requests they are given. Evaluating this requires checking four things: whether the requested attribute combination is \emph{feasible}, whether the generated sample is \emph{obedient} to it, and whether it remains \emph{realistic} and \emph{novel}. Existing controllability evaluations score obedience, realism or novelty largely in isolation, and take feasibility for granted. The dominant query design, One-Factor-At-a-Time with non-swept attributes fixed at their marginal means (\textsc{ofat}-$\mu$), ignores dependence between attributes. On correlated attribute spaces it therefore issues requests that rarely or never occur in the data. Generators may then ignore the requested change, undermining the purpose of conditional generation. 
Our approach offers a new perspective by treating query design as part of controllability evaluation. We introduce a closed-form measure of query atypicality and \textsc{cofat}, a family of correlation-aware query designs that set non-swept attributes from their conditional rather than marginal distribution, within a framework that scores feasibility, obedience, realism and novelty jointly. For a synthetic generator that is perfectly obedient on feasible requests, switching from \textsc{ofat}-$\mu$ to \textsc{cofat} raises measured obedience from $0.15$ to $0.99$: the query, not the generator, can be the bottleneck. Across three tasks (lesion inpainting, lesion insertion, molecule generation) and against seven baseline designs, \textsc{cofat} raises obedience (e.g., $.19 \to .61$ for lesion intensity) and molecule validity ($0\% \to 59\%$), reduces copying of training samples
, and keeps realism comparable. As the target range of the swept attribute is unchanged, these gains come from removing atypical combinations, not from easing the target. In our experiments, the controllability gap between \textsc{ofat}-$\mu$ and \textsc{cofat} grows with the correlation
between attributes and disappears for independent attributes. The gap therefore stems from the
query, not the model, which argues for treating query design as a first-class component of
controllability evaluation.

\end{abstract}

\newcommand{\avec}{\mathbf{a}}
\newcommand{\Gmat}{\mathbf{G}}
\newcommand{\Mmat}{\mathbf{M}}
\newcommand{\xvec}{\mathbf{x}}

\section{Introduction}
\label{sec:intro}
Conditional generative models are increasingly used to produce samples with
specified properties: synthetic lesions of a given size, shape or texture for
data augmentation and reader studies
\citep{lefusion2025,na2024radiomicsfill,kim2025tsradiomics}, or molecules with
target physicochemical descriptors \citep{bagal2022molgpt}. Such a model is
only useful if it is \emph{controllable}. When a user asks for a smaller, smoother, or brighter lesion, the generated sample should reflect the requested change, appear realistic, and remain novel without copying training data. The standard way to measure controllability is one-factor-at-a-time 
(\textsc{ofat}): sweep one target attribute across a range of requested values, hold its companions (all other non-swept attributes) fixed, and check whether the generated samples follow the sweep~\citep{hamby1994, daniel1973,fisher1935}. 
A common instantiation fixes the companions at their 
training marginal mean~\citep{hamby1994} (\textsc{ofat}-$\mu$). This protocol is sensible when attributes are independent, but can fail if they are correlated \citep{saltelli2010,daniel1973}. Such correlations are common in real-world data: lesion brightness and contrast tend to increase together; heavy-atom count, molecular weight, and molar refractivity are strongly correlated and often nearly redundant.
Asking for a brighter lesion with average
contrast, or a larger molecule with average weight, therefore request
combinations that rarely or never occur in the training data
\citep{lim2020scaffold}.

This exposes two blind spots in current controllability evaluations.
First, query feasibility has not been treated as a first-class,
scored component of controllability evaluation alongside obedience and
realism. Instead, feasibility has been treated variously as an assumption
\citep{ajay2023conditional}, a limitation \citep{soiffer2026catastrophic},
a training objective \citep{kim2023deep}, or a post-hoc, per-sample trust
score that diagnoses outputs rather than the requests that produced them
\citep{demirel2026assessing}. Second, with the partial exception of \citep{demirel2026assessing},
existing evaluations largely isolate obedience, realism and novelty rather than assessing
them jointly. Recent studies quantify steerability
\citep{chang2026course} or LLM prompt sensitivity  \citep{errica2025what},
measuring concordance between generated outputs and a target goal vector
without verifying whether individual outputs are realistic. Dominant metrics such as Inception Score \citep{salimans2016improved}
and Fr\'echet Inception Distance \citep{heusel2017gans} measure similarity in image embedding space rather than attribute space, without providing an obedience assessment. While other works assess novelty \citep{alaa2022faithful,brown2019guacamol,polykovskiy2020moses}, they primarily focus on non-controllable generation settings. Consequently, neither line of evaluation
answers the central question: \textit{\textbf{did the model produce a
realistically novel sample that satisfies a feasible request?}}

\begin{figure}[t]
\begin{center}
\includegraphics[width=\textwidth]{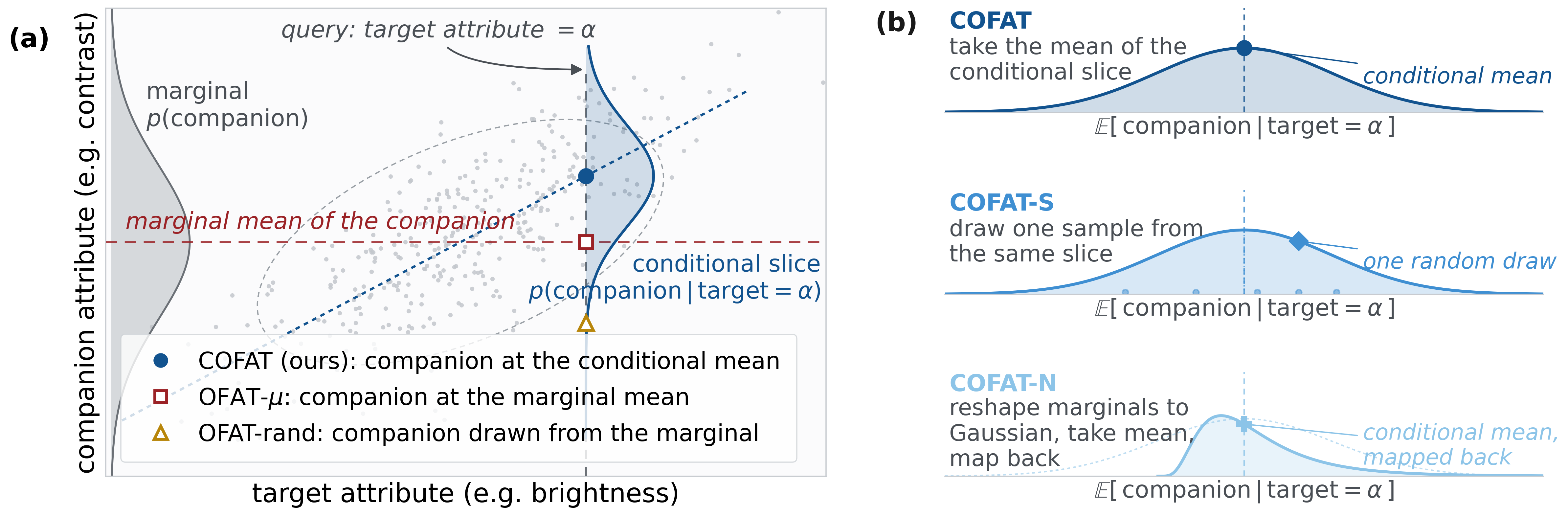}
\end{center}
\caption{\textbf{COFAT method overview.} 
A query to a conditional generative model selects one target attribute (e.g., brightness $=\alpha$, vertical dashed line) but must also specify the remaining companion attributes (e.g., contrast).
\textbf{(a)} OFAT-$\mu$ and OFAT-rand ignore the correlation and select unlikely attribute combinations, whereas COFAT selects the conditional mean.
\textbf{(b)} COFAT variants operate on the same conditional slice: COFAT uses its Gaussian mean, COFAT-S samples from it, and COFAT-N accounts for non-Gaussian marginals before taking the mean.}
\label{fig:teaser}
\end{figure}

We argue that a controllability evaluation should pose \emph{feasible}
requests, i.e., attribute combinations supported by the training
distribution, and score each response jointly for \emph{obedience}
(does it satisfy the request?), \emph{realism} (does it lie within
the neighborhood of the real-data distribution?) and \emph{novelty} (does it avoid copying training samples?).
%
%
Building on this idea, our contribution is threefold. 
\textbf{A controllability framework.} For each attribute, we work from its empirical distribution in the training data. A percentile sweep fixes a set of $L$ percentile levels of that attribute's training distribution and, at each level, queries the model for a response whose realized attribute value is intended to land at that percentile. We score every query–response pair on four properties: query feasibility, scored by the closed-form \emph{statistical atypicality} of the query (its distance from the training distribution) and a model-free support check; and response obedience, realism, and novelty, each computed from the same percentile-sweep protocol (Figure~\ref{fig:framework}). \textbf{Correlation-aware queries.} \textsc{cofat} sets companion attributes to their conditional mean given the swept-target; \textsc{cofat-s} samples from this conditional to preserve diversity; \textsc{cofat-n} extends both to non-Gaussian marginals (Figure~\ref{fig:teaser}). Because \textsc{cofat} asks for the most typical companions, it tests controllability on
\emph{typical} requests; we complement it with a test on rare but real requests. \textsc{cofat} complements rather than replaces \textsc{ofat}: \textsc{ofat} asks whether the
output follows $s$ when everything else is held fixed, as counterfactual and fairness audits
require, whereas \textsc{cofat} asks whether it follows $s$ when the companions change as in real
data, as benchmarking controllability requires.
\textbf{Evidence that query design drives measured controllability.} With a synthetic generator of known obedience, changing only the query moves measured obedience from $0.15$ to $0.99$. Across three tasks 
and against seven baseline designs, \textsc{cofat} raises obedience 
, improves novelty of training samples, and keeps realism comparable.


\section{Related work}
\label{sec:related}

\textbf{Query Design for Controllability.}
One-Factor-at-a-Time (\textsc{ofat}) evaluation varies a target attribute across a range of values while holding companion non-target attributes fixed, and checks that generated responses follow the sweep~\citep{hamby1994}. Despite well-known limitations under correlated inputs~\citep{saltelli2010,daniel1973}, it has become a common evaluation strategy in conditional generative modeling~\citep{interfacegan2020, lim2018cvae, kim2025tsradiomics}, applied to latent semantic directions in image synthesis~\citep{interfacegan2020} and property-conditioned molecular generation~\citep{lim2018cvae} alike. As the target attribute is set, query design is determined by how it chooses the companion attributes. These designs fall into two groups. \emph{Independent} designs (mean, median, random draws, factor fixing) set companions without regard to the target; under correlation they produce queries outside the multivariate training envelope~\citep{saltelli2010,czitrom1999}. This failure is also seen in deep generative models, where correlated factors cannot be manipulated independently~\citep{trauble2021}. This failure is also seen in deep generative models, where correlated factors cannot be manipulated independently~\citep{trauble2021}. For example, \citet{lim2018cvae} sweep LogP while holding four other molecular properties fixed, and report that high LogP values cannot be reached, attributing this to correlations between the properties. 
\emph{Data-anchored} designs (clustering~\citep{lefusion2025}, nearest-neighbour retrieval~\citep{blattmann2022}, or real training subjects~\citep{kim2025tsradiomics}) are feasible by construction, but can only request already existing attribute combinations, restricting swept-able target values and inviting copying. \textsc{cofat} combines the strengths of both: it conditions the companions on the target, but in closed form, so any target value can be requested.  Conditioning on the target to avoid extrapolation is established in model explanation, for example in conditional alternatives to partial-dependence plots~\citep{apley2020} and dependence-aware Shapley values~\citep{aas2021}. We bring it to controllability evaluation and, in addition, score query feasibility explicitly.

\textbf{Obedience.} Prior work measures response to changed conditions via steerability~\citep{chang2026course}, prompt sensitivity~\citep{errica2025what}, or Pearson/Spearman correlation~\citep{kim2025tsradiomics}. These metrics detect whether outputs change, but not whether they match the request. Mean Absolute Error~(MAE), used in property-conditioned generation~\citep{hoogeboom2022edm,xu2023geoldm}, measures mismatch directly but collapses distinct failures into a single number. For requested values $c = [1,3,5]$, a generator that delivers half the requested change, $[0.5, 1.5, 2.5]$, and one with a constant offset, $[-0.5, 1.5, 3.5]$, both have MAE $= 1.5$ and a correlation of $1$. In contrast, we propose to decompose obedience into slope, bias, and the concordance correlation coefficient (CCC)~\citep{lin1989}, separating such failures (Section~\ref{sec:framework}). \\
%
\textbf{Realism.} Inception Score (IS)~\citep{salimans2016improved}, Fr\'echet Inception Distance (FID)~\citep{heusel2017gans}, and its conditional extension~\citep{devries2019} summarize a whole sample set in one scalar and cannot be paired with per-sample obedience. Per-sample alternatives exist in image-feature space~\citep{kynkaanniemi2019,naeem2020}, and \citet{kim2025tsradiomics} assess the image-level realism of individual lesions. All of these measure appearance; none checks whether a sample's attributes form a combination observed in real data. The Mahalanobis distance is a standard per-sample out-of-distribution score~\citep{lee2018}, and \citet{demirel2026assessing} use it to assess the trustworthiness of generated samples. We apply it in attribute space, to both queries and responses as a measure of query atypicality and attribute-space realism. \\
%
\textbf{Novelty.} A realistic sample may simply be a copy: diffusion models memorize training data~\citep{carlini2023extracting,somepalli2023diffusion,stein2023}, including medical settings~\citep{akbar2023beware,dar2024investigating, dar2025unconditional}. Molecular benchmarks such as GuacaMol~\citep{brown2019guacamol} and MOSES~\citep{polykovskiy2020moses} report novelty as the fraction of generated molecules absent from the training set, and \citep{alaa2022faithful} measure per-sample authenticity via nearest-neighbour distances. These works evaluate largely unconditional generation and treat copying as a property of the generator. We measure novelty per sample under conditional queries and show that copying also depends on the query design.


\providecommand{\R}{\mathbb{R}}
\providecommand{\E}{\mathbb{E}}
\providecommand{\cvec}{\mathbf{c}}
\providecommand{\zvec}{\mathbf{z}}
\providecommand{\Rmat}{\mathbf{R}}
\providecommand{\Zmat}{\mathbf{Z}}
\providecommand{\ee}{\mathbf{e}}
\providecommand{\bvec}{\mathbf{b}}
\providecommand{\Cmat}{\mathbf{C}}
\providecommand{\Qmat}{\mathbf{Q}}
\providecommand{\Sig}{\boldsymbol{\Sigma}}
\providecommand{\Rj}{R_s^2}
\providecommand{\rcond}{\rho_{\mathrm{cond}}}

\makeatletter
\@ifundefined{c@definition}{\newtheorem{definition}{Definition}}{}
\@ifundefined{c@lemma}{\newtheorem{lemma}{Lemma}}{}
\@ifundefined{c@proposition}{\newtheorem{proposition}{Proposition}}{}
\@ifundefined{c@corollary}{\newtheorem{corollary}{Corollary}}{}
\makeatother

\providecommand{\cvec}{\mathbf{c}}
\providecommand{\avec}{\mathbf{a}}
\providecommand{\zvec}{\mathbf{z}}
\providecommand{\yvec}{\mathbf{y}}
\providecommand{\xvec}{\mathbf{x}}
\providecommand{\bvec}{\mathbf{b}}
\providecommand{\ee}{\mathbf{e}}
\providecommand{\Rmat}{\mathbf{R}}
\providecommand{\Cmat}{\mathbf{C}}
\providecommand{\Gmat}{\mathbf{G}}
\providecommand{\Mmat}{\mathbf{M}}
\providecommand{\Sig}{\boldsymbol{\Sigma}}
\providecommand{\E}{\mathbb{E}}
\providecommand{\rcond}{\rho_{\mathrm{cond}}}
\section{Method}
\label{sec:method}

A controllability evaluation provides a conditional generator $g$ with an input $\xvec$ and a query $\cvec\in\mathbb{R}^d$ specifying the requested attribute values, and obtains a response
$\yvec\sim g(\cdot\mid\xvec,\cvec)$. We re-extract the same $d$ attributes from $\yvec$, obtaining the realized attributes $\avec\in\mathbb{R}^d$, which we compare directly with the requested attributes $\cvec$. We score the query for \emph{feasibility} and the response for \emph{obedience}, \emph{realism}, and \emph{novelty}. Section~\ref{sec:query-feasibility} shows that feasibility is decided by the query design and why \textsc{ofat}-$\mu$ fails under correlated attributes, Section~\ref{sec:cofat-correlation} introduces \textsc{cofat} and its variants, and Section~\ref{sec:framework} defines the metrics.

\begin{figure}[t]
  \centering
  \includegraphics[width=\textwidth]{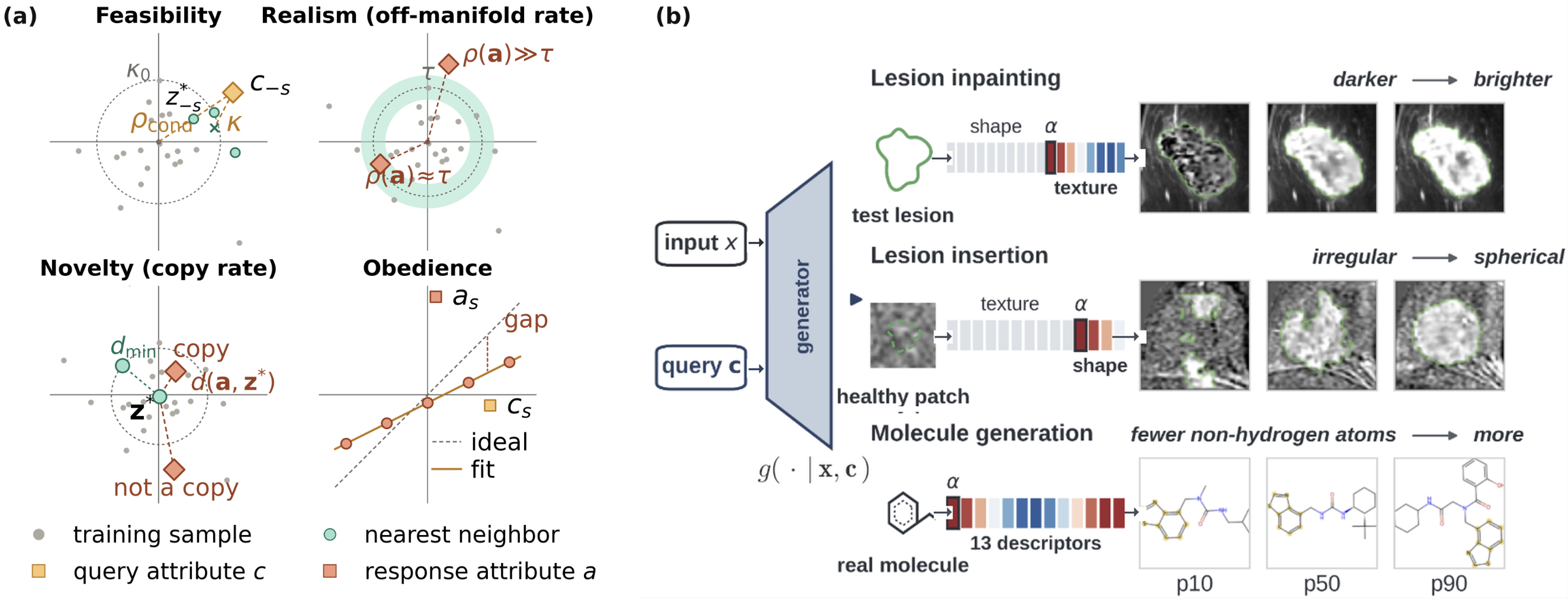}
\caption{\textbf{Overview of controllability framework and experiments.} (a) Controllability framework: We evaluate query feasibility and response obedience, realism and novelty. (b) Experiments: we fix lesion shape and sweep texture (image \textit{lesion inpainting}), fix texture and sweep shape (image \textit{lesion insertion}), and sweep 13 molecule descriptors (\textit{molecule generation}).}
  \label{fig:framework}
\end{figure}

\subsection{Query design and feasibility}
\label{sec:query-feasibility}

\paragraph{Queries.}
$\cvec\in\mathbb{R}^d$ is the attribute vector of a \textit{query}. A sweep varies one \emph{target} attribute, indexed by $s$, at requested value $c_s=\alpha$, while the query design chooses the remaining \emph{companions} $\cvec_{-s}\in\mathbb{R}^{d-1}$.
All attributes are $z$-scored on the training set; $\Rmat\succ 0$ is their correlation matrix.
Ordering $s$ first, 
$\Rmat=\bigl[\begin{smallmatrix}1&\bvec^\top\\ \bvec&\Qmat\end{smallmatrix}\bigr]$, with $1$ as the self-correlation of $c_s$, vector $\bvec\in\mathbb{R}^{d-1}$ holds the correlations of $c_s$ with its companions, and the matrix $\Qmat\in\mathbb{R}^{(d-1)\times(d-1)}$ the correlations among the companions.
Analogous to \citep{draper1998applied}, the \emph{redundancy} of $c_s$ is its variance explained by companion attributes:
\begin{equation}
  R_{c_s}^2
  = 1-\frac{\operatorname{Var}(c_s\mid\cvec_{-s})}{\operatorname{Var}(c_s)}
  = 1-\frac{1}{[\Rmat^{-1}]_{{c_s}{c_s}}}.
\label{eq:partition}
\end{equation}

\paragraph{Statistical atypicality.}
We quantify a query's distance relative to the training distribution by its
Mahalanobis radius, which we refer to as its \emph{statistical atypicality}:
\begin{equation}
\rho(\cvec)=\sqrt{\cvec^\top\Rmat^{-1}\cvec}\
\label{eq:rho-main}
\end{equation}

With the target fixed at $c_s=\alpha$, designs differ only in their companions
$\cvec_{-s}$. We therefore separate the fixed target contribution from the
additional atypicality induced by the chosen companions. A low $\rho$ does not prove a combination possible, nor a high $\rho$ impossible.

\begin{lemma}[Exact split]
\label{lem:split}
Let $\Sig=\Qmat-\bvec\bvec^\top$. For any query with $c_s=\alpha$, squared radius splits as
\begin{equation}
\rho^2(\cvec)=\underbrace{\alpha^2}_{\text{fixed request}}
+\underbrace{(\cvec_{-s}-\alpha\bvec)^\top\Sig^{-1}(\cvec_{-s}-\alpha\bvec)}
_{\rcond^2(\cvec):\ \text{added by the query design}}.
\label{eq:split-main}
\end{equation}
\end{lemma}
We define the
\emph{conditional atypicality} of a query as $\rcond(\cvec)=\sqrt{\rcond^2(\cvec)}$,
the radius of how far its companions $\cvec_{-s}$ lie from the training distribution. See the proof in Appendix~\ref{app:proof-split}. 

\paragraph{OFAT-$\mu$ queries are atypical under correlated attributes.} Standard controllability evaluation (OFAT-$\mu$) freezes companion attributes at their marginal means. After standardization, these means are zero, yielding the query vector $\cvec^{\textsc{ofat}}$. Substituting $\cvec_{-s}=\mathbf{0}$ (all companions set to zero) into Eq.~\eqref{eq:split-main} gives the query and its conditional atypicality in closed form:
\begin{equation}
\cvec^{\textsc{ofat}}=(\alpha,\mathbf 0)=\alpha\ee_s,
\qquad
\rcond(\cvec^{\textsc{ofat}})=|\alpha|\,\frac{R_s}{\sqrt{1-R_s^2}}.
\label{eq:ofat-main}
\end{equation}

where $\ee_s$ is the unit vector for attribute $s$. This shows that OFAT-$\mu$ queries become highly atypical when attributes are correlated ($R_s^2\to1$). See the proof in Appendix~\ref{app:proof-ofat}. 


\subsection{{COFAT}: a correlation-aware query family}
\label{sec:cofat-correlation}

\paragraph{\textsc{cofat}.}
Instead of the marginal mean, \textsc{cofat} sets each companion to its conditional mean (Figure~\ref{fig:teaser}). 

\begin{proposition}[Least atypical query]
\label{prop:optimal-main}
For fixed $c_s=\alpha$, $\rcond$ is uniquely minimized by
\begin{equation}
\cvec^{\textsc{cofat}}=\alpha\,\Rmat_{\cdot s}=(\alpha,\ \alpha\bvec),
\qquad \rcond=0,\qquad \rho=|\alpha|.
\label{eq:cofat-main-2}
\end{equation}
\end{proposition}
The second term of Eq.~\eqref{eq:split-main} is a positive-definite quadratic form,
which is zero if and only if $\cvec_{-s}=\alpha\bvec$. Under linear conditional
expectations (e.g.\ Gaussian attributes), $\alpha\bvec=\E[\cvec_{-s}\mid c_s=\alpha]$, so the companions take the values they typically have when attribute $s$ equals $\alpha$. When $s$ is independent of its companions, $\Rmat_{\cdot s}=\ee_s$ (the basis vector) thereby exactly reducing \textsc{cofat} to \textsc{ofat}.

\paragraph{\textsc{cofat-s} (Stochastic).}
\textsc{cofat} always asks for the most typical companions. \textsc{cofat-s} instead samples them from the full conditional distribution $\cvec_{-s}=\alpha\bvec+\boldsymbol{\varepsilon}$, with $\boldsymbol{\varepsilon}\sim\mathcal N(\mathbf 0,\Sig)$.

\paragraph{\textsc{cofat-n} (Non-Gaussian Attributes).}
\textsc{cofat}'s guarantee (Prop.~\ref{prop:optimal-main}) holds for any distribution with respect to $\rho$ (proof in Appendix~\ref{app:proof-distribution-free}); its conditional-mean interpretation, however, requires linear conditional expectations, which follows from joint Gaussianity, not separate Gaussian marginals alone. Skewed or bounded attributes violate this. \textsc{cofat-n} ($\rcond>0$) relaxes it via a Gaussian copula (proof in Appendix~\ref{app:proof-cofat-n}).

\paragraph{When is a typical request also possible?}
Proposition~\ref{prop:optimal-main} makes \textsc{cofat} the least \emph{atypical} request, not
necessarily one that real data contain. A large $\rho$ always implies rarity, but a small $\rho$
implies a likely request only if (A1) conditional expectations are linear, (A2) the data form a
single unimodal cloud, and (A3) $\Rmat$ is well estimated (Appendix~\ref{app:typical-possible}).
If, e.g., lesions form two subtypes, \textsc{cofat} can request values between them; hence we also
check empirical support.


\subsection{Controllability framework}
\label{sec:framework}
Controllability is evaluated along four axes: \emph{feasibility} depends on the queries alone and evaluates whether the requested configuration is compatible with the data distribution; \emph{obedience} compares requested and realized attributes ($\cvec$ vs. $\avec$); \emph{realism} evaluates whether the sample remains on-manifold; and \emph{novelty} assesses whether training samples are copied (Figure~\ref{fig:framework}). 
For each test case, every target attribute $s$ is swept over $L$ training percentiles ($p_{10},\dots,p_{90}$), and each sweep is scored.

\paragraph{Feasibility metrics.} We report \emph{statistical atypicality} $\bar{\rho}$ (Eq.~\ref{eq:rho-main}) and \emph{conditional atypicality} $\bar{\rho}_c$, averaged over all sweep levels for query $c$. Although it measures deviation from the training distribution, it is circular for COFAT which minimizes $\rcond$ by construction (Eq.~\ref{eq:cofat-main-2}).
We therefore additionally report \emph{conditional anomaly rate}, an independent check of empirical support. Let $\zvec$ denote the attributes of a real training sample. For each sweep level $l$, let $\kappa$ be the average normalized distance between the query's companions $c_{-s}$ and those of its $k$ nearest training vectors $z_{-s}^{*}$:
\begin{equation}
\kappa^{(l)} =
\frac{\|\cvec_{-s}-\zvec_{-s}^{*}\|}{\sigma},
\qquad
\mathrm{An.}\% =
\frac{100}{L}\sum_{l=1}^{L}
\mathbf{1}\!\left[\kappa^{(l)}>\kappa_0\right],
\label{eq:conditional-anomaly}
\end{equation}
$\sigma$ being the typical spread of the real training data and $\kappa_0$ a threshold. An.\% (conditional anomaly rate) is the percentage of sweep levels whose companions have no nearby real counterpart (ideal 0). 


\paragraph{Obedience metrics.}
Obedience is computed separately for each target attribute $s$, averaged across all levels, over all pairs $(\cvec_s,\avec_s)$: 
\begin{equation}
\mathrm{slope_s}=\frac{\mathrm{Cov}(c_s,a_s)}{\mathrm{Var}(c_s)},\quad
\mathrm{bias_s}=\bar a_s-\mathrm{slope}\bar c_s,\quad
\mathrm{CCC_s}=\frac{2\,\mathrm{Cov}(c_s,a_s)}{\mathrm{Var}(c_s)+\mathrm{Var}(a_s)+(\bar c_s-\bar a_s)^2}.
\label{eq:met-slope}
\end{equation}
with bars denoting the mean across percentile levels. \textit{Slope} is the fraction of the requested change that is delivered (ideal $1$), \textit{bias} captures constant offset (ideal $0$), and \textit{CCC}~\citep{lin1989} the overall agreement in correlation, scale, and location (ideal $1$). For the example in Section~\ref{sec:related}: 
slope=$0.5/1$, bias=$0/-1.5$, and CCC=$0.55/0.78$, separating the scale from the offset failure. 


\emph{Companion drift} is the mean absolute error on the companions: 
$\mathrm{drift}=\frac{1}{(d-1)L}\sum_{l} |a_{-s}^{(l)}-c_{-s}^{(l)}|$ (ideal $0$). It flags designs that deliver the target response by erroneously disturbing its companions.

\paragraph{Realism metrics.} 
\emph{Off-manifold rate.} A response $\avec$ is off-manifold in attribute space if its Mahalanobis radius $\rho(\avec)$ (Eq.~\ref{eq:rho-main}) deviates by more than $\delta$ from $\tau$, a fixed high-percentile of the training radii:
\begin{equation}
\text{off-M.}\%=\frac{100}{N}\sum_{i=1}^{N}\mathbf 1\!\left[\,\bigl|\rho(\avec^{(i)})-\tau\bigr|>\delta\right].
\label{eq:met-off}
\end{equation}
Radii above $\tau+\delta$ indicate rare or implausible samples; radii below $\tau-\delta$, overly typical ones. For a 2-sided metric to remain valid at high-percentile, we choose sufficiently larger delta to reflect substantial deviations rather than small fluctuations.


\emph{Appearance realism (image space).}
Following~\citep{kynkaanniemi2019}, we embed each response image $f(y)$ and count it as realistic if it falls inside the union of spheres around real training embeddings, each reaching
its $k$-th nearest real neighbour. $P_{\mathrm{app}}$ is the fraction of realistic responses (higher is better).

\emph{Validity (molecules).}
The percentage of generated molecules that are chemically well-formed; a molecule failing this check cannot be realistic. We report it at the extreme sweep levels, where designs are most likely to break. The validity of $N$ generated samples $y$ is defined as $\mathrm{valid}\%=\frac{100}{N}\sum_{i=1}^{N}\mathbf 1\!\left[y^i\in\mathcal V\right]$, with $\mathcal V$ the set of samples that satisfy a domain-specific check.

\paragraph{Novelty metric.}
We measure the \emph{copy rate} \citep{alaa2022faithful} in attribute space. For a response attribute vector $a$, let $\zvec^\ast$ be its nearest training sample and $d(.,.)$ the distance between samples. The response is a likely copy if it lies closer to $\zvec^\ast$ than any other training sample does. $\mathrm{copy}\%$ is the fraction of such samples. The reference is the rate of held-out real data; rates above it indicate copying.


%
%
\section{Experimental Setup}

\textbf{Query designs.}
Each target attribute $s$ is swept over $L$ training percentiles, and a query design sets the companions $\cvec_{-s}$; all designs request
$c_s=\alpha$ unless stated otherwise. We compare \textsc{cofat}, \textsc{cofat-s}, and \textsc{cofat-n} (Sec.~\ref{sec:cofat-correlation}) against seven baseline designs in three groups (Details in Appendix~\ref{app:baselines}.
\emph{Independent designs} fix the companions at their marginal means (\textsc{ofat}-$\mu$~\citep{hamby1994}) or medians (\textsc{ofat-med}~\citep{small1990}), or draw them independently from $\mathcal N(0,1)$ (\textsc{ofat-rand}~\citep{morris1991}). \emph{Data-anchored designs} copy the $k$-means centroid ($k{=}3$) nearest to $\alpha$ (\textsc{k-means}~\citep{lefusion2025}) or average the five training samples nearest to $\alpha$ (\textsc{knn}~\citep{blattmann2022}), re-selected at every level. \emph{Factor-fixing and negative-control designs} freeze the other evaluated attributes at $0$ and set the remaining companions to their conditional mean (\textsc{freeze}~\citep{saltelli2008global}), or set the companions to their conditional mean $\alpha\bvec$ while muting the target, $c_s{=}0$ (\textsc{drop-}$c_s$~\citep{lipsitch2010}); the latter tests specificity i.e, whether obedience stems from the target itself or from its companions. The designs also differ in what they need to build a request: \textsc{cofat} needs only the
$d\times d$ correlation matrix, so its cost grows with the number of attributes $d$ but not with
the number of training samples $N$, whereas \textsc{knn} and \textsc{cofat-n} search all $N$
training samples for every request and \textsc{k-means} needs a one-time clustering step
(Appendix~\ref{app:cost}).


\textbf{Metric settings.}
For the anomaly rate we use $k{=}50$ neighbours and set $\kappa_0$ to the 95th percentile of $\kappa$ over real training samples. The off-manifold rate uses $\tau{=}95$, so real data scores $5\%$; rates within $[2.5,7.5]\%$ pass the realism gate. $P_{\mathrm{app}}$ uses DINOv2 ViT-B/14~\citep{oquab2023dinov2} embeddings at $224{\times}224$ with $k{=}3$; real test lesions score $0.68$. The copy rate uses Euclidean distance on the 34 radiomic features for lesion textures (real-data reference $28.4\%$), 4 shape descriptors for lesion shapes (real-data reference $0\%$)  and one minus the Tanimoto similarity of Morgan fingerprints (radius 2, 2048 bits)~\citep{rogers2010} for molecules (reference $46.7\%$).

\textbf{Experiment A: appearance via lesion inpainting.} 
\emph{Can the model change a lesion's texture while keeping its shape?} 
MAMA-MIA~\citep{garrucho2025} provides DCE-MRI breast cancer cases from four sites with patient-wise train/test splits ($1{,}080/300$), from which we extract $64{\times}64{\times}32$ lesion patches, masks, and 34 radiomic features. A rectified-flow model based on the MAISI 3D backbone~\citep{maisi2024} is trained on the training split, conditioned via FiLM on all [$d{=}34$] features. At test time, each test mask (i.e. shape) is kept fixed while its interior is repainted, sweeping \texttt{fo\_mean} over $L{=}5$ levels ($p_{10},p_{25},p_{50},p_{75},p_{90}$) with guidance $\gamma{=}8$ ($300$ lesions $\times\,5$ levels). Since \texttt{fo\_mean} is nearly redundant with the other features ($R_s^2{=}0.9998$), this is the hardest setting for \textsc{ofat}. Results for \texttt{fo\_mean} in Table~\ref{tab:radiomics-main-v2}. Results for \texttt{glcm\_contrast} and \texttt{glrlm\_SRE} are in Appendix Table~\ref{tab:radiomics-glcm-v2} and Table~\ref{tab:radiomics-sre-v2} respectively.

\textbf{Experiment B: shape via lesion insertion.}
\emph{Can the model alter a lesion’s geometry while preserving its texture features?} A signed-distance-field model with the same conditioning is trained on MAMA-MIA with four shape features ($d{=}4$: \texttt{sphericity}, \texttt{elongation}, \texttt{flatness}, \texttt{irregularity}; $R_s^2{=}0.55$--$0.88$). At test time, we fix lesion volume, centroid and texture features, sweep each shape feature over $L{=}5$ levels with $\gamma{=}1$, and insert the lesions into lesion-free $64{\times}64{\times}32$ patches from $100$ healthy patients of an internal breast MRI cohort ($100$ hosts $\times\,5$ levels). We additionally report companion drift. Results for \texttt{sphericity} are in Table~\ref{tab:shape-main-v2}, and for \texttt{elongation}, \texttt{flatness} and \texttt{irregularity} in Appendix Tables~\ref{tab:shape-elong-v2}, \ref{tab:shape-flat-v2} and~\ref{tab:shape-irreg-v2}.

\textbf{Experiment C: molecular generation.}
\emph{Can the model control physicochemical descriptors while producing valid, novel molecules?} We use ZINC-250k~\citep{gomez2018automatic} (train/val $94{,}513/5{,}000$), representing each molecule by its SMILES~\citep{weininger1988} and 13 $z$-scored RDKit descriptors ($d{=}13$). A causal transformer~\citep{vaswani2017} generates SMILES autoregressively, conditioned via FiLM on the descriptors. In the \textit{free sweep}, \texttt{HeavyAtoms} is swept over $L{=}5$ levels with $\gamma{=}1$ and $500$ molecules per level. In the \emph{scaffold-anchored sweep}, the Bemis--Murcko scaffold~\citep{bemis1996} of a held-out molecule is fixed as prefix while \texttt{HeavyAtoms}, \texttt{BertzCT}, and \texttt{MolMR} are swept. Levels with fewer than $10$ valid molecules are excluded from the obedience fit. \textit{Free sweep} results reported on most redundant feature \texttt{HeavyAtoms}~\ref{tab:mol-arm1-v2}, while for BertzCT and MolMR in Appendix Tables~\ref{tab:mol-bertz-v2} and ~\ref{tab:mol-molmr-v2} respectively. \textit{Scaffold sweep} in Appendix Tables~\ref{tab:app-molecules-arm2}.

\textbf{Experiment D: synthetic sanity check.}
\emph{Is low measured obedience a property of the generator or of the query?} We simulate a generator that obeys every request, but only along directions supported by the data: For a generator with perfect obedience ($g=I$) and realism strength $\eta{=}0.05$, this returns $\avec=\Mmat\cvec$ with $\Mmat=\Rmat(\Rmat+\eta\mathbf I)^{-1}$, which reproduces requests along high-variance directions of $\Rmat$ and shrinks them along unsupported ones. We build $\Rmat(\omega)$ for $d{=}20$ attributes from a fixed loading matrix with three latent factors, interpolating from independent ($\omega{=}0$) to nearly redundant attributes ($\omega\to1$), and compare the slope under \textsc{ofat}-$\mu$ and \textsc{cofat}, averaged over all targets. Details in Appendix ~\ref{app:synthetic-derivation}.


\section{Results and Discussion}
\label{sec:results_and_discussion}

\begin{figure}[t]
\begin{center}
\includegraphics[width=\textwidth]{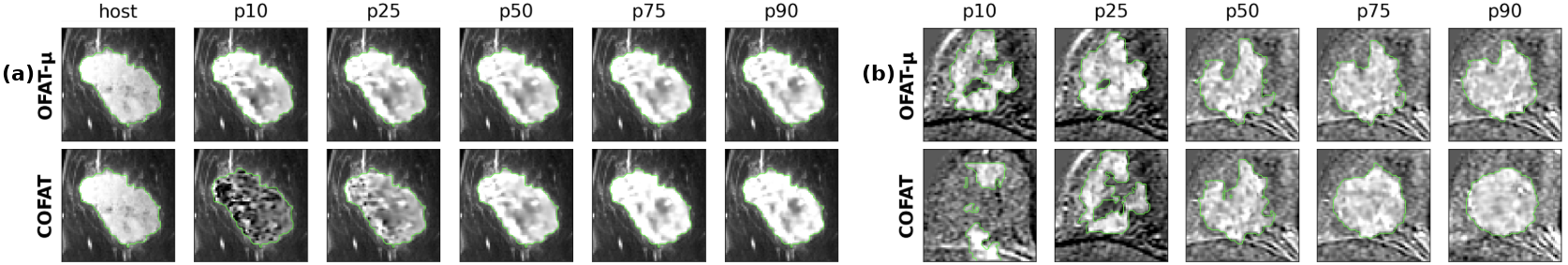}
\end{center}
\caption{Qualitative results. (a) Appearance control: 3D-lesion inpainting within a fixed test mask, sweeping \textit{fo\_mean}. 
(b) Shape control: 3D-lesion insertion into a fixed healthy breast MRI patch, sweeping \textit{sphericity}.} 
\label{fig:qual-mean-shape}
\end{figure}

\textbf{A: Appearance.}
\textit{Feasibility.} Because \textit{fo\_mean} is nearly redundant, \textsc{ofat}-$\mu$ requests are $79\times$ farther from the data than \textsc{cofat}'s ($\bar\rho{=}62.8$ vs.\ $0.8$; Table~\ref{tab:radiomics-main-v2}), and \textsc{ofat-rand} farther still ($190.1$). The model-free anomaly check agrees: \textsc{cofat}'s companions have a real counterpart at every level (An.\ $0\%$), whereas \textsc{ofat}-$\mu$ and \textsc{ofat-med} lack one at $20\%$ of levels and \textsc{ofat-rand} at $80\%$. \textsc{cofat-s} is instructive: its draws are typical under the Gaussian model ($\bar\rho_c{=}5.1$, the 52nd percentile of real lesions), yet $80\%$ lack empirical support, so sampling the Gaussian conditional is unreliable even where its mean is not. \textit{Obedience and realism.} The gap carries over to generation. \textsc{ofat} designs barely move the target (slopes $0.03$--$0.25$), whereas \textsc{cofat} and \textsc{cofat-n} track it (slopes $0.84/0.73$, CCC $0.61/0.57$) within the realism gate (off-M.\ $5.4/6.3\%$; Figure~\ref{fig:qual-mean-shape}a). Over three training seeds, the CIs of \textsc{cofat} and \textsc{ofat}-$\mu$ do not overlap (CCC $0.61$ [$0.58$, $0.66$] vs.\ $0.19$ [$0.07$, $0.33$]). \textsc{drop-}$c_s$ keeps \textsc{cofat}'s companions but mutes the target and still reaches slope $0.59$, so up to $0.25$ of \textsc{cofat}'s slope stems from the target itself; this is an upper estimate, as the muted query is itself highly atypical. The data-anchored \textsc{knn} is on par (slope $0.83$, highest CCC $0.68$, CI overlapping \textsc{cofat}'s) but biased ($-0.32$ [$-0.64$, $-0.04$] vs.\ $-0.02$ [$-0.14$, $0.10$]). Appearance realism is slightly lower for all designs that substantially change the target ($P_{\mathrm{app}}{=}0.56$--$0.59$ vs.\ $0.60$--$0.64$ for \textsc{ofat}), consistent with extreme-intensity lesions being rarer. \textit{Why joint evaluation matters.} Each metric alone would mislead. \textsc{ofat}-$\mu$ and \textsc{ofat-med} pass the realism gate despite highly atypical queries because they hardly change the target; \textsc{ofat-med} even reaches the highest appearance realism ($0.64$), and \textsc{ofat}-$\mu$ copies more than real lesions ($33.6\%$ vs.\ $28.4\%$). Conversely, \textsc{ofat-rand} and \textsc{cofat-s} copy least ($7.9/7.2\%$) because they leave the manifold (off-M.\ $62.4/61.2\%$), and they fail obedience. Only \textsc{cofat}, \textsc{knn}, and \textsc{freeze} are obedient, pass the realism gate and copy no more than real lesions; \textsc{cofat} does so with the least atypical queries, without bias, and without a nearest-neighbour search.

\setlength{\textfloatsep}{8pt plus 2pt minus 2pt}
\setlength{\floatsep}{6pt plus 2pt minus 2pt}
\setlength{\intextsep}{6pt plus 2pt minus 2pt}
\begin{table*}[t]
\centering
\scriptsize
\begin{threeparttable}
\caption{Quantitative results for appearance target \texttt{fo\_mean} (Exp. A), mean over three
training seeds with 95\% CI (two-level bootstrap over seeds and test lesions). $\bar\rho$,
$\bar\rho_c$: statistical and conditional atypicality of the queries (lower = more typical);
feasibility depends on the query only and is identical across seeds. \emph{Italic}~=~fails the
realism gate. \textbf{Bold}~=~best mean in column.}
\label{tab:radiomics-main-v2}
\setlength{\tabcolsep}{1pt}
\renewcommand{\arraystretch}{0.85}
\begin{tabular*}{\linewidth}{@{\extracolsep{\fill}}lrrrrrrrrr@{}}
\toprule
& \multicolumn{3}{c}{Feasibility} & \multicolumn{3}{c}{Obedience}
& \multicolumn{2}{c}{Realism} & Novelty \\
\cmidrule(lr){2-4}\cmidrule(lr){5-7}\cmidrule(lr){8-9}\cmidrule(lr){10-10}
Design & $\bar\rho\!\downarrow$ & $\bar\rho_c\!\downarrow$ & An.\%$\!\downarrow$
& slope$\to\!1$ & bias$\to\!0$ & CCC$\!\uparrow$
& off-M.\%$\to\!5$ & $P_{\mathrm{app}}\!\to\!.68$
& copy\%$\!\downarrow$ \\
\midrule
\textsc{ofat-rand}\citep{morris1991} & 190.1 & 190.1 & 80 & \ci{+.03}{$-$.64}{+.78} & \ci{$-$.15}{$-$1.67}{+1.36} & \ci{$-$.01}{$-$.12}{.12} & \ci{\emph{62.4}}{61.0}{63.8} & \ci{.24}{.20}{.28} & \ci{7.9}{5.9}{8.7} \\
\textsc{ofat-med}\citep{small1990} & 61.3 & 61.3 & 20 & \ci{+.24}{+.13}{+.40} & \ci{$-$.57}{$-$1.05}{$-$.29} & \ci{.24}{.17}{.29} & \ci{4.7}{2.2}{8.0} & \ci{\textbf{.64}}{.54}{.70} & \ci{30.4}{18.6}{39.6} \\
\textsc{ofat-}$\mu$\citep{hamby1994} & 62.8 & 62.8 & 20 & \ci{+.25}{+.09}{+.49} & \ci{+.61}{+.46}{+.76} & \ci{.19}{.07}{.33} & \ci{4.0}{2.4}{5.7} & \ci{.60}{.53}{.66} & \ci{33.6}{28.7}{39.0} \\
\textsc{drop-}$c_s$\citep{lipsitch2010} & 62.8 & 62.8 & 40 & \ci{+.59}{+.56}{+.62} & \ci{+.12}{+.02}{+.25} & \ci{.52}{.48}{.57} & \ci{4.3}{2.5}{6.3} & \ci{.63}{.59}{.67} & \ci{30.8}{26.6}{36.4} \\
\textsc{freeze}\citep{saltelli2008global} & \textbf{0.8} & 0.10 & \textbf{0} & \ci{\textbf{+.84}}{+.74}{+.97} & \ci{$-$.03}{$-$.14}{+.10} & \ci{.62}{.59}{.64} & \ci{\textbf{5.2}}{3.1}{7.4} & \ci{.56}{.48}{.64} & \ci{28.4}{22.8}{34.6} \\
\textsc{k-means}\citep{lefusion2025} & 32.2 & 32.2 & \textbf{0} & \ci{+.42}{+.28}{+.53} & \ci{\textbf{+.02}}{$-$.24}{+.21} & \ci{.41}{.27}{.52} & \ci{4.2}{2.4}{6.5} & \ci{\textbf{.64}}{.60}{.68} & \ci{30.1}{23.6}{36.9} \\
\textsc{knn}\citep{blattmann2022} & 1.5 & 1.3 & \textbf{0} & \ci{+.83}{+.62}{+.96} & \ci{$-$.32}{$-$.64}{$-$.04} & \ci{\textbf{.68}}{.63}{.76} & \ci{4.2}{2.5}{6.1} & \ci{.58}{.51}{.65} & \ci{29.4}{22.3}{38.8} \\
\midrule
\textsc{cofat} (ours) & \textbf{0.8} & \textbf{0.0} & \textbf{0} & \ci{\textbf{+.84}}{+.67}{+.95} & \ci{\textbf{$-$.02}}{$-$.14}{+.10} & \ci{.61}{.58}{.66} & \ci{5.4}{3.2}{7.6} & \ci{.57}{.50}{.65} & \ci{28.0}{22.7}{34.3} \\
\textsc{cofat-n} (ours) & 4.4 & 4.3 & \textbf{0} & \ci{+.73}{+.52}{+.98} & \ci{$-$.70}{$-$1.21}{$-$.35} & \ci{.57}{.40}{.74} & \ci{6.3}{3.3}{8.9} & \ci{.59}{.52}{.68} & \ci{27.8}{19.0}{37.2} \\
\textsc{cofat-s} (ours) & 5.2 & 5.1 & 80 & \ci{+.29}{$-$.38}{+.89} & \ci{+.69}{+.03}{+1.90} & \ci{.12}{$-$.05}{.29} & \ci{\emph{61.2}}{44.5}{74.6} & \ci{.25}{.21}{.29} & \ci{\textbf{7.2}}{5.6}{10.3} \\
\bottomrule
\end{tabular*}
\end{threeparttable}
\end{table*}

\textbf{B: Shape.}
Shape features are less redundant ($R_s^2{=}0.55$--$0.88$), so the atypicality gap narrows ($\bar\rho{=}2.47$ for \textsc{ofat}-$\mu$ vs.\ $0.87$ for \textsc{cofat}; Table~\ref{tab:shape-main-v2}). \textsc{cofat} obeys best (slope $0.91$, CCC $0.92$ [$0.90$, $0.94$]), clearly ahead of \textsc{ofat}-$\mu$ ($0.68$ [$0.58$, $0.78$]), while the correlation-aware designs lie within each other's CIs (\textsc{knn}/\textsc{cofat-n}/\textsc{k-means} $0.91/0.91/0.90$). However, on the skewed sphericity feature, \textsc{cofat}'s companions leave the real support (An.\ $100\%$), whereas \textsc{cofat-n} stays within it ($0\%$) at the same obedience (CCC $0.91$) and with the lowest drift ($0.42$). As in Exp.~A, \textsc{ofat-rand} and \textsc{cofat-s} leave the manifold (off-M.\ $17.2/15.0\%$); all other designs score at most $0.2\%$, a generator property common to every query. Among them, \textsc{cofat} copies least ($46.4\%$ vs.\ $49.7$--$55.1\%$). Figure~\ref{fig:qual-mean-shape}b shows progressively rounder lesions under \textsc{cofat}; other shape features are in Appendix Tables~\ref{tab:shape-elong-v2}, \ref{tab:shape-flat-v2} and~\ref{tab:shape-irreg-v2}.

\setlength{\textfloatsep}{8pt plus 2pt minus 2pt}
\setlength{\floatsep}{6pt plus 2pt minus 2pt}
\setlength{\intextsep}{6pt plus 2pt minus 2pt}
\begin{table*}[t]
\centering
\scriptsize
\begin{threeparttable}
\caption{Quantitative results for shape target \texttt{sphericity} (Exp. B), mean over three
training seeds with 95\% CI (two-level bootstrap over seeds and host images). Feasibility depends
on the query only and is identical across seeds. \textbf{Bold}~=~best mean in column.}
\label{tab:shape-main-v2}
\setlength{\tabcolsep}{1pt}
\renewcommand{\arraystretch}{0.85}
\begin{tabular*}{\linewidth}{@{\extracolsep{\fill}}lrrrrrrrrr@{}}
\toprule
& \multicolumn{3}{c}{Feasibility}
& \multicolumn{4}{c}{Obedience}
& \multicolumn{1}{c}{Realism}
& \multicolumn{1}{c}{Novelty} \\
\cmidrule(lr){2-4}
\cmidrule(lr){5-8}
\cmidrule(lr){9-9}
\cmidrule(lr){10-10}
Design
& $\bar\rho\!\downarrow$
& $\bar\rho_{\mathrm{c}}\!\downarrow$
& An.\%$\!\downarrow$
& slope$\to\!1$
& bias$\!\downarrow$
& CCC$\!\uparrow$
& drift$\!\downarrow$
& off-M.\%
& copy\%$\!\downarrow$ \\
\midrule
\textsc{ofat-rand}\citep{morris1991} & 3.81 & 3.68 & 100 & \ci{.86}{.75}{.97} & \ci{.38}{.26}{.56} & \ci{.67}{.61}{.72} & \ci{0.70}{0.68}{0.73} & \ci{17.2}{15.9}{18.6} & \ci{39.8}{36.4}{43.0} \\
\textsc{ofat-med}\citep{small1990} & 2.53 & 2.36 & 80 & \ci{.51}{.39}{.63} & \ci{.16}{$-$.03}{.45} & \ci{.70}{.53}{.81} & \ci{0.45}{0.43}{0.48} & \ci{0.1}{0.0}{0.3} & \ci{55.1}{52.0}{58.1} \\
\textsc{ofat-}$\mu$\citep{hamby1994} & 2.47 & 2.31 & 100 & \ci{.48}{.38}{.59} & \ci{\textbf{$-$.05}}{$-$.23}{.20} & \ci{.68}{.58}{.78} & \ci{0.49}{0.46}{0.51} & \ci{0.1}{0.0}{0.3} & \ci{51.3}{47.9}{54.5} \\
\textsc{drop-}$c_s$\citep{lipsitch2010} & 2.31 & 2.31 & 100 & \ci{.55}{.51}{.59} & \ci{.06}{$-$.11}{.28} & \ci{.75}{.72}{.77} & \ci{0.51}{0.46}{0.55} & \ci{0.0}{0.0}{0.0} & \ci{49.7}{47.1}{52.3} \\
\textsc{k-means}\citep{lefusion2025} & 1.62 & 1.31 & 100 & \ci{.85}{.80}{.90} & \ci{.10}{$-$.05}{.30} & \ci{.90}{.86}{.92} & \ci{0.44}{0.40}{0.48} & \ci{0.1}{0.0}{0.5} & \ci{50.3}{46.1}{54.1} \\
\textsc{knn}\citep{blattmann2022} & 1.15 & 0.68 & \textbf{0} & \ci{.84}{.80}{.88} & \ci{.09}{$-$.06}{.32} & \ci{.91}{.87}{.93} & \ci{0.46}{0.40}{0.50} & \ci{0.1}{0.0}{0.3} & \ci{50.7}{48.1}{53.3} \\
\midrule
\textsc{cofat} (ours) & \textbf{0.87} & \textbf{0.00} & 100 & \ci{\textbf{.91}}{.86}{.95} & \ci{.08}{$-$.07}{.29} & \ci{\textbf{.92}}{.90}{.94} & \ci{0.47}{0.42}{0.52} & \ci{0.1}{0.0}{0.3} & \ci{46.4}{43.7}{49.0} \\
\textsc{cofat-n} (ours) & 1.15 & 0.67 & \textbf{0} & \ci{.85}{.79}{.90} & \ci{.10}{$-$.05}{.33} & \ci{.91}{.87}{.94} & \ci{\textbf{0.42}}{0.37}{0.46} & \ci{0.2}{0.0}{0.7} & \ci{51.1}{47.9}{54.3} \\
\textsc{cofat-s} (ours) & 1.79 & \emph{1.50} & 100 & \ci{1.13}{1.09}{1.16} & \ci{.32}{.19}{.51} & \ci{.85}{.82}{.87} & \ci{0.99}{0.92}{1.05} & \ci{15.0}{13.9}{16.0} & \ci{\textbf{38.7}}{34.3}{42.6} \\
\bottomrule
\end{tabular*}
\end{threeparttable}
\end{table*}

\begin{figure}[t]
\begin{center}
\includegraphics[width=0.8\textwidth]{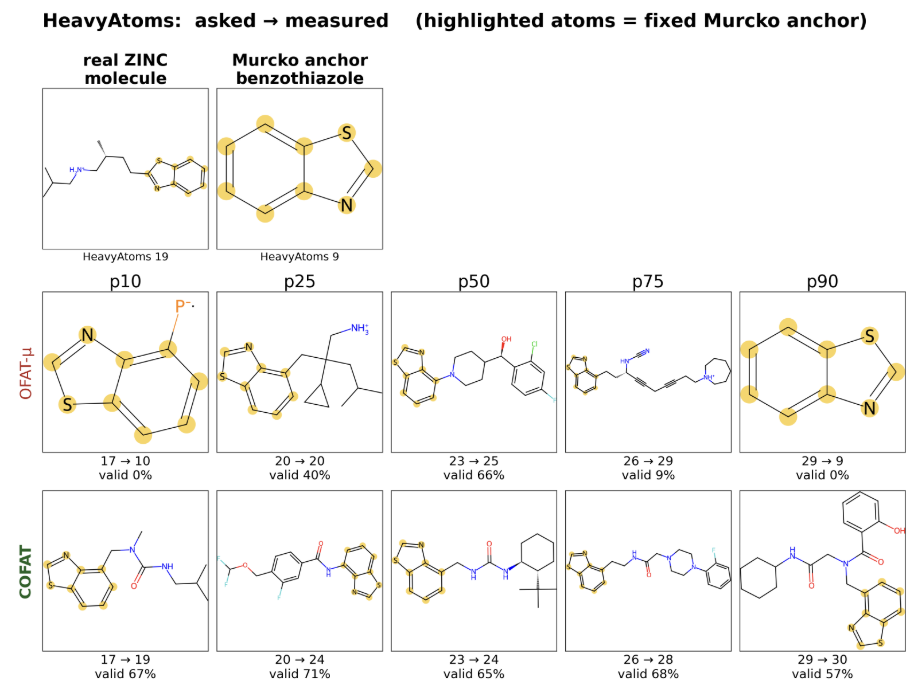}
\end{center}
\caption{\textbf{Scaffold-Anchored Sweep.} A real ZINC molecule defines a fixed Bemis--Murcko scaffold, which is used as the prefix while {HeavyAtoms} is swept across five percentiles. COFAT remains obedient across the sweep, increasing the number of non-hydrogen atoms with the requested target, whereas OFAT-$\mu$ underestimates the target at the extremes (e.g., $10$ vs.\ $17$ at $p_{10}$ and $9$ vs.\ $29$ at $p_{90}$). COFAT also maintains $>50\%$ validity at every level, while OFAT-$\mu$ exceeds $50\%$ only at the median level, demonstrating the advantage of COFAT in jointly preserving obedience and realism.}
\label{fig:scaffold-sweep}
\end{figure}

\textbf{C: Molecules.}
\textit{Free sweep.} Atypical, unsupported queries break generation outright: \textsc{ofat}-$\mu$, \textsc{ofat-med}, and \textsc{drop-}$c_s$ lack real support at $40\%$ of levels, exactly the extremes where they produce almost no valid molecules ($\le1\%$), and \textsc{ofat-rand} fails at every level (Table~\ref{tab:mol-arm1-v2}). Their seemingly high CCCs ($0.85$--$0.88$) are thus fitted on three or four intermediate levels only, where they still overshoot (slopes $1.51/1.70$). \textsc{cofat} tracks the target across all five levels in every seed (slope $0.98$, CCC $0.98$) with $81/59\%$ validity at $p_{10}/p_{90}$, compared with at most $1\%$ for \textsc{ofat}-$\mu$; \textsc{cofat-n}, \textsc{knn}, and \textsc{k-means} perform similarly (CCC $0.97$--$0.99$). \textsc{freeze} also lacks support at the extremes and nearly stops producing valid molecules there ($6/2\%$), and \textsc{cofat-s} again trades realism ($40/47\%$) for lower copying ($8.8\%$). All copy rates lie far below the real-data reference ($46.7\%$). \textit{Scaffold-anchored sweep.} With a fixed scaffold, \textsc{cofat} and \textsc{ofat}-$\mu$ reach comparable obedience, but \textsc{cofat} yields far more valid molecules ($29$--$79\%$ vs.\ $8$--$32\%$; Figure~\ref{fig:scaffold-sweep}).

\begin{table*}[t]
\centering
\scriptsize
\caption{Quantitative results for molecule target \texttt{HeavyAtoms} (Exp. C), mean over three
training seeds with 95\% CI (two-level bootstrap over seeds and molecules). Feasibility depends on
the query only and is identical across seeds. lv: levels with $\ge$10 valid molecules (range over
seeds); slope, bias and CCC are fitted on these levels only. \emph{Italic}~=~fewer than $5/5$
valid levels. \textbf{Bold}~=~best mean in column.}
\label{tab:mol-arm1-v2}
\setlength{\tabcolsep}{1pt}
\renewcommand{\arraystretch}{0.85}
\begin{tabular*}{\linewidth}{@{\extracolsep{\fill}}lrrrrrrcrrr@{}}
\toprule
& \multicolumn{3}{c}{Feasibility} & \multicolumn{4}{c}{Obedience}
& \multicolumn{2}{c}{Realism: valid\%$\uparrow$} & Novelty \\
\cmidrule(lr){2-4}\cmidrule(lr){5-8}\cmidrule(lr){9-10}\cmidrule(lr){11-11}
Design & $\bar\rho\!\downarrow$ & $\bar\rho_c\!\downarrow$ & An.\%$\!\downarrow$ & slope$\to\!1$ & bias$\to\!0$ &
CCC$\uparrow$ & lv & $p_{10}$ & $p_{90}$ & copy\%$\!\downarrow$ \\
\midrule
\textsc{ofat-rand}\citep{morris1991} & 14.2 & 14.1 & 100 & --- & --- & --- & \emph{0/5} & \ci{\emph{0}}{0}{1} & \ci{\emph{0}}{0}{0} & --- \\
\textsc{ofat-med}\citep{small1990} & 4.7 & 4.6 & 40 & \ci{+1.70}{+1.62}{+1.97} & \ci{+.15}{+.05}{+.22} & \ci{.85}{.77}{.88} & \emph{3/5} & \ci{\emph{1}}{0}{2} & \ci{\emph{0}}{0}{0} & \ci{10.1}{8.7}{11.5} \\
\textsc{ofat-}$\mu$\citep{hamby1994} & 4.4 & 4.3 & 40 & \ci{+1.51}{+1.32}{+1.69} & \ci{$-$.10}{$-$.24}{+.09} & \ci{.88}{.83}{.94} & \emph{3--4/5} & \ci{\emph{1}}{0}{2} & \ci{\emph{0}}{0}{0} & \ci{10.3}{8.7}{12.0} \\
\textsc{drop-}$c_s$\citep{lipsitch2010} & 4.3 & 4.3 & 40 & \ci{$-$.86}{$-$1.01}{$-$.64} & \ci{\textbf{$-$.04}}{$-$.14}{+.08} & \ci{$-$.88}{$-$.96}{$-$.72} & \emph{3--4/5} & \ci{\emph{0}}{0}{0} & \ci{\emph{1}}{0}{3} & \ci{9.9}{7.6}{12.0} \\
\textsc{freeze}\citep{saltelli2008global} & 3.3 & 3.15 & 40 & \ci{+.93}{+.72}{+1.07} & \ci{$-$.09}{$-$.17}{$-$.02} & \ci{.96}{.86}{.99} & \emph{4--5/5} & \ci{\emph{6}}{4}{9} & \ci{\emph{2}}{0}{4} & \ci{9.1}{8.0}{10.2} \\
\textsc{k-means}\citep{lefusion2025} & 2.0 & 1.7 & \textbf{0} & \ci{+.95}{+.94}{+.96} & \ci{+.13}{+.11}{+.15} & \ci{.98}{.97}{.99} & 5/5 & \ci{74}{71}{77} & \ci{59}{55}{65} & \ci{11.2}{10.2}{12.1} \\
\textsc{knn}\citep{blattmann2022} & 0.9 & 0.4 & \textbf{0} & \ci{\textbf{+.98}}{+.97}{+.99} & \ci{+.18}{+.13}{+.25} & \ci{.97}{.96}{.99} & 5/5 & \ci{81}{78}{83} & \ci{55}{49}{61} & \ci{12.7}{11.2}{14.2} \\
\midrule
\textsc{cofat} (ours) & \textbf{0.8} & \textbf{0.0} & \textbf{0} & \ci{\textbf{+.98}}{+.95}{+1.00} & \ci{+.07}{+.00}{+.15} & \ci{.98}{.97}{.99} & 5/5 & \ci{81}{78}{84} & \ci{59}{53}{67} & \ci{13.5}{12.5}{14.5} \\
\textsc{cofat-n} (ours) & 1.8 & 1.6 & \textbf{0} & \ci{\textbf{+1.02}}{+1.01}{+1.04} & \ci{+.09}{+.05}{+.12} & \ci{\textbf{.99}}{.98}{.99} & 5/5 & \ci{\textbf{83}}{79}{87} & \ci{\textbf{67}}{63}{70} & \ci{13.9}{12.8}{14.9} \\
\textsc{cofat-s} (ours) & 3.2 & 3.1 & \textbf{0} & \ci{\textbf{+.98}}{+.94}{+1.02} & \ci{\textbf{+.04}}{+.00}{+.07} & \ci{\textbf{.99}}{.99}{1.00} & 5/5 & \ci{40}{37}{43} & \ci{47}{44}{51} & \ci{\textbf{8.8}}{7.5}{10.3} \\
\bottomrule
\end{tabular*}
\end{table*}

\textbf{D: Synthetic.} 
With independent attributes, both designs measure the same slope ($0.952$, the generator's shrinkage $1/(1{+}\eta)$). As redundancy grows, the \textsc{ofat} slope collapses to $0.149$, while \textsc{cofat} reaches $0.993$. The generator never changes, only the query, so the apparent loss of obedience is an artifact of evaluating with increasingly atypical queries.

\textbf{Do the two feasibility checks agree?}
Over all $500$ requests, conditional atypicality $\rho_c$ and the model-free anomaly rate An.\%
agree for $8$ of $10$ attributes; they disagree only where attributes are related nonlinearly,
which a covariance cannot capture (Appendix~\ref{app:rho-anomaly}). There, and for the skewed \texttt{sphericity}, \textsc{cofat}'s requests lack support despite $\bar\rho_c{=}0$, and \textsc{cofat-n} restores it. We therefore
recommend reporting An.\% alongside $\rho$ and $\rho_c$, and switching to \textsc{cofat-n}
whenever An.\% flags \textsc{cofat}.

\textbf{Sensitivity to the estimated correlations.}
Re-estimating $\Rmat$ from only $50$--$300$ training samples barely affects \textsc{cofat}; adding
measurement noise shrinks the correlations, so its requests become less typical and less obeyed,
yet remain far ahead of \textsc{ofat}-$\mu$'s at every noise level (Appendix~\ref{app:sensitivity}).

\textbf{Rare requests.}
When given the attributes of the $10\%$ most atypical real held-out examples as requests, the
generators obey rare requests as closely as typical ones, but their outputs are less realistic than the requested examples (Appendix~\ref{app:rare-real}).

\textbf{Robustness.}
Tables~\ref{tab:radiomics-main-v2}--\ref{tab:mol-arm1-v2} average three training seeds, and
\textsc{cofat} beats \textsc{ofat}-$\mu$ in every seed of every task (Appendix~\ref{app:seeds}).
Paired bootstrap tests confirm that this gain is significant on all $10$ target attributes, whereas
\textsc{cofat}'s differences to the other correlation-aware designs are small and go both ways
(better in $13$, worse in $7$ and not different in $10$ of $30$ comparisons); among these designs,
\textsc{cofat} is competitive and has the smallest bias on lesions and molecules
(Appendix~\ref{app:significance}). The gain also holds at every guidance scale for lesions and
molecules; only for \texttt{sphericity} and \texttt{irregularity} does \textsc{ofat}-$\mu$ overtake
\textsc{cofat} at high guidance, where \textsc{cofat} overshoots the request
(Appendix~\ref{app:guidance}). With a second lesion generator from a different model family, the
diffusion-based LeFusion~\citep{lefusion2025}, \textsc{cofat} again obeys better than
\textsc{ofat}-$\mu$ on two of three attributes and ties on the third, although LeFusion's outputs
are unrealistic under every design (Appendix~\ref{app:lefusion}).

\textbf{Cost and choice of design.}
Building requests is negligible next to generation for every design: per request, \textsc{cofat}
is as cheap as \textsc{ofat}-$\mu$ (about $0.01$\,ms), and even \textsc{knn} and \textsc{cofat-n},
$10$--$700\times$ and $80$--$12{,}000\times$ slower, need at most milliseconds per sweep against
minutes for generation (Appendix~\ref{app:cost}). Since \textsc{cofat} and \textsc{knn} also obey
similarly, the choice rests on practical properties: \textsc{cofat} needs only the correlation
matrix, so it applies when training records are few or cannot be shared (e.g.\ patient data),
stays well defined at and beyond the edges of the data, and has no parameter to tune;
\textsc{knn} or \textsc{cofat-n} are preferable for curved relations when records are available,
which An.\% reveals.




\textbf{Limitations.}
\textsc{cofat}'s typical requests are likely only under A1--A3 (Sec.~\ref{sec:cofat-correlation}):
for skewed or curved attributes (A1) they can leave the real support, as the anomaly check detects
in Experiment~B, which \textsc{cofat-n} fixes via a Gaussian copula; neither design handles
multimodal data (A2), and sampling the conditional (\textsc{cofat-s}) proved unreliable. Moreover,
\textsc{ofat} and \textsc{cofat} ask different questions: \textsc{ofat} is interventional (``change
$s$, hold the rest''), \textsc{cofat} observational (``change $s$ as the data does''). A model
trained on observational data can only be expected to answer the latter; \textsc{drop-}$c_s$ bounds
how much of its answer comes from the companions. Measurement noise makes \textsc{cofat}'s requests
less typical and less obeyed. \textsc{cofat} also tests typical requests only; rare but valid
combinations need a separate test on rare real requests (Appendix~\ref{app:rare-real}), where our
generators obey but produce less realistic outputs. Re-running published generators with
\textsc{cofat} requests is left to future work, as their trained models are not available to us. Our second lesion generator, LeFusion, was run with one seed and on 100 of the 300 test lesions because it is about $360\times$ slower; a second strong generator per task remains future work.
Finally, our evaluation is limited to coarse percentile sweeps and fixed realism gates.


\textbf{Conclusion.} 
Controllability evaluations score whether a response is realistic and, sometimes, obedient, but not whether the request could be met at all. We make query feasibility a measured part of controllability, alongside obedience, realism, and novelty, and propose \textsc{cofat}, which sets the unswept attributes to their conditional mean given the request and provably minimizes query atypicality under the Mahalanobis measure. Across lesion inpainting, lesion insertion, and molecule generation, changing only the query turns weak or broken control into obedient, valid, and non-copied responses from the same model, and a synthetic generator isolates the same effect. For strongly correlated attributes, \textsc{ofat}-$\mu$'s gap to \textsc{cofat} stems from the query, which no retraining will fix. We recommend reporting every controllability result together with the feasibility of the queries behind it, so that failures of the model can be told apart from failures of the test.

\subsection*{Reproducibility statement}
All derivations underlying the method (the exact split of the Mahalanobis radius, the closed-form OFAT-$\mu$ penalty, the optimality of \textsc{cofat}, the Gaussian-copula construction of \textsc{cofat-n}, and the closed-form slopes of the synthetic experiment) are stated in Section~\ref{sec:method} and proved in Appendix~\ref{app:proofs} and~\ref{app:synthetic-derivation}. All query designs, including the seven baselines, are specified in Section~4 and Appendix~\ref{app:baselines}, and all metric settings (neighbourhood sizes, thresholds, embeddings, fingerprints, sweep levels and guidance scales) are listed in the experimental setup. Per-level query-side values for every design and attribute are reported in the appendix, so feasibility results can be checked directly against the correlation matrices. Experiments A and C use the public MAMA-MIA and ZINC-250k datasets, for which we release the exact patient- and molecule-level split lists. We will release the complete code base: data preprocessing and radiomic feature extraction (including the extraction configuration), training and inference for all three generators, query construction for all designs, metric computation, the synthetic experiment, together with configuration files, random seeds, and the trained model weights subject to the dataset licenses. The only component that cannot be released is the internal healthy breast-MRI cohort used as insertion hosts in Experiment~B; the code for Experiment~B can run on any set of lesion-free breast MRI patches.

\subsection*{AI use statement}
In this work, we used generative AI tools to provide feedback on the research methodology and evaluation design, to check mathematical derivations, and to assist in interpreting results for the written text. We have not used generative AI tools to generate synthetic data or clean or reformat datasets. Additionally, we used generative AI tools to edit the manuscript for readability, suggest the structure of sections, identify relevant literature, and edit code for the experiments. All technical content, derivations, text, code, results and references were created or verified by the authors, who take full responsibility for the content of this work.

\subsection*{Acknowledgments}
This work was supported in part by the European Federation for Cancer Images (EUCAIM) under Grant 101100633, in part by Initiative Krebsforschung under Grant UE77104006, and in part by the Vienna Science and Technology Fund (WWTF) under project PREDICTOME (10.47379/LS20065).
This work involved human subjects in its research. Approval of all ethical and experimental procedures and protocols was granted by the Ethics Committee of the Medical University of Vienna under Application No.~1642/2025.

\bibliographystyle{iclr2027_conference}
\bibliography{iclr2027_conference}

\providecommand{\R}{\mathbb{R}}
\providecommand{\E}{\mathbb{E}}
\providecommand{\cvec}{\mathbf{c}}
\providecommand{\zvec}{\mathbf{z}}
\providecommand{\avec}{\mathbf{a}}
\providecommand{\bvec}{\mathbf{b}}
\providecommand{\ee}{\mathbf{e}}
\providecommand{\Rmat}{\mathbf{R}}
\providecommand{\Cmat}{\mathbf{C}}
\providecommand{\Qmat}{\mathbf{Q}}
\providecommand{\Gmat}{\mathbf{G}}
\providecommand{\Mmat}{\mathbf{M}}
\providecommand{\Sig}{\boldsymbol{\Sigma}}
\providecommand{\Rj}{R_s^2}
\providecommand{\rcond}{\rho_{\mathrm{cond}}}
\providecommand{\vvec}{\mathbf{v}}
\providecommand{\xvec}{\mathbf{x}}
\providecommand{\uvec}{\mathbf{u}}
\providecommand{\mvec}{\mathbf{m}}
\providecommand{\Lmat}{\mathbf{L}}
\providecommand{\Dmat}{\mathbf{D}}
\providecommand{\Amat}{\mathbf{A}}
\providecommand{\Bmat}{\mathbf{B}}
\providecommand{\Pmat}{\mathbf{P}}
\providecommand{\Imat}{\mathbf{I}}
\providecommand{\epsvec}{\boldsymbol{\varepsilon}}
\providecommand{\betavec}{\boldsymbol{\beta}}
\providecommand{\VIF}{\mathrm{VIF}}

\theoremstyle{plain}
\newtheorem{appthm}{Theorem}[section]
\newtheorem{applemma}[appthm]{Lemma}
\newtheorem{appprop}[appthm]{Proposition}
\newtheorem{appcor}[appthm]{Corollary}
\theoremstyle{definition}
\newtheorem{appexample}[appthm]{Example}
\theoremstyle{remark}
\newtheorem{appremark}[appthm]{Remark}
\theoremstyle{plain}

\appendix
\section{Appendix}
\subsection{Additional Analysis}
\subsubsection{Authenticity experiment: is the generator copying?}
\label{sec:app-authenticity}

\paragraph{Setup.}
We test whether generated lesions and molecules are genuinely novel or close
copies of the training set, using held-out real samples as the non-copying
baseline. \textbf{Lesions}: 34 radiomic features; 1,080 training / 300 held-out
MAMA-MIA lesions; generated lesions from the rectified-flow inpainting model
(\texttt{fo\_mean} sweep, $\gamma=8$, 300 subjects $\times$ 5 levels,
1,500/design, 15,000 total). \textbf{Molecules}: 94,513 ZINC training
molecules, 2,000 held-out as baseline; 2048-bit Morgan fingerprints (radius
2); generated via \texttt{HeavyAtoms} sweep ($\gamma=1$, 500/level $\times$
5 levels, 2,500/design, 25,000 total); metrics computed only on RDKit-valid
SMILES.

\paragraph{Metrics.}
For a response attribute vector $\avec$ (real held-out or generated), let
$\zvec^* = \arg\min_{\zvec\in\mathcal{T}} d(\avec,\zvec)$ be its nearest
training neighbour; $d(\avec,\zvec^*)$ is the \textbf{NN distance} (Euclidean
in whitened PCA space for lesions; $1{-}\text{Tanimoto}$ for molecules),
reported as the median. NN distance alone cannot signal copying --- small
values can reflect a dense training region, large values can reflect novelty
\emph{or} unrealistic generation.

To test copying directly, we use the authenticity test of
\cite{alaa2022faithful}: letting
$d_{\mathrm{ref}} = \min_{\zvec'\neq\zvec^*} d(\zvec^*,\zvec')$ be
$\zvec^*$'s own nearest-neighbour distance, $\avec$ is flagged as a likely
copy when $d(\avec,\zvec^*) < d_{\mathrm{ref}}$, i.e.\ when it sits closer
to a training point than that point normally sits to its own neighbours. The
\textbf{copy rate} is the \% of samples flagged, consistent with the novelty
metric in Section~\ref{sec:framework}. We compute both metrics for generated
and held-out real samples; the real-test copy rate is the natural baseline.
Desired behaviour: NN distance comparable to the real baseline, and copy rate
not substantially above it. Neither metric alone can distinguish unrealistic
generation from rare-but-valid generation. For molecules we additionally
report exact-match novelty (\% of valid molecules whose SMILES are absent
from training).

\paragraph{Results.}
Table~\ref{tab:novelty} shows little evidence of copying for the main
designs. \textsc{cofat} and \textsc{cofat-n} match the real-test NN distance
(2.24, 2.25 vs.\ 2.17) with copy rates (26.9\%, 27.2\%) at or below the
28.4\% baseline --- as close to the training distribution as unseen real
data, with no elevated risk of memorisation. \textsc{freeze}, \textsc{knn},
\textsc{k-means}, and \textsc{drop-}$c_s$ behave similarly. \textsc{ofat-med}
and \textsc{ofat-}$\mu$ show higher copy rates (33.9\%, 33.1\%), suggesting
a stronger tendency toward suspiciously close neighbours. \textsc{cofat-s}
and \textsc{ofat-rand} have very low copy rates but much larger NN distances
(9.42, 6.17) --- not better generation, just samples far from the training
distribution, illustrating why the two metrics must be read jointly.

For molecules, all designs exceed the real-test NN distance (0.46) while
copy rates stay well below the 46.7\% baseline (\textsc{cofat}: 0.56 NN,
14.0\% copy; \textsc{cofat-n}: 0.55 NN, 14.1\% copy) --- close to the
training distribution but not memorising individual molecules.
Exact-match novelty is $\approx$100\% across the board. Overall, the
combined analysis gives no evidence that \textsc{cofat} memorises the
training set.

\setlength{\textfloatsep}{8pt plus 2pt minus 2pt}
\setlength{\floatsep}{6pt plus 2pt minus 2pt}
\setlength{\intextsep}{6pt plus 2pt minus 2pt}
\begin{table*}[t]
\centering
\footnotesize
\begin{threeparttable}
\caption{Copying test: generated samples against held-out real data. NN:
distance to the nearest training sample (lesions: Mahalanobis over
principal components carrying 99\% of variance, 34 features; molecules:
$1{-}$Tanimoto). Copy: \% of samples closer to their nearest training
sample $\zvec^*$ than $\zvec^*$ is to its own nearest neighbour
\citep{alaa2022faithful}; a design at or below the \emph{real test} row
is not copying. Lesion intervals: 95\% subject bootstrap. \textsc{ofat-rand}
produced one valid molecule, so its molecule columns are omitted.}
\label{tab:novelty}
\setlength{\tabcolsep}{2pt}
\renewcommand{\arraystretch}{0.85}
\begin{tabular*}{\linewidth}{@{\extracolsep{\fill}}lccccc@{}}
\toprule
& \multicolumn{2}{c}{Lesions (\texttt{fo\_mean})}
& \multicolumn{3}{c}{Molecules (\texttt{HeavyAtoms})} \\
\cmidrule(lr){2-3}\cmidrule(lr){4-6}
Design & NN$\;\downarrow$ & Copy\%$\;\downarrow$ & Novel\% & NN$\;\downarrow$ & Copy\%$\;\downarrow$ \\
\midrule
\emph{real test}
  & 2.17 & 28.4 {\tiny[23.5,33.3]}
  & 100.0 & 0.46 & 46.7 \\
\midrule
\textsc{ofat-rand}\citep{morris1991}
  & 6.17 & 7.0 {\tiny[5.9,8.3]}
  & ---   & ---  & ---  \\
\textsc{ofat-med}\citep{small1990}
  & 2.01 & 33.9 {\tiny[30.1,38.0]}
  & 99.9  & 0.60 & 10.8 \\
\textsc{ofat-}$\mu$\citep{hamby1994}
  & 2.11 & 33.1 {\tiny[29.4,36.8]}
  & 100.0 & 0.61 & 11.6 \\
\textsc{drop-}$c_s$\citep{lipsitch2010}
  & 2.16 & 28.5 {\tiny[25.7,31.3]}
  & 99.9  & 0.60 & 11.1 \\
\textsc{freeze}\citep{saltelli2008global}
  & 2.23 & 27.8 {\tiny[25.0,30.5]}
  & 100.0 & 0.59 & 12.6 \\
\textsc{k-means}\citep{lefusion2025}
  & 2.10 & 29.9 {\tiny[26.9,33.0]}
  & 99.9  & 0.58 & 11.3 \\
\textsc{knn}\citep{blattmann2022}
  & 2.23 & 27.2 {\tiny[24.7,29.7]}
  & 100.0 & 0.56 & 13.1 \\
\midrule
\textbf{\textsc{cofat}} (ours)
  & 2.24 & 26.9 {\tiny[24.2,29.8]}
  & 100.0 & 0.56 & 14.0 \\
\textbf{\textsc{cofat-n}} (ours)
  & 2.25 & 27.2 {\tiny[24.5,29.9]}
  & 99.9  & 0.55 & 14.1 \\
\textbf{\textsc{cofat-s}} (ours)
  & 9.42 & 5.7 {\tiny[4.7,6.7]}
  & 100.0 & 0.58 & 8.0  \\
\bottomrule
\end{tabular*}
\end{threeparttable}
\end{table*}
\providecommand{\cvec}{\mathbf{c}}
\providecommand{\avec}{\mathbf{a}}
\providecommand{\bvec}{\mathbf{b}}
\providecommand{\ee}{\mathbf{e}}
\providecommand{\Rmat}{\mathbf{R}}
\providecommand{\Gmat}{\mathbf{G}}
\providecommand{\Mmat}{\mathbf{M}}
\providecommand{\Sig}{\boldsymbol{\Sigma}}
\providecommand{\rcond}{\rho_{\mathrm{cond}}}
\providecommand{\Rj}{R_j^2}


\subsubsection{Is realism circular?}
 
One might worry that this comparison is rigged: realism is measured against the same reference
distribution used to construct the \textsc{cofat} query in the first place, so a query that starts
closer to the manifold should trivially yield a ``more realistic'' output. If that were the whole
story, realism would simply be an echo of query atypicality rather than a genuine signal.
 
\begin{figure}[t]
\begin{center}
\includegraphics[width=\textwidth]{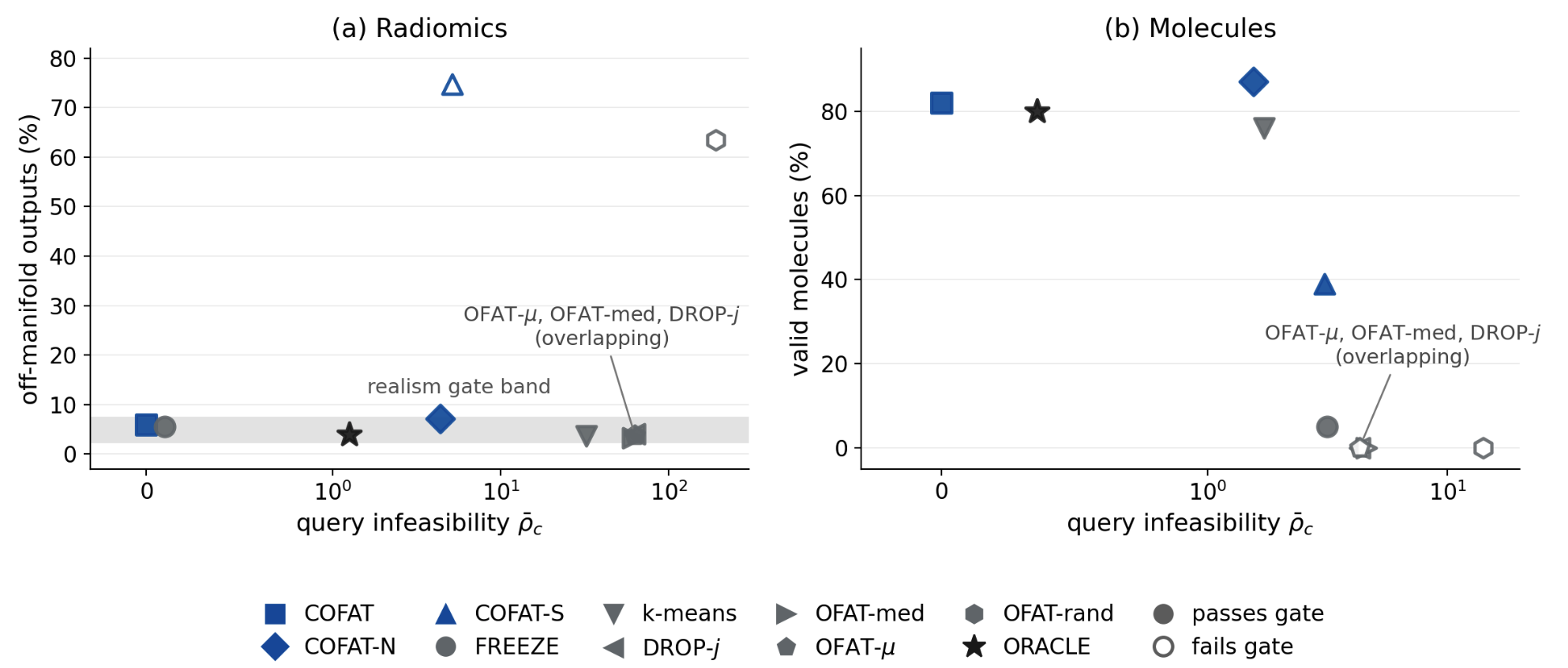}
\end{center}
\caption{Realism against conditional atypicality $\bar\rho_c$ of the query, one point per design
(models of the first submission, seed~0; the 3-seed means in Tables~\ref{tab:radiomics-main-v2}
and~\ref{tab:mol-arm1-v2} give the same picture). If realism merely inherited the query's
atypicality, points would fall on a decreasing curve; instead the most atypical baselines
(\textsc{ofat}-$\mu$/med, \textsc{drop-}$c_s$, \textsc{k-means}) pass the realism gate by failing
obedience, and \textsc{cofat-s}/\textsc{cofat-n} show that realism can fail or exceed a neighbour's
at similar $\bar\rho_c$.}
\label{fig:rho-realism}
\end{figure}

Here is the test: if the model carried the query's (low) atypicality straight through into its
output, realism would decrease \emph{monotonically} as $\bar\rho_c$ increases, with no exceptions.
Figure~\ref{fig:rho-realism} shows this is not the case: realism has no consistent relationship to
query atypicality across designs. Instead, three cases show realism and atypicality disagreeing:
 
\begin{enumerate}
    \item \textbf{A highly atypical query can still pass realism, for the wrong reason.} In
    lesions (Table~\ref{tab:radiomics-main-v2}), \textsc{ofat}-$\mu$, \textsc{ofat-med},
    \textsc{drop-}$c_s$ and \textsc{k-means} operate at $\bar\rho_c\in[32,63]$, an order of
    magnitude beyond \textsc{cofat}'s $0$, yet they pass the realism gate just as \textsc{cofat}
    does (off-M.\ $4.0$--$4.7\%$ vs.\ $5.4\%$). This is not because they handle atypical queries
    well: their obedience is low (slope $0.24$--$0.59$), so they barely move the output away from
    its typical value, whatever was asked. They pass the realism gate by effectively ignoring the
    query.
 
    \item \textbf{A typical query can still fail realism.} \textsc{cofat-s} has
    $\bar\rho_c=5.1$, close to \textsc{cofat-n}'s $4.3$, yet fails the gate outright (off-M.\
    $61.2\%$), whereas \textsc{cofat-n} passes it ($6.3\%$). Low atypicality of the query in
    expectation says nothing about the variance of the realized sample, so a typical query can
    still land off-manifold once drawn. This may reflect impossible attribute combinations or rare
    combinations absent from the training distribution; $\rcond$ alone cannot distinguish between
    the two cases.
 
    \item \textbf{A more atypical query can still be more realistic.} In molecules
    (Table~\ref{tab:mol-arm1-v2}), \textsc{cofat-n} ($\bar\rho_c=1.6$) is more atypical than
    \textsc{cofat} ($0$), yet it yields more valid molecules ($83/67\%$ vs.\ $81/59\%$ at
    $p_{10}/p_{90}$).
\end{enumerate}
 
Taken together, atypicality is not proportional to realism in either direction: an atypical query
does not guarantee an unrealistic output, since models can dodge the difficulty by not obeying it
(case~1); a typical query does not guarantee a realistic one, since a typical mean can still yield
an atypical draw (case~2); and lower atypicality does not even guarantee higher realism (case~3).
This is the paper's central point: realism alone is a hollow metric, since a model can satisfy it
just by ignoring the request. What \emph{is} true by construction is only that \textsc{cofat} pays
no atypicality penalty for asking; whether the model then returns a realistic, obedient response is
an empirical property of the model. That is why we report obedience and realism \emph{jointly} and
gate on both: a design only earns credit if it both follows the query \emph{and} stays on the
manifold.
 
\subsubsection{Rare-but-possible combinations: a stress test for the realism gate}
\label{sec:rare-dose}

\paragraph{The objection.}
\textsc{cofat} always sets companion attributes to their conditional mean,
so every query is, by construction, \emph{typical}.  A generator that
merely retrieves training samples satisfies such queries perfectly,
while a generator that can compose genuinely novel --- rare but valid ---
combinations gets no credit, since \textsc{cofat} never asks for one.
This objection hinges on a distinction $\rcond$ cannot make: is an
off-conditional combination \emph{impossible} (outside the support) or
merely \emph{rare} (inside it, at low density)?  Since $\rcond$ is a
density-based measure, it cannot tell.  This experiment tests that gap
directly.

\paragraph{Setup.}
For each swept attribute $s$, we displace the companions by a controlled
offset:
\begin{equation}
    \cvec(\alpha, t)
    = \alpha\,\Rmat_{\cdot s} + \boldsymbol{\delta}_t,
    \qquad
    \boldsymbol{\delta}_t = (0,\; t\,\mathbf{L}\mathbf{u}),
    \label{eq:dose}
\end{equation}
where $\mathbf{L}\mathbf{L}^\top = \Sig$ is the Cholesky factorisation
of the conditional covariance of the companions
($\Sig = \Qmat - \bvec\bvec^\top$) and $\mathbf{u}$ is a random unit
vector, so that $\rcond(\cvec) = t$ exactly.  At $t=0$ the query
reduces to \textsc{cofat}; $t>0$ requests a combination $t$ conditional
standard deviations away from what the swept value predicts.
\textsc{ofat-}$\mu$ corresponds to a single point on this axis at
$t = |\alpha|\,R_s/\sqrt{1-R_s^2}$ (Eq.~\ref{eq:ofat-main}).  We sweep
$t \in \{0.25\}\cup\{1,\dots,20\}$, averaging over $9$ levels of
$\alpha$ (i.e., $L=9$ percentiles), $20$ random directions per swept
attribute, and all $d=20$ attributes.

\paragraph{Generators.}
Four \emph{perfectly obedient}, noiseless generators differ only in how
they resolve an off-conditional request.  Three are Tikhonov responders
$\avec = \Mmat_\kappa\,\cvec$, with
$\Mmat_\kappa = \Rmat(\Rmat+\kappa\mathbf{I})^{-1}$:
\textbf{compositional} ($\kappa=10^{-5}$, near-identity),
\textbf{default} ($\kappa=0.05$), and
\textbf{anchored} ($\kappa=1$, strongly pulled back toward the mean).
The fourth, \textbf{copier}, returns the nearest of $n=50{,}000$
training vectors $\zvec$ --- pure retrieval, no composition.

\paragraph{Metrics.}
\textbf{Delivered fraction} measures how much of the requested offset
appears in the output:
\begin{equation}
    \mathrm{delivered}(t)
    = \frac{
        \langle\,\avec(\cvec) - \avec(\cvec_0),\;
        \boldsymbol{\delta}_t\,\rangle
      }{
        \lVert\boldsymbol{\delta}_t\rVert^2
      },
    \label{eq:delivered}
\end{equation}
the OLS slope of the achieved shift onto the requested shift, where
$\cvec_0 = \alpha\,\Rmat_{\cdot s}$ is the \textsc{cofat} baseline
query.  The dot product credits movement only in the requested
\emph{direction}, separating obedience from mere displacement: $1$ means
the offset is fully delivered, $0$ means it was ignored.  Numerator and
denominator are pooled across $s$, directions, and $\alpha$ before
dividing, giving one stable regression slope per~$t$.
\textbf{Off-manifold rate} is the standard realism gate
(Eq.~\ref{eq:met-off}): the fraction of outputs whose Mahalanobis
radius exceeds the training set's $\tau$-percentile radius by more
than~$\delta$.

\paragraph{Results.}
\textbf{Compositional} and \textbf{default} deliver
$\gtrsim0.95$--$1.0$ across the whole dose range --- fully obedient
regardless of rarity.  \textbf{Anchored} plateaus at $\approx0.83$,
obedient but damped.  \textbf{Copier} degrades steadily with $t$, since
the nearest training vector $\zvec^*$ falls further behind an
increasingly rare target.  Under the realism gate, \textbf{compositional}
jumps to $100\%$ off-manifold almost immediately past $t\approx5$ --- it
obeys so exactly that the gate flags it the moment the request itself
leaves the training density's high-mass region.  \textbf{Default} and
\textbf{copier} cross the gate band later, more gradually;
\textbf{anchored} stays inside it longest, simply by moving the least.

\paragraph{Interpretation.}
The generator best at composing genuinely novel, valid combinations
(\textbf{compositional}) fails the realism gate soonest, precisely for
doing what was asked.  The generator that looks most ``realistic'' under
the gate alone (\textbf{anchored}) is not more realistic in any
generative sense --- it is the least obedient.  This is the same
``passing by under-moving the dial'' failure seen in the \textsc{ofat}
baselines, now reproduced under fully controlled conditions where
$\rcond$, obedience, and realism sit on one continuous axis.

\begin{figure}[t]
\begin{center}
\includegraphics[width=\textwidth]{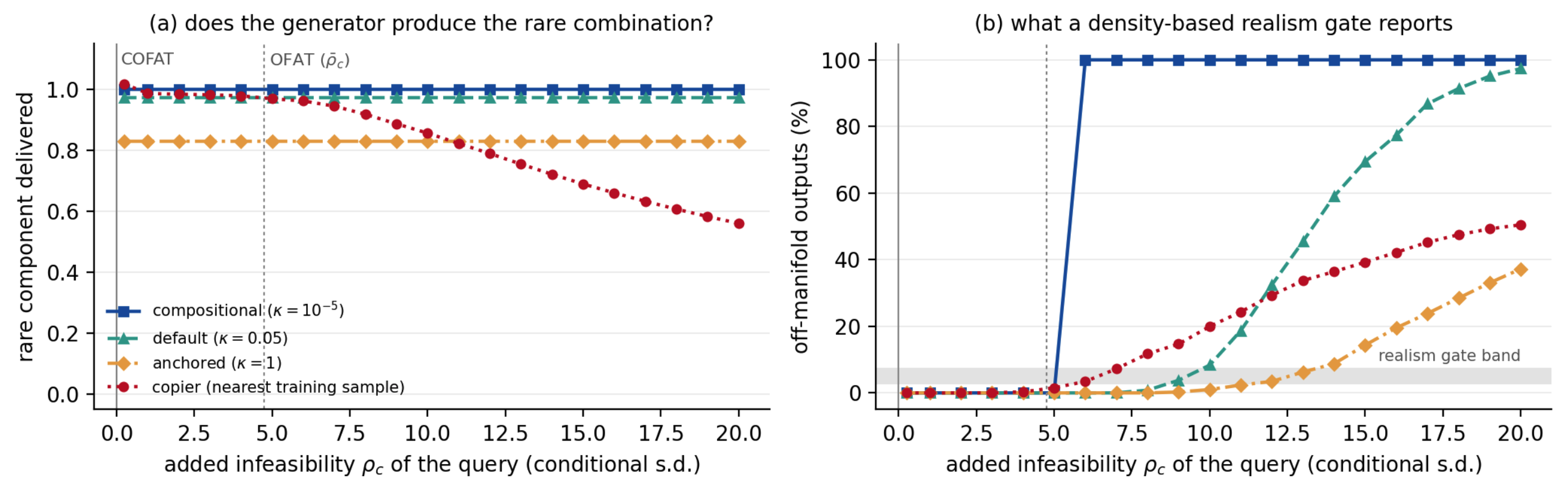}
\end{center}
\caption{Rare-combination sweep with perfectly obedient generators
($\Gmat=\mathbf{I}$, $\overline{\Rj}=0.975$).
\textbf{(a)}~Fraction of the requested offset delivered
(Eq.~\ref{eq:delivered}).
\textbf{(b)}~Off-manifold rate (grey band: realism gate).}
\label{fig:dose}
\end{figure}

\begin{figure}[t]
\begin{center}
\includegraphics[width=0.7\textwidth]{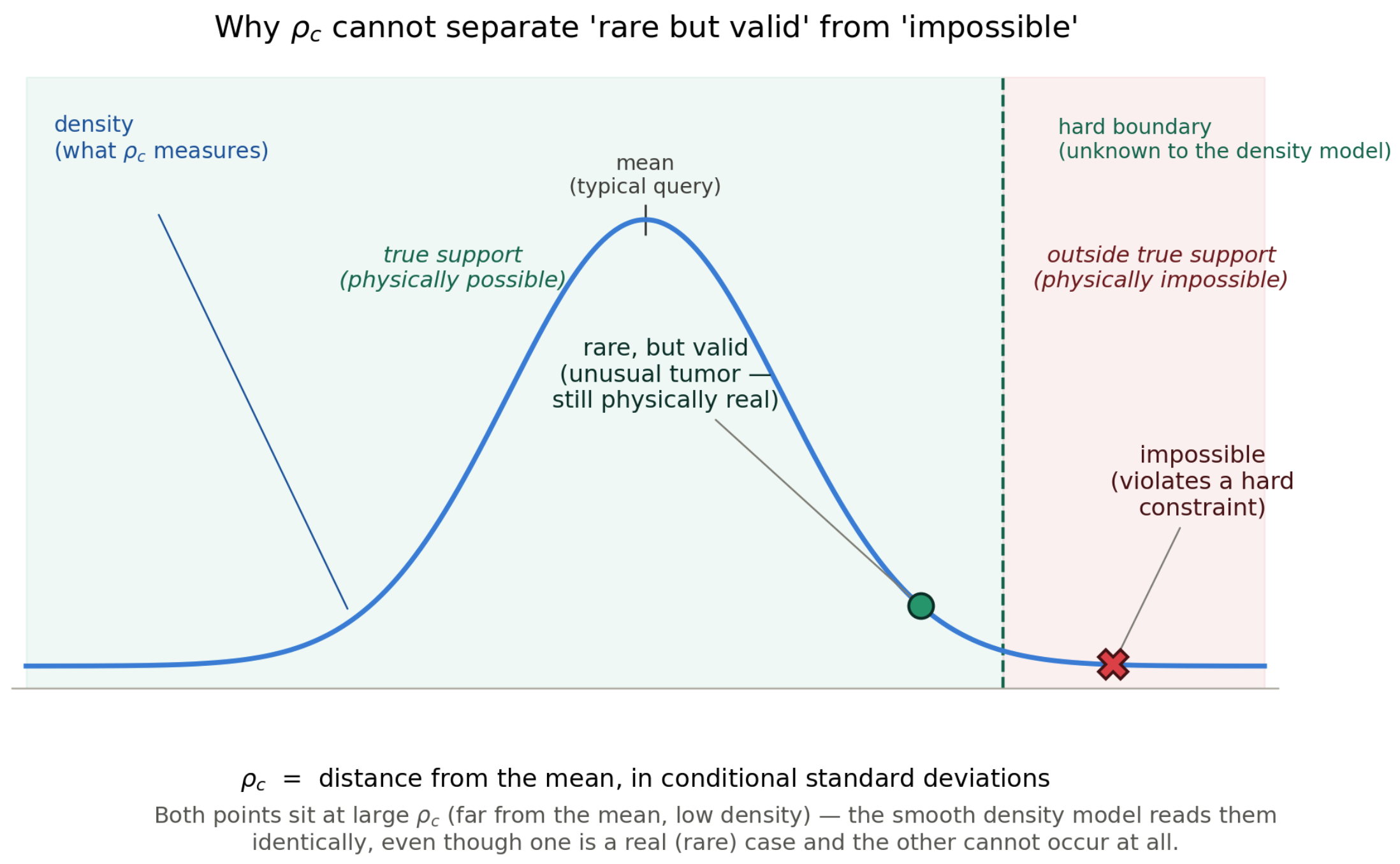}
\end{center}
\caption{The Mahalanobis-distance dilemma: $\rcond$ is a density-based
measure, so it assigns the same large value to an impossible attribute
combination (outside the support) and to a rare-but-valid one (inside
the support at low density).  The two cases require different responses
from the generator but are indistinguishable from $\rcond$ alone.}
\label{fig:rho-dilemma}
\end{figure}

\paragraph{Takeaways.}
\begin{itemize}
    \item $\rcond$ cannot distinguish an impossible combination from a
    rare-but-valid one --- both register as ``far from the conditional
    mean,'' since a density-based measure has no notion of a hard support
    boundary.

    \item A realism gate used in isolation rewards the wrong behaviour:
    it favours generators that ignore atypical requests
    (\textbf{anchored}, \textbf{copier}) over generators that faithfully
    compose rare, legitimate combinations (\textbf{compositional}),
    inverting the intended incentive.

    \item Obedience and realism must therefore be reported
    \emph{jointly}: a model deserves credit only when it both follows the
    query and remains on-manifold, not for satisfying either criterion
    alone.

    \item Even under a highly atypical query, an obedient generator
    with moderate anchoring (\textbf{default}) can recover much of the
    requested rare component while staying near the realism gate.  A
    high off-manifold rate therefore does not necessarily imply that the
    generated sample is unrealistic --- it may instead reflect a rare but
    genuine attribute combination that the density-based gate cannot
    distinguish from an impossible one.
\end{itemize}

\paragraph{Rare real requests.}
\label{app:rare-real}
The stress test above uses simulated generators. We now test the trained generators on real
rare requests, which are valid by construction. From the held-out test set, which the generators
never saw, we rank real examples by their statistical atypicality $\rho$
(Eq.~\ref{eq:rho-main}) and form two groups: \emph{typical requests}, the $50$ examples with
$\rho$ closest to the median, and \emph{rare requests}, the examples in the top $10\%$ of $\rho$
($31$ lesions, $31$ shapes, $50$ molecules). Each example's full attribute vector is given to the
generator as the request ($5$ samples per lesion, $10$ per shape, $50$ per molecule), and the
outputs are scored with the metrics of Sec.~\ref{sec:framework}. As a reference, we also score the
requested real examples themselves, i.e.\ what a perfect generator would reach: a generated rare
sample should be about as unusual, realistic and novel as the real example it was asked for
(Table~\ref{tab:rare-real}).

\begin{table*}[t]
\centering
\footnotesize
\caption{Rare real requests. \emph{Generated}: outputs of the generator for typical or rare real
held-out examples used as requests. \emph{Real}: the same requested examples, scored directly
(what a perfect generator would reach). $\bar\rho$: statistical atypicality of the requests.
Obedience is undefined for the real examples.}
\label{tab:rare-real}
\setlength{\tabcolsep}{4pt}
\renewcommand{\arraystretch}{0.9}
\begin{tabular}{lrrrrrrr}\toprule
 & Request & \multicolumn{3}{c}{Obedience} & \multicolumn{2}{c}{Realism} & Novelty\\
 \cmidrule(lr){2-2}\cmidrule(lr){3-5}\cmidrule(lr){6-7}\cmidrule(lr){8-8}
Lesions, \texttt{fo\_mean} & $\bar\rho$ & slope$\to\!1$ & bias$\to\!0$ & CCC$\!\uparrow$ & off-M.\% & $P_{\mathrm{app}}\!\to\!.68$ & copy\%$\!\downarrow$\\\midrule
typical, generated & 5.28  & +1.19 & $-$.36 & .87 & 4.0  & .61 & 22.8\\
typical, real      &       &       &        &     & 0.0  & .70 & 26.0\\\midrule
rare, generated    & 12.98 & +.90  & $-$.36 & .85 & 59.4 & \textbf{.27} & 11.6\\
rare, real         &       &       &        &     & 58.1 & .65 & 16.1\\\bottomrule
\end{tabular}
\par\vspace{4pt}
\begin{tabular}{lrrrrrrr}\toprule
 & Request & \multicolumn{3}{c}{Obedience} & \multicolumn{2}{c}{Realism} & Novelty\\
 \cmidrule(lr){2-2}\cmidrule(lr){3-5}\cmidrule(lr){6-7}\cmidrule(lr){8-8}
Shape, \texttt{sphericity} & $\bar\rho$ & slope$\to\!1$ & bias$\!\downarrow$ & CCC$\!\uparrow$ & off-M.\% & drift$\!\downarrow$ & copy\%$\!\downarrow$\\\midrule
typical, generated & 1.93 & .75 & .30 & .80 & 0.0  & .50 & 51.0\\
typical, real      &      &     &     &     & 0.0  &     & 46.0\\\midrule
rare, generated    & 4.06 & .72 & .25 & .89 & \textbf{12.6} & \textbf{.73} & \textbf{55.5}\\
rare, real         &      &     &     &     & 51.6 &     & 32.3\\\bottomrule
\end{tabular}
\par\vspace{4pt}
\begin{tabular}{lrrrrrr}\toprule
 & Request & \multicolumn{3}{c}{Obedience} & Realism & Novelty\\
 \cmidrule(lr){2-2}\cmidrule(lr){3-5}\cmidrule(lr){6-6}\cmidrule(lr){7-7}
Molecules, \texttt{HeavyAtoms} & $\bar\rho$ & slope$\to\!1$ & bias$\to\!0$ & CCC$\!\uparrow$ & valid\%$\!\uparrow$ & copy\%$\!\downarrow$\\\midrule
typical, generated & 3.31 & +.99 & +.05 & 1.00 & 75 & 16.8\\
typical, real      &      &      &      &      & 100 & 38.0\\\midrule
rare, generated    & 5.37 & +.99 & +.05 & 1.00 & \textbf{55} & 12.1\\
rare, real         &      &      &      &      & 100 & 50.0\\\bottomrule
\end{tabular}
\end{table*}

\paragraph{Results on rare real requests.}
\emph{Obedience:} the generators follow rare requests as closely as typical ones (CCC
$.85/.89/1.00$ vs.\ $.87/.80/1.00$), so rarity does not make them ignore the request.
\emph{Realism:} the outputs are less realistic than the rare real examples they were asked for.
Rare lesions are as unusual as the requested ones (off-M.\ $59.4$ vs.\ $58.1\%$) but look far less
real ($P_{\mathrm{app}}$ $.27$ vs.\ $.65$); rare shapes are pulled back toward typical ones
(off-M.\ $12.6$ vs.\ $51.6\%$, with higher companion drift, $.73$ vs.\ $.50$); and only $55\%$ of
rare molecules are valid, against $75\%$ for typical requests. \emph{Novelty:} rare lesions and
molecules copy less than the requested real examples ($11.6$ vs.\ $16.1\%$; $12.1$ vs.\ $50.0\%$),
whereas rare shapes copy more ($55.5$ vs.\ $32.3\%$), consistent with the generator falling back
on typical training shapes. A test with typical requests only, such as \textsc{cofat}, cannot
reveal this weakness; rare real requests are therefore a necessary complement.
\subsubsection{Response-Side Theory }
\label{sec:response-theory}
The response-side analysis first
formalizes the response achieved and the obedience--realism tradeoff, then identifies the necessary and sufficient conditions required for achieving both obedience and realism. 

\paragraph{Response Formalization}
\label{sec:responder}
We formalize the response of a conditional generator using a minimal
Tikhonov-regularized abstraction \citep{tikhonov1963,hoerl1970} demonstrating an obedience-realism tradeoff. Let $\cvec$
denote the requested change, $\avec$ the achieved response, $\Gmat$ the ideal
request-to-response map of the model's generator, and $\Rmat\succ0$ the training-distribution correlation matrix. We define
\begin{equation}
\avec(\cvec)
=
\arg\min_{\avec}
\underbrace{\|\avec-\Gmat\cvec\|^2}_{\text{obedience}}
+
\underbrace{\kappa\,\avec^\top\Rmat^{-1}\avec}_{\text{realism}}
=
\underbrace{\Rmat(\Rmat+\kappa I)^{-1}}_{=:\,\Mmat}\Gmat\cvec ,
\label{eq:responder}
\end{equation}
where $\Mmat:=\Rmat(\Rmat+\kappa I)^{-1}$ and $\kappa\geq0$ controls the
strength of the distributional anchor. The matrix $\Gmat$ captures the model's
inherent obedience, with $\Gmat=I$ denoting perfect obedience. Total obedience
combines the model's intrinsic obedience $G$ with query dependence $\Rj$,
where $\Rj=0$ indicates independent attributes and $\Rj>0$ indicates dependence.
\begin{proof}
The objective is strictly convex in $\avec$ since $\Rmat\succ0$ and
$\kappa\geq0$. Setting its gradient to zero gives
$(I+\kappa\Rmat^{-1})\avec=\Gmat\cvec$, and multiplying by $\Rmat$ yields
$(\Rmat+\kappa I)\avec=\Rmat\Gmat\cvec$. Since $\Rmat+\kappa I$ is invertible,
we obtain $\avec=\Rmat(\Rmat+\kappa I)^{-1}\Gmat\cvec=\Mmat\Gmat\cvec$.
\end{proof}

\paragraph{Necessary and Sufficient Conditions for Joint Obedience--Realism}
\label{sec:conditions}

We study when a controllable model produces responses that are both \emph{obedient} to the query and \emph{realistic} under the training distribution. The limiting cases illustrate the failure modes.

\paragraph{Condition 1: Nontrivial attribute dependence.}
A model's obedience depends on its intrinsic, unknown obedience $G$ and the query $\cvec$. COFAT exploits conditional dependencies in the training distribution $\Rj$ by fixing non-swept attributes at their conditional means. If the swept attribute $j$ is independent of the others, $\Rj=0$, then $\Rmat_{\cdot j}=\ee_j$,
and COFAT reduces to OFAT:
\begin{equation}
\Rj=0
\;\implies\;
\cvec_{\textsc{COFAT}}
=
\cvec_{\textsc{OFAT}}
=
\alpha\,\ee_j,
\qquad
\forall\,\kappa,G.
\label{eq:cofat-ofat-independent}
\end{equation}
Thus, with no attribute dependence, COFAT cannot exploit the training distribution to improve obedience, regardless of $G$ or $\kappa$. Here, $G$ is unknown and is estimated only from the training data.

\paragraph{Condition 2: Positive realism regularization.}
Conversely, suppose the model is moderately obedient. The parameter $\kappa$ controls the pull toward the real distribution. When $\kappa=0$, this regularization vanishes and
\begin{equation}
\Mmat
=
\Rmat(\Rmat+\kappa I)^{-1}
\Big|_{\kappa=0}
=
\Rmat\Rmat^{-1}
=
I.
\label{eq:responder-solution}
\end{equation}
Hence, the model may remain obedient but is no longer constrained toward realism.

Together, these cases imply that joint obedience--realism requires both nontrivial attribute dependence and positive realism regularization, i.e., $\Rj\neq0$ and $\kappa>0$. If $\Rj=0$, COFAT collapses to OFAT; if $\kappa=0$, the response is obedient but non-realistic.


\providecommand{\cvec}{\mathbf{c}}
\providecommand{\avec}{\mathbf{a}}
\providecommand{\bvec}{\mathbf{b}}
\providecommand{\ee}{\mathbf{e}}
\providecommand{\Rmat}{\mathbf{R}}
\providecommand{\Qmat}{\mathbf{Q}}
\providecommand{\Mmat}{\mathbf{M}}
\providecommand{\Gmat}{\mathbf{G}}
\providecommand{\Sig}{\boldsymbol{\Sigma}}
\providecommand{\rcond}{\rho_{\mathrm{cond}}}

\subsubsection{Synthetic Experiment D: Mathematical Derivation}
\label{app:synthetic-derivation}

The synthetic experiment isolates the effect of query design from
generator quality by pairing a near-perfect generator with attribute
spaces of increasing correlation.  We derive the measured obedience
(slope) in closed form for both OFAT-$\mu$ and COFAT, showing that
the gap is fully explained by the correlation structure.

\paragraph{Correlation matrix construction.}
Sample a fixed $d\times m$ loading matrix $\Lambda$ ($d=20$, $m=3$)
with entries drawn i.i.d.\ from $\mathcal{N}(0,1)$.  For a scalar
$\omega\in[0,1)$, define the raw covariance
\begin{equation}
  \boldsymbol{\Sigma}(\omega)
  = \omega^2\,\Lambda\Lambda^\top + \mathbf{I}_d,
  \label{eq:synth-cov}
\end{equation}
and normalize to unit diagonal:
\begin{equation}
  \Rmat(\omega)
  = \mathbf{D}(\omega)^{-1/2}\,\boldsymbol{\Sigma}(\omega)\,
    \mathbf{D}(\omega)^{-1/2},
  \qquad
  \mathbf{D}(\omega)=\operatorname{diag}\!\bigl(\boldsymbol{\Sigma}(\omega)\bigr).
  \label{eq:synth-R}
\end{equation}
At $\omega=0$, $\Rmat=\mathbf{I}$ (independent attributes).
As $\omega\to1$, the off-diagonal entries grow and the average redundancy
$\overline{R_s^2}$ approaches~1.

\paragraph{Response model.}
We model a near-perfect generator via the linear response
\begin{equation}
  \avec = \Mmat\,\cvec,
  \qquad
  \Mmat = \Rmat\bigl(\Rmat+\kappa\mathbf{I}\bigr)^{-1},
  \quad \kappa=0.05.
  \label{eq:synth-M}
\end{equation}
This has a Bayesian interpretation: if the latent attribute vector has
prior $\mathcal{N}(\mathbf{0},\Rmat)$ and the query $\cvec$ is observed
with isotropic noise $\kappa\mathbf{I}$, then $\Mmat\cvec$ is the
posterior mean.  The generator attempts to deliver $\cvec$ exactly
($\Gmat=\mathbf{I}$), but the correlation structure pulls the response
toward the data manifold by an amount controlled by~$\kappa$.  When
$\kappa\to0$, $\Mmat\to\mathbf{I}$ and the generator is perfectly
obedient on \emph{every} query.  For small $\kappa>0$, obedience
depends on the spectral structure of $\Rmat$ and, crucially, on the
query~$\cvec$.

\paragraph{Spectral form.}
Let $\Rmat=\mathbf{U}\boldsymbol{\Delta}\mathbf{U}^\top$ be the
eigendecomposition, with eigenvalues $\lambda_1\ge\cdots\ge\lambda_d>0$
and orthonormal eigenvectors.  Then
\begin{equation}
  \Mmat
  = \mathbf{U}\,
    \operatorname{diag}\!\Bigl(\frac{\lambda_j}{\lambda_j+\kappa}\Bigr)
    \mathbf{U}^\top.
  \label{eq:synth-M-spectral}
\end{equation}
The diagonal entry and column product needed below are:
\begin{equation}
  M_{ss}
  = \sum_{j=1}^{d}\frac{\lambda_j}{\lambda_j+\kappa}\,U_{sj}^2,
  \qquad
  [\Mmat\Rmat]_{ss}
  = \sum_{j=1}^{d}\frac{\lambda_j^2}{\lambda_j+\kappa}\,U_{sj}^2,
  \label{eq:Mss-MRss}
\end{equation}
using $\sum_j U_{sj}^2=1$ (orthonormality) and $R_{ss}=\sum_j\lambda_j\,U_{sj}^2=1$ (unit diagonal).

\paragraph{OFAT-$\mu$ slope.}
The OFAT query sets $c_s=\alpha$ and $\cvec_{-s}=\mathbf{0}$
(Eq.~\ref{eq:ofat-main}), i.e.\ $\cvec^{\textsc{ofat}}=\alpha\ee_s$.
The realized value of attribute~$s$ is
\begin{equation}
  a_s^{\textsc{ofat}}
  = [\Mmat\,\alpha\ee_s]_s
  = \alpha\,M_{ss}
  = \alpha\sum_{j=1}^{d}\frac{\lambda_j}{\lambda_j+\kappa}\,U_{sj}^2.
  \label{eq:ofat-response}
\end{equation}
Since the sweep varies $\alpha$ and the response is linear in $\alpha$,
the measured slope is
\begin{equation}
  \boxed{%
    \mathrm{slope}_s^{\textsc{ofat}}
    = M_{ss}
    = \sum_{j=1}^{d}\frac{\lambda_j}{\lambda_j+\kappa}\,U_{sj}^2.
  }
  \label{eq:ofat-slope}
\end{equation}
\textbf{Independent case} ($\omega=0$).
$\Rmat=\mathbf{I}$, so all $\lambda_j=1$ and
$\mathrm{slope}_s^{\textsc{ofat}}=1/(1+\kappa)=1/1.05\approx0.952$.

\textbf{High-redundancy case} ($\omega\to1$).
The factor model concentrates most of the variance into $m=3$ large
eigenvalues; the remaining $d-m=17$ eigenvalues shrink toward zero.
For any small eigenvalue $\lambda_j\ll\kappa$,
$\lambda_j/(\lambda_j+\kappa)\approx\lambda_j/\kappa\approx0$.
Because $\sum_j U_{sj}^2=1$, eigenvectors associated with small
eigenvalues generically carry non-negligible weight~$U_{sj}^2$, and
their near-zero factors drag $M_{ss}$ well below~1.

\paragraph{COFAT slope.}
The COFAT query sets $\cvec^{\textsc{cofat}}=\alpha\Rmat_{\cdot s}$
(Eq.~\ref{eq:cofat-main-2}), so $c_s=\alpha R_{ss}=\alpha$ and
$\cvec_{-s}=\alpha\bvec$.  The realized value of attribute~$s$ is
\begin{equation}
  a_s^{\textsc{cofat}}
  = [\Mmat\,\alpha\Rmat_{\cdot s}]_s
  = \alpha\,[\Mmat\Rmat]_{ss}
  = \alpha\sum_{j=1}^{d}\frac{\lambda_j^2}{\lambda_j+\kappa}\,U_{sj}^2,
  \label{eq:cofat-response}
\end{equation}
where we used $\Rmat_{\cdot s}=\mathbf{U}\boldsymbol{\Delta}\mathbf{U}^\top\ee_s$
and Eq.~\eqref{eq:Mss-MRss}.  The measured slope is
\begin{equation}
  \mathrm{slope}_s^{\textsc{cofat}}
  = [\Mmat\Rmat]_{ss}
  = \sum_{j=1}^{d}\frac{\lambda_j^2}{\lambda_j+\kappa}\,U_{sj}^2.
  \label{eq:cofat-slope-raw}
\end{equation}

\paragraph{Key identity linking the two slopes.}
We decompose each eigenvalue term:
\[
  \frac{\lambda_j^2}{\lambda_j+\kappa}
  = \frac{\lambda_j(\lambda_j+\kappa)-\kappa\lambda_j}{\lambda_j+\kappa}
  = \lambda_j - \kappa\,\frac{\lambda_j}{\lambda_j+\kappa}.
\]
Substituting into Eq.~\eqref{eq:cofat-slope-raw} and using
$\sum_j\lambda_j\,U_{sj}^2=R_{ss}=1$:
\begin{equation}
  \boxed{%
    \mathrm{slope}_s^{\textsc{cofat}}
    = \underbrace{\sum_j\lambda_j\,U_{sj}^2}_{R_{ss}\,=\,1}
      \;-\;\kappa\underbrace{\sum_j\frac{\lambda_j}{\lambda_j+\kappa}\,U_{sj}^2}
        _{M_{ss}\,=\,\mathrm{slope}_s^{\textsc{ofat}}}
    = 1-\kappa\,\mathrm{slope}_s^{\textsc{ofat}}.
  }
  \label{eq:slope-identity}
\end{equation}
Equivalently, in matrix form, the identity
$\lambda_j^2/(\lambda_j+\kappa)=\lambda_j-\kappa\lambda_j/(\lambda_j+\kappa)$
applied to all eigenvalues simultaneously gives
\begin{equation}
  \Mmat\Rmat
  = \Rmat^2(\Rmat+\kappa\mathbf{I})^{-1}
  = \Rmat - \kappa\Mmat.
  \label{eq:MR-identity}
\end{equation}

\paragraph{Analysis of the identity.}
Equation~\eqref{eq:slope-identity} reveals three properties:

\begin{enumerate}
\item \textbf{Independent attributes} ($\omega=0$, all $\lambda_j=1$).
Both slopes are $1/(1+\kappa)=0.952$, and the identity confirms:
$0.952 = 1 - 0.05\times 0.952\;\checkmark$.

\item \textbf{High redundancy} ($\omega\to1$).
The OFAT slope $M_{ss}$ drops (e.g., to $0.149$).  The COFAT slope
$1-\kappa\,M_{ss}$ remains near~1:
\[
  \mathrm{slope}^{\textsc{cofat}}
  = 1 - 0.05\times 0.149
  = 0.993.
\]

\item \textbf{Bounds.}
Since $0<M_{ss}\le 1/(1+\kappa)$, the COFAT slope satisfies
\begin{equation}
  \frac{1}{1+\kappa}
  \;\le\;\mathrm{slope}^{\textsc{cofat}}
  \;\le\;1.
  \label{eq:cofat-bounds}
\end{equation}
For $\kappa=0.05$, the COFAT slope is always
in $[0.952,\,1]$.  In contrast, the OFAT slope $M_{ss}$ can fall
to arbitrarily small values as the smallest eigenvalue of $\Rmat$
shrinks relative to~$\kappa$.
\end{enumerate}

\paragraph{Why COFAT is immune to redundancy.}
The OFAT query $\alpha\ee_s$ projects onto \emph{all} eigenvectors of
$\Rmat$, including those with $\lambda_j\ll\kappa$ whose response is
heavily attenuated ($\lambda_j/(\lambda_j+\kappa)\approx0$).  Each such
direction contributes $U_{sj}^2$ weight to the slope sum, dragging it
down.

The COFAT query $\alpha\Rmat_{\cdot s}$ pre-multiplies by
$\Rmat$, which scales each eigenvector by its eigenvalue $\lambda_j$.
Small-eigenvalue directions receive weight proportional to
$\lambda_j^2\,U_{sj}^2$ instead of $\lambda_j\,U_{sj}^2$, suppressing
their contribution quadratically.  The surviving response is dominated
by the large-eigenvalue (data-supported) directions, which the generator
handles well.  This is precisely why conditioning companions on the
swept target (Proposition~\ref{prop:optimal-main}) removes the
query-induced obedience penalty: the query no longer asks the generator
to produce attribute combinations that lie outside the correlation
structure of the training data.

\paragraph{Average slope across attributes.}
The reported slopes are averaged over all $d$ swept attributes:
\begin{equation}
  \overline{\mathrm{slope}}^{\textsc{ofat}}
  = \frac{1}{d}\sum_{s=1}^{d}M_{ss}
  = \frac{1}{d}\operatorname{tr}(\Mmat)
  = \frac{1}{d}\sum_{j=1}^{d}\frac{\lambda_j}{\lambda_j+\kappa},
  \label{eq:avg-slope-ofat}
\end{equation}
\begin{equation}
  \overline{\mathrm{slope}}^{\textsc{cofat}}
  = 1 - \kappa\,\overline{\mathrm{slope}}^{\textsc{ofat}}
  = 1 - \frac{\kappa}{d}\sum_{j=1}^{d}\frac{\lambda_j}{\lambda_j+\kappa}.
  \label{eq:avg-slope-cofat}
\end{equation}
The OFAT average slope is the mean eigenvalue shrinkage factor.
Under high redundancy, $m$ eigenvalues are large
($\lambda_j/(\lambda_j+\kappa)\approx1$) and the remaining $d-m$ are
small ($\approx0$), giving
$\overline{\mathrm{slope}}^{\textsc{ofat}}\approx m/d = 3/20=0.15$,
matching the reported~$0.149$.  The COFAT average slope is
$1-0.05\times 0.15=0.993$, matching the reported~$0.993$.

\begin{figure}[t]
\begin{center}
\includegraphics[width=\textwidth]{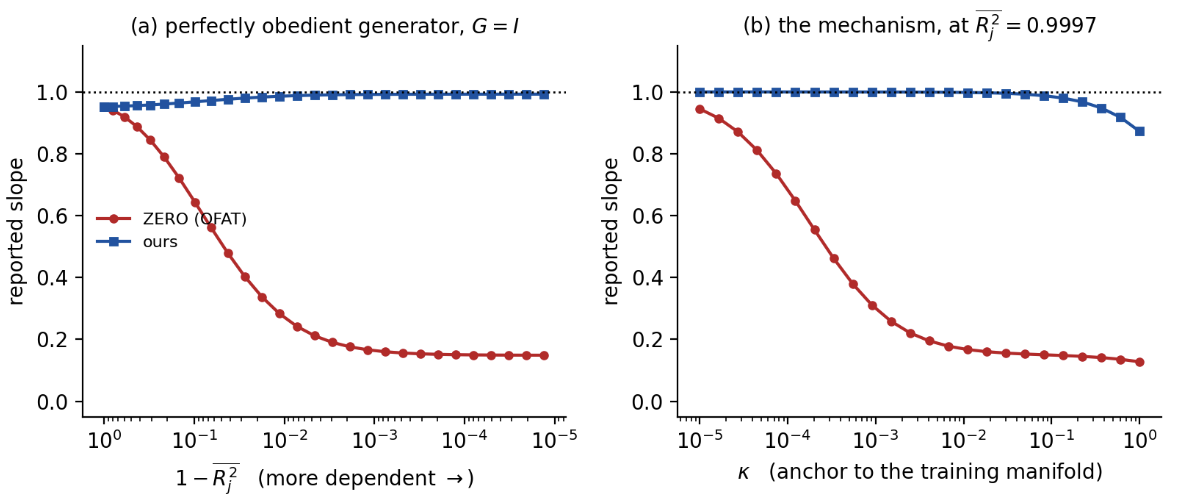}
\end{center}
\caption{Results of a synthetic generator $g$ that is perfectly obedient on feasible request. (a) Obedience decreases for OFAT as attribute redundancy increases, while COFAT remains near-perfect. (b) At fixed high redundancy, increasing realism strength $\kappa$ widens the gap between OFAT and COFAT}
\label{fig:synthetic}
\end{figure}

\paragraph{Panel (a): Varying redundancy at fixed $\kappa$.}
Figure~\ref{fig:synthetic}(a) fixes $\kappa=0.05$ and sweeps
$\omega$ from $0$ (independent) to near~$1$ (highly redundant).
The $x$-axis plots $1-\overline{R_s^2}$ on a log scale
(decreasing~$=$~more dependent).

At high redundancy the factor model yields $m$ large eigenvalues
$\lambda_j\gg\kappa$ and $d-m$ small ones $\lambda_j\ll\kappa$.
From Eq.~\eqref{eq:avg-slope-ofat}:
\begin{equation}
  \overline{\mathrm{slope}}^{\textsc{ofat}}
  \;\approx\;
  \frac{1}{d}\!\left(\,
    \underbrace{\sum_{j=1}^{m}1}_{m\text{ large }\lambda_j}
    +\underbrace{\sum_{j=m+1}^{d}0}_{(d{-}m)\text{ small }\lambda_j}
  \right)
  = \frac{m}{d},
  \label{eq:ofat-plateau}
\end{equation}
which for $m{=}3$, $d{=}20$ gives the $\approx0.15$ plateau visible in
the red curve.  COFAT (Eq.~\eqref{eq:avg-slope-cofat}) stays near~$1$
throughout because $\kappa\cdot m/d$ is small.

\paragraph{Panel (b): Varying $\kappa$ at fixed high redundancy.}
Figure~\ref{fig:synthetic}(b) fixes $\overline{R_s^2}=0.9997$
(so $1{-}\overline{R_s^2}\approx3\times10^{-4}$) and sweeps $\kappa$
from $10^{-5}$ to $10^{0}$.  The eigenvalue spectrum is now fixed:
$m=3$ eigenvalues of order $\lambda_{\max}$ and $d{-}m=17$ eigenvalues
of order $\lambda_{\min}\ll1$.  Both slopes are functions of $\kappa$
alone.

\emph{Three regimes emerge:}

\textbf{Regime~I:} $\kappa\ll\lambda_{\min}$.  All shrinkage factors
$\lambda_j/(\lambda_j+\kappa)\approx1$, so
$\overline{\mathrm{slope}}^{\textsc{ofat}}\approx1$ and
$\overline{\mathrm{slope}}^{\textsc{cofat}}\approx1-\kappa\approx1$.
Both curves hug the dotted line at~$1$.

\textbf{Regime~II:} $\lambda_{\min}\ll\kappa\ll\lambda_{\max}$.
The $d{-}m$ small eigenvalues are attenuated
($\lambda_j/(\lambda_j+\kappa)\approx0$) while the $m$ large ones
remain unaffected ($\approx1$).  Substituting into
Eqs.~\eqref{eq:avg-slope-ofat}--\eqref{eq:avg-slope-cofat}:
\begin{align}
  \overline{\mathrm{slope}}^{\textsc{ofat}}
  &\approx \frac{m}{d}
   = 0.15,
  \label{eq:ofat-regime2}\\[4pt]
  \overline{\mathrm{slope}}^{\textsc{cofat}}
  &\approx 1-\kappa\,\frac{m}{d}
  \approx 1,
  \qquad\text{(since $\kappa\cdot m/d\ll1$).}
  \label{eq:cofat-regime2}
\end{align}
This is the wide plateau in the red curve where OFAT has already
collapsed but COFAT remains near-perfect.

\textbf{Regime~III:} $\kappa\gtrsim\lambda_{\max}$.
Now even the large eigenvalues are attenuated:
$\lambda_j/(\lambda_j+\kappa)\approx\lambda_j/\kappa$.
Both slopes decrease:
\begin{align}
  \overline{\mathrm{slope}}^{\textsc{ofat}}
  &\approx \frac{1}{d\kappa}\sum_{j}\lambda_j
   = \frac{\operatorname{tr}(\Rmat)}{d\kappa}
   = \frac{1}{\kappa},
  \label{eq:ofat-regime3}\\[4pt]
  \overline{\mathrm{slope}}^{\textsc{cofat}}
  &= 1 - \kappa\,\overline{\mathrm{slope}}^{\textsc{ofat}}
  \approx 1-\frac{\kappa}{\kappa}
  \;\to\; 0.
  \label{eq:cofat-regime3-wrong}
\end{align}
The last line uses $\operatorname{tr}(\Rmat)=d$ (correlation matrix),
so $\overline{\mathrm{slope}}^{\textsc{ofat}}\to1/\kappa$ and
$\overline{\mathrm{slope}}^{\textsc{cofat}}\to1-1=0$ in the extreme
limit.  In practice $\kappa=1$ is the largest value tested, the
large eigenvalues satisfy $\lambda_{\max}\gg1$
(e.g.\ $\lambda_{\max}\sim10$--$15$ for $d{=}20$, $m{=}3$), so
Regime~III is only partially entered and the COFAT slope drops
to $\approx0.88$ rather than zero, as visible in the figure.

\textbf{Summary.}  The $\kappa$-sweep confirms that COFAT's advantage
comes from suppressing the query's projection onto small-eigenvalue
directions (Regime~II).  Only when $\kappa$ overwhelms even the
dominant eigenvalues (Regime~III) does COFAT begin to degrade---but
it still maintains a strictly higher slope than OFAT at every~$\kappa$.

\subsubsection{Agreement between conditional atypicality and the anomaly rate}
\label{app:rho-anomaly}

\paragraph{Motivation.}
Conditional atypicality $\rho_c$ (Lemma~\ref{lem:split}) is built from the mean and covariance
only. It can therefore misjudge a request: an unsupported combination can have a small $\rho_c$,
and a rare but valid one a large $\rho_c$. The anomaly rate An.\%
(Eq.~\ref{eq:conditional-anomaly}) checks empirical support directly and uses no distributional
model. We measure how often the two disagree on the requests used in this paper.

\paragraph{Setup.}
We use all $500$ requests of the paper: $10$ target attributes $\times$ $10$ query designs
$\times$ $5$ levels ($p_{10}$--$p_{90}$). For each request we compute $\rho_c$ and $\kappa$, the
continuous score behind An.\% (Eq.~\ref{eq:conditional-anomaly}), i.e.\ the distance between the
request's companions and those of its $k{=}50$ nearest real training samples. For each target
attribute, we report the Spearman rank correlation $r_s$ between $\rho_c$ and $\kappa$ over its
$50$ requests ($1$ = both rank the requests identically). No generator is involved; only the
requests are tested.

\begin{table}[t]
\centering
\small
\caption{Agreement between conditional atypicality $\rho_c$ and the model-free score $\kappa$
behind An.\% (Spearman $r_s$ over the $50$ requests of each target attribute), and the anomaly
rate of \textsc{cofat} and \textsc{cofat-n} for the same attribute (from the result tables).}
\label{tab:rho-anomaly}
\begin{tabular}{llccc}
\toprule
& & & \multicolumn{2}{c}{An.\%$\downarrow$} \\
\cmidrule(lr){4-5}
Experiment & Target attribute & $r_s(\rho_c,\kappa)\uparrow$ & \textsc{cofat} & \textsc{cofat-n} \\
\midrule
A: Appearance & \texttt{fo\_mean}       & .67 & 0   & 0 \\
              & \texttt{glcm\_contrast} & .66 & 0   & 0 \\
              & \texttt{glrlm\_SRE}     & .32 & 80  & 0 \\
\midrule
B: Shape      & \texttt{sphericity}     & .68 & 100 & 0 \\
              & \texttt{elongation}     & .96 & 0   & 0 \\
              & \texttt{flatness}       & .93 & 0   & 0 \\
              & \texttt{irregularity}   & .48 & 100 & 0 \\
\midrule
C: Molecules  & \texttt{HeavyAtoms}     & .94 & 0   & 0 \\
              & \texttt{BertzCT}        & .90 & 0   & 0 \\
              & \texttt{MolMR}          & .93 & 0   & 0 \\
\bottomrule
\end{tabular}
\end{table}

\paragraph{Results.}
Table~\ref{tab:rho-anomaly} shows that the two checks agree for $8$ of $10$ attributes
($r_s\ge.66$), and almost perfectly for the molecular descriptors, \texttt{elongation} and
\texttt{flatness} ($r_s\ge.90$). They disagree for \texttt{glrlm\_SRE} ($r_s{=}.32$) and
\texttt{irregularity} ($.48$), whose relations with their companions are curved (e.g.,
\texttt{sphericity}$\times$\texttt{irregularity} is constant), a structure a covariance cannot
capture. \textsc{cofat}'s own requests lack support for these two attributes and for the skewed
\texttt{sphericity} (An.\ $80$--$100\%$ despite $\bar\rho_c{=}0$;
Tables~\ref{tab:shape-main-v2}, \ref{tab:shape-irreg-v2} and~\ref{tab:radiomics-sre-v2}), while
\textsc{cofat-n}, which handles non-Gaussian attributes with a Gaussian copula
(Sec.~\ref{sec:cofat-correlation}), brings all three to $0\%$. For the other seven attributes,
\textsc{cofat} has An.\ $0\%$.

\paragraph{Reading the two checks together.}
If both checks pass, the request is typical; if both fail, it should not be used. If only An.\%
passes, the request is rare but supported by real data. If only $\rho_c$ passes, the request
matches the mean and covariance but has no similar real samples, so $\rho_c$ alone is not enough.
We therefore recommend reporting An.\% alongside $\rho$ and $\rho_c$, and switching to
\textsc{cofat-n} whenever An.\% flags \textsc{cofat}.

\subsubsection{Sensitivity to the estimated correlations}
\label{app:sensitivity}

\paragraph{Motivation.}
\textsc{cofat} sets the companions to $\alpha\Rmat_{\cdot s}$ (Prop.~\ref{prop:optimal-main}),
with the correlation matrix $\Rmat$ estimated from training data. An inaccurate estimate, from few
samples or noisy attribute measurements, makes the requests less typical than intended. We test
how strongly this affects all four properties.

\paragraph{Setup.}
For the three main target attributes (\texttt{fo\_mean}, \texttt{sphericity},
\texttt{HeavyAtoms}), we estimate $\Rmat$ in two degraded ways: from only $300$, $100$ or $50$
training samples (\emph{few-shot}), or after adding Gaussian noise to every attribute value, with
a variance of $5$, $10$ or $25\%$ of that attribute's variance (\emph{noisy measurements}).
From each estimate we build the \textsc{cofat} requests, pass them to the same trained generators
(paper's models), and score the outputs with all metrics of Tables~\ref{tab:radiomics-main-v2}--%
\ref{tab:mol-arm1-v2} (Table~\ref{tab:sensitivity}).

\begin{table*}[t]
\centering
\footnotesize
\caption{Sensitivity of \textsc{cofat} to errors in the estimated correlations $\Rmat$. Above the
line: \textsc{ofat}-$\mu$ and \textsc{cofat} with $\Rmat$ from the full training set (paper's
models). Below the line: \textsc{cofat} built from $\Rmat$ estimated from fewer training samples
or from noisy attribute values. $\bar\rho$, $\bar\rho_c$: statistical and conditional atypicality
of the requests.}
\label{tab:sensitivity}
\setlength{\tabcolsep}{4pt}
\renewcommand{\arraystretch}{0.9}
\begin{tabular}{lrrrrrrrrr}\toprule
 & \multicolumn{3}{c}{Feasibility} & \multicolumn{3}{c}{Obedience} & \multicolumn{2}{c}{Realism} & Novelty\\
 \cmidrule(lr){2-4}\cmidrule(lr){5-7}\cmidrule(lr){8-9}\cmidrule(lr){10-10}
Lesions, \texttt{fo\_mean} & $\bar\rho\!\downarrow$ & $\bar\rho_c\!\downarrow$ & An.\%$\!\downarrow$ & slope$\to\!1$ & bias$\to\!0$ & CCC$\!\uparrow$ & off-M.\%$\to\!5$ & $P_{\mathrm{app}}\!\to\!.68$ & copy\%$\!\downarrow$\\\midrule
\textsc{ofat}-$\mu$  & 62.78 & 62.77 & 20 & +.09 & +.62 & .07 & 3.8 & .63 & 33.1\\
\textsc{cofat}, full data & .85 & 0 & 0 & +.94 & $-$.03 & .66 & 5.9 & .57 & 26.9\\\midrule
300 samples  & 1.03 & .65 & 0 & +.87 & $-$.04 & .64 & 6.2 & .57 & 27.6\\
100 samples  & 1.23 & .91 & 0 & +.77 & +.04 & .54 & 7.5 & .57 & 26.5\\
50 samples   & 1.01 & .61 & 0 & +1.04 & $-$.07 & .66 & 7.8 & .55 & 26.0\\
noise 5\%    & 3.40 & 3.30 & 0 & +.91 & +.01 & .65 & 5.4 & .57 & 26.9\\
noise 10\%   & 6.01 & 5.96 & 0 & +.87 & +.05 & .65 & 4.9 & .57 & 27.4\\
noise 25\%   & 12.65 & 12.63 & 0 & +.78 & +.15 & .62 & 3.9 & .58 & 27.8\\\bottomrule
\end{tabular}
\par\vspace{4pt}
\begin{tabular}{lrrrrrrrrr}\toprule
 & \multicolumn{3}{c}{Feasibility} & \multicolumn{4}{c}{Obedience} & Realism & Novelty\\
 \cmidrule(lr){2-4}\cmidrule(lr){5-8}\cmidrule(lr){9-9}\cmidrule(lr){10-10}
Shape, \texttt{sphericity} & $\bar\rho\!\downarrow$ & $\bar\rho_c\!\downarrow$ & An.\%$\!\downarrow$ & slope$\to\!1$ & bias$\!\downarrow$ & CCC$\!\uparrow$ & drift$\!\downarrow$ & off-M.\% & copy\%$\!\downarrow$\\\midrule
\textsc{ofat}-$\mu$  & 2.47 & 2.31 & 100 & .38 & .21 & .58 & .50 & 0.0 & 50.8\\
\textsc{cofat}, full data & .87 & .00 & 100 & .86 & .29 & .90 & .52 & 0.0 & 45.4\\\midrule
300 samples  & .88 & .13 & 100 & .87 & .29 & .90 & .52 & 0.0 & 45.4\\
100 samples  & .87 & .13 & 100 & .87 & .29 & .90 & .52 & 0.0 & 45.7\\
50 samples   & .92 & .30 & 87  & .84 & .29 & .89 & .50 & 0.0 & 45.7\\
noise 5\%    & .87 & .11 & 87  & .85 & .29 & .89 & .51 & 0.0 & 46.7\\
noise 10\%   & .89 & .20 & 60  & .83 & .28 & .89 & .51 & 0.0 & 45.8\\
noise 25\%   & .97 & .44 & 100 & .79 & .27 & .88 & .50 & 0.0 & 47.1\\\bottomrule
\end{tabular}
\par\vspace{4pt}
\begin{tabular}{lrrrrrrrr}\toprule
 & \multicolumn{3}{c}{Feasibility} & \multicolumn{3}{c}{Obedience} & Realism & Novelty\\
 \cmidrule(lr){2-4}\cmidrule(lr){5-7}\cmidrule(lr){8-8}\cmidrule(lr){9-9}
Molecules, \texttt{HeavyAtoms} & $\bar\rho\!\downarrow$ & $\bar\rho_c\!\downarrow$ & An.\%$\!\downarrow$ & slope$\to\!1$ & bias$\to\!0$ & CCC$\!\uparrow$ & valid\%\,($p_{10}/p_{90}$)$\uparrow$ & copy\%$\!\downarrow$\\\midrule
\textsc{ofat}-$\mu$  & 4.36 & 4.29 & 40 & +1.57 & $-$.22 & .86 & 0/0 & 11.6\\
\textsc{cofat}, full data & .81 & .00 & 0 & +.96 & +.04 & .99 & 82/67 & 14.0\\\midrule
300 samples  & .82 & .16 & 0 & +.96 & +.05 & .99 & 82/66 & 14.5\\
100 samples  & .87 & .33 & 0 & +.96 & +.05 & .99 & 85/66 & 14.5\\
50 samples   & .92 & .45 & 0 & +.92 & +.08 & .98 & 81/60 & 13.5\\
noise 5\%    & .84 & .21 & 0 & +.95 & +.07 & .99 & 80/64 & 14.9\\
noise 10\%   & .90 & .39 & 0 & +.96 & +.05 & .99 & 78/67 & 14.3\\
noise 25\%   & 1.18 & .86 & 0 & +.92 & +.04 & .99 & 74/75 & 13.6\\\bottomrule
\end{tabular}
\end{table*}

\paragraph{Few samples.}
With as few as $50$ training samples, \textsc{cofat}'s requests remain far more typical than
\textsc{ofat}-$\mu$'s (lesions: $\bar\rho_c\le0.91$ vs.\ $62.77$). Shape and molecules are nearly
unaffected (CCC $\ge.89$ and $\ge.98$). On lesions, obedience varies more (CCC $.54$--$.66$) and
the off-manifold rate rises to $7.5$--$7.8\%$ with $100$ or fewer samples, at the edge of the
realism gate; novelty is unchanged. A small dataset therefore suffices to estimate $\Rmat$ for
\textsc{cofat}, with some loss of lesion realism below ${\approx}300$ samples.

\paragraph{Noisy measurements.}
Noise shrinks the estimated correlations toward zero, so \textsc{cofat}'s requests drift toward
\textsc{ofat}-$\mu$'s, with which they coincide at zero correlation
(Sec.~\ref{sec:cofat-correlation}). $\bar\rho_c$ rises steadily with noise (lesions
$0\to12.63$, shape $0\to0.44$, molecules $0\to0.86$) and obedience falls with it (slope
$.94\to.78$, $.86\to.79$, $.96\to.92$). Even at $25\%$ noise, the requests remain far more typical
and obedient than \textsc{ofat}-$\mu$'s, the anomaly rate never exceeds that of full-data
\textsc{cofat}, and realism and novelty are nearly unchanged.

\paragraph{Takeaway.}
Measurement noise, not sample size, is the main risk for \textsc{cofat}: it makes requests less
typical and less obeyed. Reporting $\bar\rho_c$ together with An.\% separates requests that are
merely less typical from requests that lack support.


\subsubsection{Robustness to the guidance scale}
\label{app:guidance}

\paragraph{Setup.}
The guidance scale $\gamma$ sets how strongly the generator is pushed toward the request: higher
values strengthen the response but can cost realism. For each domain's main target attribute, we
regenerate \textsc{ofat}-$\mu$ and \textsc{cofat} at three guidance values in addition to the
paper's setting (paper's models, seed~0). For lesions and shapes, both designs use the same test
lesions or host images, so we report a paired 95\% bootstrap interval for
$\Delta\mathrm{CCC}=\mathrm{CCC}(\textsc{cofat})-\mathrm{CCC}(\textsc{ofat}\text{-}\mu)$
(Table~\ref{tab:guidance}).

\begin{table*}[t]
\centering
\footnotesize
\caption{Results at different guidance scales (paper's models, seed~0; $\ast$~=~the paper's
setting). $\Delta$CCC~=~\textsc{cofat} minus \textsc{ofat}-$\mu$, with paired 95\% bootstrap
interval for lesions and shapes; positive means \textsc{cofat} is better. ---: too few valid levels
to fit. Copy-rate references (real held-out data): $28.4\%$ (lesions), $46.7\%$ (molecules).
\textbf{Bold}~=~better of the two designs.}
\label{tab:guidance}
\setlength{\tabcolsep}{4pt}
\begin{tabular}{lrrrrrrrrrr}\toprule
 & \multicolumn{5}{c}{Obedience} & \multicolumn{2}{c}{Realism} & \multicolumn{2}{c}{Novelty}\\
 \cmidrule(lr){2-6}\cmidrule(lr){7-8}\cmidrule(lr){9-10}
 $\gamma$ & \textsc{ofat}-$\mu$ & \textsc{cofat} & \textsc{ofat}-$\mu$ & \textsc{cofat} & [95\% CI] & \textsc{ofat}-$\mu$ & \textsc{cofat} & \textsc{ofat}-$\mu$ & \textsc{cofat}\\\midrule
\multicolumn{10}{l}{\emph{Lesions, \texttt{fo\_mean}}}\\
 & \multicolumn{2}{c}{slope$\to1$} & \multicolumn{2}{c}{CCC$\uparrow$} & $\Delta$CCC$\uparrow$ & \multicolumn{2}{c}{off-M.\%$\to5$} & \multicolumn{2}{c}{copy\%}\\
 \cmidrule(lr){2-3}\cmidrule(lr){4-5}\cmidrule(lr){6-6}\cmidrule(lr){7-8}\cmidrule(lr){9-10}
 1          & .01 & \textbf{.14}  & .01 & \textbf{.12} & +.11 [.10, .12] & \textbf{3.6} & 3.4  & 32.8 & 33.6\\
 4          & .05 & \textbf{.52}  & .04 & \textbf{.47} & +.43 [.41, .46] & \textbf{3.8} & 3.5  & 33.2 & 32.6\\
 8$^\ast$   & .09 & \textbf{.94}  & .07 & \textbf{.66} & +.58 [.56, .61] & 3.8 & \textbf{5.9}  & 33.1 & 26.9\\
 10         & .11 & \textbf{1.12} & .09 & \textbf{.66} & +.57 [.55, .59] & \textbf{4.0} & 11.5 & 30.5 & 23.5\\\midrule
\multicolumn{10}{l}{\emph{Shape, \texttt{sphericity}}}\\
 & \multicolumn{2}{c}{slope$\to1$} & \multicolumn{2}{c}{CCC$\uparrow$} & $\Delta$CCC$\uparrow$ & \multicolumn{2}{c}{off-M.\%} & \multicolumn{2}{c}{copy\%}\\
 \cmidrule(lr){2-3}\cmidrule(lr){4-5}\cmidrule(lr){6-6}\cmidrule(lr){7-8}\cmidrule(lr){9-10}
 1$^\ast$   & .38 & \textbf{.86}  & .58 & \textbf{.90} & +.32 [.31, .33] & 0.0 & 0.0 & 50.8 & 45.6\\
 2          & .66 & \textbf{1.27} & .88 & \textbf{.93} & +.05 [.04, .07] & 0.0 & 0.0 & 52.6 & 36.4\\
 3          & \textbf{.83} & 1.41 & \textbf{.94} & .89 & $-$.06 [$-$.07, $-$.04] & 0.0 & 0.2 & 56.6 & 33.0\\
 5          & \textbf{.96} & 1.50 & \textbf{.94} & .85 & $-$.09 [$-$.10, $-$.08] & 1.2 & 0.8 & 59.0 & 30.2\\\midrule
\multicolumn{10}{l}{\emph{Molecules, \texttt{HeavyAtoms}}}\\
 & \multicolumn{2}{c}{slope$\to1$} & \multicolumn{2}{c}{CCC$\uparrow$} & $\Delta$CCC$\uparrow$ & \multicolumn{2}{c}{valid\%$\uparrow$ ($p_{10}/p_{90}$)} & \multicolumn{2}{c}{copy\%}\\
 \cmidrule(lr){2-3}\cmidrule(lr){4-5}\cmidrule(lr){6-6}\cmidrule(lr){7-8}\cmidrule(lr){9-10}
 1$^\ast$   & 1.57 & \textbf{.96}  & .86 & \textbf{.99} & +.13 & 0/0 & \textbf{82/67} & 11.6 & 14.0\\
 1.5        & 1.23 & \textbf{1.04} & .57 & \textbf{.99} & +.42 & 0/0 & \textbf{77/53} & 13.5 & 13.5\\
 2          & ---  & 1.10 & --- & .97 & ---  & 0/0 & \textbf{72/50} & 12.8 & 13.2\\
 3          & ---  & 1.15 & --- & .95 & ---  & 0/0 & \textbf{53/41} & 18.5 & 12.4\\\bottomrule
\end{tabular}
\end{table*}

\paragraph{Results.}
\emph{Lesions and molecules: the main result holds at every guidance.} \textsc{cofat} improves
lesion CCC at every guidance from $1$ to $10$ (by $+.02$ to $+.75$ across the three appearance
attributes; \texttt{fo\_mean} in Table~\ref{tab:guidance}). At the extreme levels it yields
$41$--$82\%$ valid molecules, whereas \textsc{ofat}-$\mu$ yields none at any guidance.
\emph{Shapes: the result mostly holds.} On \texttt{elongation} and \texttt{flatness},
\textsc{cofat} stays better at every guidance ($+.30$ to $+.39$ and $+.07$ to $+.18$). On
\texttt{sphericity} and \texttt{irregularity}, \textsc{cofat} overshoots at $\gamma\ge3$ (slope
$1.4$--$1.5$), while \textsc{ofat}-$\mu$'s weak response rises toward $1$; \textsc{ofat}-$\mu$
therefore wins by $.06$--$.09$ and $.03$--$.04$ in CCC, but only because \textsc{cofat} responds
more than requested. \emph{Too much guidance costs realism:} the lesion off-manifold rate rises from
$5.9$ to $11.5\%$ at $\gamma{=}10$, and molecule validity falls from $82/67$ to $53/41\%$ at
$\gamma{=}3$. Guidance should therefore be chosen together with the realism scores, as done in the
main experiments.

\subsubsection{Robustness to the training seed}
\label{app:seeds}

\paragraph{Setup.}
We retrain all three generators twice more from scratch with different random seeds (same data and
settings) and regenerate all main designs at the paper's guidance. Tables~\ref{tab:radiomics-main-v2}--%
\ref{tab:mol-arm1-v2} report the mean over the three seeds; Table~\ref{tab:seeds} shows each seed.

\begin{table*}[t]
\centering
\footnotesize
\caption{CCC per training seed (seed~0~=~the model of the first submission). Molecules also show
valid\% at the lowest/highest level. \textbf{Bold}~=~best design in each seed.}
\label{tab:seeds}
\setlength{\tabcolsep}{3pt}
\begin{tabular}{lccc@{\hspace{10pt}}ccc@{\hspace{10pt}}ccc}\toprule
 & \multicolumn{3}{c}{Lesions (\texttt{fo\_mean})} & \multicolumn{3}{c}{Shape (\texttt{sphericity})} & \multicolumn{3}{c}{Molecules (\texttt{HeavyAtoms}): CCC (valid\%)}\\
 \cmidrule(lr){2-4}\cmidrule(lr){5-7}\cmidrule(lr){8-10}
Design & seed 0 & seed 1 & seed 2 & seed 0 & seed 1 & seed 2 & seed 0 & seed 1 & seed 2\\\midrule
\textsc{ofat}-$\mu$ & .07 & .34 & .15 & .58 & .78 & .67 & .86 (0/0)   & .96 (2/0)   & .84 (1/0)\\
\textsc{k-means}    & .52 & .45 & .27 & .86 & .92 & .92 & .98 (76/65) & .97 (72/57) & .99 (73/56)\\
\textsc{knn}        & \textbf{.76} & \textbf{.65} & \textbf{.63} & .87 & .93 & .93 & .98 (80/60) & .96 (82/54) & .99 (81/50)\\
\textsc{cofat-n}    & .74 & .39 & .58 & .86 & .93 & .93 & .99 (87/67) & .98 (84/69) & .99 (79/63)\\
\textsc{cofat}      & .66 & .58 & .61 & \textbf{.90} & \textbf{.94} & \textbf{.94} & .99 (82/67) & .97 (83/53) & .98 (78/56)\\\bottomrule
\end{tabular}
\end{table*}

\paragraph{Results.}
\emph{The main result holds in every seed:} \textsc{cofat} beats \textsc{ofat}-$\mu$ in all three
seeds of every task (lesion CCC $.58$--$.66$ vs.\ $.07$--$.34$; shape $.90$--$.94$ vs.\
$.58$--$.78$; $53$--$83\%$ vs.\ at most $2\%$ valid molecules at the extreme levels).
\emph{Correlation-aware designs remain close.} On shapes, \textsc{cofat} is highest in every seed,
by $.01$--$.03$; on molecules, all four correlation-aware designs are within $.03$ of each other.
On lesions, the seed-to-seed spread is as large as the gaps between designs: \textsc{knn} leads on
average ($.68$ vs.\ $.61$), but \textsc{cofat} varies least across seeds (standard deviation
$.04$ vs.\ up to $.17$).

\subsubsection{A second lesion generator: LeFusion}
\label{app:lefusion}

\paragraph{Setup.}
LeFusion~\citep{lefusion2025} is a diffusion-based lesion generator, a different model family from
our rectified-flow and transformer generators.
We trained LeFusion with same split of MAMA-MIA as Experiment A. We run it with its published sampling schedule ($300$ steps) for the four designs of the lesion
table (\textsc{ofat}-$\mu$, \textsc{ofat-med}, \textsc{knn}, \textsc{cofat}), on the first $100$ of
the $300$ test lesions of MAMA-MIA (using same split) at $5$ levels each, with all designs scored on the same lesions. LeFusion
needs about $2.4$ minutes per lesion volume, against $0.4$\,s for our generator on the same A100
GPU (about $360\times$ longer), which is why we ran it with one training seed and on a subset of
the test lesions (Table~\ref{tab:lefusion}).

\begin{table*}[t]
\centering
\footnotesize
\caption{Second lesion generator (LeFusion), $100$ test lesions $\times$ $5$ levels, one training
seed. CCC with 95\% bootstrap interval. off-M.\%: outputs outside the normal range of real data
(real data: $5\%$). copy\%: real held-out lesions score $28.4\%$. \textbf{Bold}~=~best of the four
designs per attribute.}
\label{tab:lefusion}
\setlength{\tabcolsep}{5pt}
\begin{tabular}{llrrrrrr}\toprule
Attribute & Design & $\bar\rho_c\!\downarrow$ & slope$\to\!1$ & bias$\to\!0$ & CCC$\uparrow$ & off-M.\%$\to\!5$ & copy\%$\downarrow$\\\midrule
\texttt{fo\_mean}       & \textsc{ofat}-$\mu$ & 62.77 & +.48  & $-$1.27 & .24 [.19, .29]          & 58.2 & \textbf{5.8}\\
                        & \textsc{ofat-med}   & 61.32 & +.54  & $-$.99  & .33 [.28, .38]          & \textbf{29.0} & 8.4\\
                        & \textsc{knn}        & 1.25  & \textbf{+1.23} & \textbf{$-$.85} & \textbf{.52} [.49, .55] & 78.6 & 7.6\\
                        & \textsc{cofat}      & \textbf{.15} & +1.25 & $-$1.02 & \textbf{.52} [.49, .54] & 76.4 & \textbf{5.8}\\\midrule
\texttt{glcm\_contrast} & \textsc{ofat}-$\mu$ & 8.96  & +2.51 & +1.75   & .16 [.13, .19]          & 63.2 & 10.0\\
                        & \textsc{ofat-med}   & 9.76  & +2.77 & +2.03   & \textbf{.23} [.20, .27] & \textbf{48.4} & 9.8\\
                        & \textsc{knn}        & 1.14  & +2.61 & +1.95   & .21 [.17, .25]          & 72.6 & \textbf{7.6}\\
                        & \textsc{cofat}      & \textbf{.24} & \textbf{+2.04} & \textbf{+1.46} & .16 [.13, .22] & 62.2 & 9.6\\\midrule
\texttt{glrlm\_SRE}     & \textsc{ofat}-$\mu$ & 11.71 & $-$.25 & +.64   & $-$.20 [$-$.28, $-$.13] & 59.6 & \textbf{5.6}\\
                        & \textsc{ofat-med}   & 12.38 & $-$.41 & +.74   & $-$.31 [$-$.38, $-$.25] & \textbf{47.8} & 8.0\\
                        & \textsc{knn}        & 2.32  & +.03  & \textbf{+.61} & .02 [$-$.04, .09] & 67.4 & 5.8\\
                        & \textsc{cofat}      & \textbf{1.15} & \textbf{+.92} & +.76 & \textbf{.47} [.41, .52] & 62.6 & 6.4\\\bottomrule
\end{tabular}
\end{table*}

\paragraph{Results.}
\emph{\textsc{cofat} beats \textsc{ofat}-$\mu$ on two of three attributes and ties on the third:}
CCC rises from $.24$ to $.52$ on \texttt{fo\_mean} and from $-.20$ to $.47$ on \texttt{glrlm\_SRE},
and both reach $.16$ on \texttt{glcm\_contrast}. \textsc{cofat} also brings the slope closer to $1$
on all three attributes, and on \texttt{glrlm\_SRE} it moves the attribute in the requested
direction where both \textsc{ofat} designs move it the wrong way. \textsc{knn} matches
\textsc{cofat} on \texttt{fo\_mean} (CCC $.52$) but not on \texttt{glrlm\_SRE} ($.02$ vs.\ $.47$).
\emph{Limits of this generator:} no design works well on \texttt{glcm\_contrast}, where every slope
is $2.0$--$2.8$, and LeFusion's outputs are not realistic under any design ($29$--$79\%$ outside the
normal range, against $5\%$ for real data), as its sampler changes almost the whole image rather
than only the lesion. We therefore treat LeFusion as supporting evidence only.

\subsubsection{Comparison with the correlation-aware designs: significance and bias}
\label{app:significance}

\paragraph{Motivation.}
\textsc{cofat} clearly outperforms \textsc{ofat}-$\mu$, but its results are close to those of the
other correlation-aware designs (\textsc{knn}, \textsc{cofat-n}, \textsc{k-means}). We test which of
these differences are significant, how stable they are across training seeds, and where
\textsc{cofat} differs consistently.

\paragraph{Setup.}
\emph{Confidence intervals:} we redraw the test lesions, host images or molecules $2{,}000$ times
with replacement and recompute each metric (bootstrap). \emph{Significance tests:} on each redraw
we compute $\Delta\mathrm{CCC}=\mathrm{CCC}(\textsc{cofat})-\mathrm{CCC}(\text{design})$, paired
for lesions and shapes (both designs on the same lesions or host images) and unpaired for
molecules (independent samples). The $p$-value is the share of redraws that reverse the sign of
$\Delta\mathrm{CCC}$; we correct for the number of comparisons within each task (Holm) and call a
difference significant if $p<.05$. Tests use the models of the first submission (seed~0), with CCC
computed as in the corresponding result tables (per sample for \texttt{fo\_mean} and
\texttt{sphericity}, on the five level means for the other attributes). \emph{Seeds:} each
generator is retrained from scratch with two more random seeds (Appendix~\ref{app:seeds}).

\begin{table}[t]
\centering
\footnotesize
\caption{\textsc{cofat} against each design on all $10$ target attributes (seed~0). Each cell says
whether \textsc{cofat} follows the request \emph{better} or \emph{worse} than that design (CCC),
and by how much; \emph{same}~=~no significant difference ($p\ge.05$ after Holm correction).}
\label{tab:significance}
\setlength{\tabcolsep}{4pt}
\begin{tabular}{ll lll@{\hspace{10pt}}l}\toprule
 & & \multicolumn{3}{c}{vs correlation-aware designs} & vs usual design\\
 \cmidrule(lr){3-5}\cmidrule(lr){6-6}
Task & Attribute & vs \textsc{knn} & vs \textsc{cofat-n} & vs \textsc{k-means} & vs \textsc{ofat}-$\mu$\\\midrule
Lesions   & \texttt{fo\_mean}       & worse by .10  & worse by .08  & better by .14 & better by .59\\
          & \texttt{glcm\_contrast} & better by .17 & better by .26 & better by .36 & better by .60\\
          & \texttt{glrlm\_SRE}     & better by .18 & better by .44 & better by .68 & better by 1.15\\\midrule
Shape     & \texttt{sphericity}     & better by .03 & better by .04 & better by .04 & better by .32\\
          & \texttt{elongation}     & worse by .01  & same          & worse by .05  & better by .37\\
          & \texttt{flatness}       & better by .02 & better by .05 & better by .03 & better by .19\\
          & \texttt{irregularity}   & worse by .08  & worse by .07  & worse by .08  & better by .20\\\midrule
Molecules & \texttt{HeavyAtoms}     & same & same & same & better by .13\\
          & \texttt{BertzCT}        & same & same & same & better by .99\\
          & \texttt{MolMR}          & same & same & same & better by .35\\\midrule
\multicolumn{2}{l}{\textbf{Total} (better / worse / same)} & 4 / 3 / 3 & 4 / 2 / 4 & 5 / 2 / 3 & \textbf{10 / 0 / 0}\\\bottomrule
\end{tabular}
\end{table}

\begin{table}[t]
\centering
\footnotesize
\caption{Stability across training seeds for the three main target attributes: CCC as mean
$\pm$ standard deviation over seeds $0$, $1$, $2$ (per-seed values in Table~\ref{tab:seeds}), and
$|$bias$|$ averaged over seeds ($0$ = best). \textbf{Bold}~=~lowest $|$bias$|$ per task.}
\label{tab:seed-bias}
\setlength{\tabcolsep}{4pt}
\begin{tabular}{l cc@{\hspace{10pt}}cc@{\hspace{10pt}}cc}\toprule
 & \multicolumn{2}{c}{Lesions (\texttt{fo\_mean})} & \multicolumn{2}{c}{Shape (\texttt{sphericity})} & \multicolumn{2}{c}{Molecules (\texttt{HeavyAtoms})}\\
 \cmidrule(lr){2-3}\cmidrule(lr){4-5}\cmidrule(lr){6-7}
Design & CCC & $|$bias$|$ & CCC & $|$bias$|$ & CCC & $|$bias$|$\\\midrule
\textsc{ofat}-$\mu$ & .19 $\pm$ .14 & .61 & .68 $\pm$ .10 & .19 & .88 $\pm$ .07 & .18\\
\textsc{k-means}    & .41 $\pm$ .13 & .19 & .90 $\pm$ .03 & \textbf{.13} & .98 $\pm$ .01 & .13\\
\textsc{knn}        & .68 $\pm$ .07 & .32 & .91 $\pm$ .04 & .14 & .97 $\pm$ .02 & .18\\
\textsc{cofat-n}    & .57 $\pm$ .17 & .70 & .91 $\pm$ .04 & .14 & .99 $\pm$ .01 & .09\\
\textsc{cofat}      & .61 $\pm$ .04 & \textbf{.09} & .92 $\pm$ .02 & \textbf{.13} & .98 $\pm$ .01 & \textbf{.07}\\\bottomrule
\end{tabular}
\end{table}

\paragraph{Results.}
\emph{Against \textsc{ofat}-$\mu$, \textsc{cofat} is better everywhere:} its CCC is significantly
higher on all $10$ attributes (by $.13$ to $1.15$; Table~\ref{tab:significance}) and in every seed
of every task (Table~\ref{tab:seeds}).
\emph{Against the correlation-aware designs, differences are small and go both ways:} of $30$
comparisons, \textsc{cofat} is better in $13$, worse in $7$ and not different in $10$, and no
difference is significant on molecules. On lesions, the seed-to-seed spread is as large as the gaps
between designs: \textsc{knn} leads on average ($.68$ vs.\ $.61$), but \textsc{cofat} varies least
across seeds ($\pm.04$ vs.\ up to $\pm.17$; Table~\ref{tab:seed-bias}).
\emph{\textsc{cofat} has the smallest bias:} averaged over seeds, its $|$bias$|$ is the lowest on
lesions ($.09$ vs.\ $.19$--$.70$) and molecules ($.07$ vs.\ $.09$--$.18$), and tied for lowest on
shapes ($.13$, with \textsc{k-means}).
We therefore claim \textsc{cofat}'s gain over \textsc{ofat}-$\mu$, not a ranking among the
correlation-aware designs, among which \textsc{cofat} is competitive and the least biased; the
practical reasons to choose between them are discussed in Sec.~\ref{sec:results_and_discussion}.

\subsubsection{Computational cost and when to prefer \textsc{cofat} or \textsc{knn}}
\label{app:cost}

\paragraph{Setup.}
For the five main designs, we measure the time to build one request (median of $30$ calls) and any
one-time setup. Lesions have $N{=}1{,}080$ training samples and $d{=}34$ attributes, molecules
$N{=}94{,}513$ and $d{=}13$.
Table~\ref{tab:cost} reports the results.

\begin{table}[t]
\centering
\footnotesize
\caption{Cost of building requests: what each design needs at evaluation time, what its cost
grows with, time per request, and one-time setup.}
\label{tab:cost}
\setlength{\tabcolsep}{4pt}
\begin{tabular}{lllrrrr}\toprule
 & & & \multicolumn{3}{c}{ms per request} & setup (s)\\
 \cmidrule(lr){4-6}\cmidrule(lr){7-7}
Design & needs at evaluation time & grows with & Lesions & Shape & Molecules & Molecules\\\midrule
\textsc{ofat}-$\mu$ & attribute means    & $d$ & .008 & .005 & .006 & ---\\
\textsc{k-means}    & 3 cluster centres  & $d$ & .016 & .009 & .017 & 34.2\\
\textsc{knn}        & all $N$ samples    & $N$ & .100 & .067 & 5.0  & ---\\
\textsc{cofat-n}    & all $N$ samples    & $N$ & 3.0  & .47  & 82   & .70\\
\textsc{cofat}      & correlation matrix & $d$ & .010 & .006 & .007 & .009\\\bottomrule
\end{tabular}
\end{table}

\paragraph{Results.}
Per request, \textsc{cofat} is as cheap as \textsc{ofat}-$\mu$ (about $0.01$\,ms): it needs only the
$d\times d$ correlation matrix, so its cost grows with $d$, not with $N$. \textsc{k-means} is
equally fast per request but needs a clustering step ($34$\,s for molecules). \textsc{knn} and
\textsc{cofat-n} search all $N$ training samples for every request and are $10$--$700\times$ and
$80$--$12{,}000\times$ slower than \textsc{cofat}. Every design is nevertheless negligible next to
generation: one lesion sweep ($300$ lesions $\times$ $5$ levels) takes $10$ minutes to generate,
against $0.5$\,ms for its \textsc{knn} requests, and $25{,}000$ molecules take $4.5$ minutes,
against $25$\,ms. Runtime is therefore not a practical reason to choose a design.

\paragraph{When to prefer \textsc{cofat} or \textsc{knn}.}
Since \textsc{cofat} and \textsc{knn} also obey similarly (Appendix~\ref{app:significance}), the
choice rests on what data each design needs and how it behaves in specific situations.
\begin{enumerate}
\item \textbf{Training records cannot be shared (e.g.\ patient data): \textsc{cofat}.}
  \textsc{cofat} builds every request from the correlation matrix and the attribute ranges, which
  are summary statistics and can be shared. \textsc{knn} and \textsc{cofat-n} look up individual
  training samples for every request, so the records must be available wherever requests are built.
\item \textbf{Few training records: \textsc{cofat}.} A correlation matrix can be estimated from
  few samples, so \textsc{cofat}'s requests change little when data are scarce
  (Appendix~\ref{app:sensitivity}); \textsc{knn} then has few neighbours to copy from.
\item \textbf{Targets at or beyond the edges of the data: \textsc{cofat}.} \textsc{knn} copies the
  companions from samples close to the target; at extreme percentiles such samples are rare, and
  beyond the training range there are none. \textsc{cofat} computes the companions from the target
  value itself, so its requests stay as typical as possible at any target.
\item \textbf{No parameter tuning wanted: \textsc{cofat}.} \textsc{cofat} has no parameter;
  \textsc{knn} depends on the number of neighbours.
\item \textbf{Curved relations, records available: \textsc{knn} or \textsc{cofat-n}.}
  \textsc{cofat} assumes linear relations between attributes, so its requests leave a curved
  relation, whereas \textsc{knn} takes its values from nearby real samples and stays on it. For
  example, for \texttt{sphericity}, An.\% flags all \textsc{cofat} requests and none from
  \textsc{knn} or \textsc{cofat-n} (Table~\ref{tab:shape-main-v2}).
\end{enumerate}
Because all designs are cheap, we recommend running several and reporting $\rho$ and An.\% with
each; disagreement between them signals curved structure that \textsc{cofat}'s linear rule misses.

\paragraph{Which design answers which question?}
\textsc{cofat} complements \textsc{ofat} rather than replacing it: the two designs, and the
rare-request test of Appendix~\ref{app:rare-real}, answer different questions
(Table~\ref{tab:which-design}). Each should be reported together with $\rho$ and An.\%, so that a
failure of the model can be told apart from an atypical or unsupported request.

\begin{table}[t]
\centering
\footnotesize
\caption{Which query design answers which question, and where each is needed.}
\label{tab:which-design}
\setlength{\tabcolsep}{4pt}
\begin{tabular}{p{4.2cm}p{3.0cm}p{5.6cm}}\toprule
Question & Design & Typical applications\\\midrule
Does the output follow $s$ when the companions change as in real data? & \textsc{cofat}
 (\textsc{cofat-n} for curved relations) & benchmarking controllability; realistic data
 augmentation; reader studies with realistic cases\\\midrule
Does the output follow $s$ when everything else is held fixed? & \textsc{ofat}, with $\rho$ and
 An.\% & counterfactual and disentanglement audits; fairness probes (``same patient, one attribute
 changed''); compositional generalisation\\\midrule
Can the model produce a rare but real combination? & rare real examples as requests
 (Appendix~\ref{app:rare-real}) & rare disease subtypes or lesion types; under-represented patient
 groups; unusual molecules\\\bottomrule
\end{tabular}
\end{table}
\subsection{Proofs}
\label{app:proofs}

\providecommand{\cvec}{\mathbf{c}}
\providecommand{\zvec}{\mathbf{z}}
\providecommand{\bvec}{\mathbf{b}}
\providecommand{\Qmat}{\mathbf{Q}}
\providecommand{\Rmat}{\mathbf{R}}
\providecommand{\Sig}{\boldsymbol{\Sigma}}
\providecommand{\ee}{\mathbf{e}}
\providecommand{\rcond}{\rho_{\mathrm{cond}}}
\providecommand{\R}{\mathbb{R}}
\providecommand{\E}{\mathbb{E}}

\subsubsection{Proof of Lemma~1 (Exact Split of Squared Mahalanobis Radius)}
\label{app:proof-split}

\begin{lemma*}[Restatement]
Let $\Rmat=\bigl[\begin{smallmatrix}1&\bvec^\top\\\bvec&\Qmat\end{smallmatrix}\bigr]\succ0$
be the correlation matrix of the $z$-scored attributes with swept attribute $s$
ordered first, and let $\Sig=\Qmat-\bvec\bvec^\top$ be the Schur complement of the
$(1,1)$ block.  For any query $\cvec=(\alpha,\,\cvec_{-s})$,
\[
  \rho^2(\cvec)
  \;=\;\cvec^\top\Rmat^{-1}\cvec
  \;=\;\underbrace{\alpha^2}_{\text{fixed request}}
  \;+\;\underbrace{(\cvec_{-s}-\alpha\bvec)^\top\Sig^{-1}(\cvec_{-s}-\alpha\bvec)}_{\rcond^2(\cvec)}.
\]
\end{lemma*}

\begin{proof}
Because $\Rmat\succ0$ and $[\Rmat]_{11}=1>0$, the Schur complement
$\Sig=\Qmat-\bvec\bvec^\top$ is positive definite and the block inversion
formula~\citep[Thm.~2.1]{zhang2006schur} gives
\begin{equation}
  \Rmat^{-1}
  =\begin{bmatrix}
     1+\bvec^\top\Sig^{-1}\bvec & -\bvec^\top\Sig^{-1}\\[4pt]
     -\Sig^{-1}\bvec            & \Sig^{-1}
   \end{bmatrix}.
  \label{eq:block-inv}
\end{equation}
Write $\cvec=(\alpha,\,\cvec_{-s})^\top$ and expand the quadratic form:
\begin{align}
  \cvec^\top\Rmat^{-1}\cvec
  &= \alpha^2\bigl(1+\bvec^\top\Sig^{-1}\bvec\bigr)
     -2\alpha\,\bvec^\top\Sig^{-1}\cvec_{-s}
     +\cvec_{-s}^\top\Sig^{-1}\cvec_{-s} \notag\\[4pt]
  &= \alpha^2
     +\bigl(\alpha^2\bvec^\top\Sig^{-1}\bvec
            -2\alpha\,\bvec^\top\Sig^{-1}\cvec_{-s}
            +\cvec_{-s}^\top\Sig^{-1}\cvec_{-s}\bigr) \notag\\[4pt]
  &= \alpha^2
     +(\cvec_{-s}-\alpha\bvec)^\top\Sig^{-1}(\cvec_{-s}-\alpha\bvec),
  \label{eq:split-expanded}
\end{align}
where the last step completes the square.  Since $\Sig^{-1}\succ0$, the second
term is non-negative and equals zero if and only if
$\cvec_{-s}=\alpha\bvec$.
\end{proof}

\subsubsection{Proof of OFAT-\texorpdfstring{$\mu$}{mu} Atypicality Penalty (Eq.~\ref*{eq:ofat-main})}
\label{app:proof-ofat}

\begin{proposition*}[OFAT-$\mu$ conditional atypicality]
Setting companions to their marginal means, $\cvec_{-s}=\mathbf{0}$, gives
\[
  \rcond\!\bigl(\cvec^{\textsc{ofat}}\bigr)
  =|\alpha|\,\frac{R_s}{\sqrt{1-R_s^2}},
\]
where $R_s^2=\bvec^\top\Qmat^{-1}\bvec$ is the redundancy of attribute $s$.
\end{proposition*}

\begin{proof}
\textbf{Step 1.}  Substitute $\cvec_{-s}=\mathbf{0}$ into the split
(Lemma~1):
\begin{equation}
  \rcond^2
  =(\mathbf{0}-\alpha\bvec)^\top\Sig^{-1}(\mathbf{0}-\alpha\bvec)
  =\alpha^2\,\bvec^\top\Sig^{-1}\bvec.
  \label{eq:ofat-step1}
\end{equation}
It remains to evaluate $\bvec^\top\Sig^{-1}\bvec$ in terms of $R_s^2$.

\textbf{Step 2.}  Define $q\coloneqq\bvec^\top\Qmat^{-1}\bvec$.  Because
$\Sig=\Qmat-\bvec\bvec^\top$ is a rank-one perturbation of $\Qmat$, the
Sherman--Morrison formula yields
\[
  \Sig^{-1}
  =\bigl(\Qmat-\bvec\bvec^\top\bigr)^{-1}
  =\Qmat^{-1}+\frac{\Qmat^{-1}\bvec\bvec^\top\Qmat^{-1}}{1-q}.
\]
Multiplying on both sides by $\bvec^\top$ and $\bvec$:
\begin{equation}
  \bvec^\top\Sig^{-1}\bvec
  =q+\frac{q^2}{1-q}
  =\frac{q}{1-q}.
  \label{eq:bSb}
\end{equation}

\textbf{Step 3.}  Identify $q=R_s^2$.  From the block inverse
\eqref{eq:block-inv}, the $(1,1)$ entry of $\Rmat^{-1}$ is
\[
  [\Rmat^{-1}]_{ss}
  =1+\bvec^\top\Sig^{-1}\bvec
  =1+\frac{q}{1-q}
  =\frac{1}{1-q}.
\]
The redundancy definition (Eq.~\ref{eq:partition}) states
$R_s^2=1-1/[\Rmat^{-1}]_{ss}=1-(1-q)=q$.

\textbf{Step 4.}  Combine \eqref{eq:ofat-step1} and \eqref{eq:bSb}:
\[
  \rcond^2
  =\alpha^2\cdot\frac{R_s^2}{1-R_s^2},
  \qquad
  \rcond
  =|\alpha|\,\frac{R_s}{\sqrt{1-R_s^2}}.
  \qedhere
\]
\end{proof}

\textbf{Interpretation.}
When the swept attribute is independent of its companions, $R_s^2=0$ and
$\rcond=0$: OFAT-$\mu$ adds no conditional atypicality.  As $R_s^2\to1$ (full
redundancy), $\rcond\to\infty$: the query requests a combination that
diverges from the training distribution proportionally to the sweep
magnitude $|\alpha|$.

\subsubsection{Distribution-Free Optimality of COFAT (Proposition~1)}
\label{app:proof-distribution-free}

\begin{proposition*}[Restatement]
For any fixed $c_s=\alpha$, the conditional atypicality $\rcond$ is
uniquely minimized by $\cvec_{-s}=\alpha\bvec$, giving $\rcond=0$ and
$\rho=|\alpha|$.  This holds for \emph{any} distribution of the attributes.
\end{proposition*}

\begin{proof}
The conditional atypicality is defined purely in terms of the
correlation matrix:
\[
  \rcond^2(\cvec)
  =(\cvec_{-s}-\alpha\bvec)^\top\Sig^{-1}(\cvec_{-s}-\alpha\bvec),
  \qquad
  \Sig=\Qmat-\bvec\bvec^\top.
\]
The matrix $\Sig$ is positive definite (it is the Schur complement of a
positive-definite matrix $\Rmat$).  A positive-definite quadratic form
$\mathbf{u}^\top\Sig^{-1}\mathbf{u}\ge0$ with equality if and only if
$\mathbf{u}=\mathbf{0}$.

Setting $\mathbf{u}=\cvec_{-s}-\alpha\bvec$, the unique minimizer is
$\cvec_{-s}^{\star}=\alpha\bvec$, at which $\rcond^2=0$ and, from
Lemma~1, $\rho^2=\alpha^2+0=\alpha^2$.

\medskip
\textbf{No distributional assumption is used.}
The quantities $\Rmat$, $\bvec$, $\Qmat$, and $\Sig$ are computed from
second-order statistics (the sample correlation matrix) of the training
data.  The proof uses only the algebraic fact that $\Sig^{-1}\succ0$,
which follows from $\Rmat\succ0$ via Schur complement theory and holds
regardless of whether the underlying data distribution is Gaussian,
skewed, heavy-tailed, or discrete.

\medskip
\textbf{Conditional-mean interpretation.}
While the optimality of $\cvec_{-s}=\alpha\bvec$ is distribution-free,
its interpretation as the conditional expectation
$\E[\cvec_{-s}\mid c_s=\alpha]=\alpha\bvec$ requires additional
structure.  For a multivariate Gaussian, the conditional expectation is
linear and equals $\alpha\bvec$ exactly.  More generally, if the
conditional expectation is linear in $c_s$ (as guaranteed, e.g., by
elliptical distributions), the same identification holds.  For
distributions with nonlinear conditional expectations, COFAT still
minimizes $\rcond$ to zero but the companions $\alpha\bvec$ may differ
from the true conditional mean; COFAT-N (Appendix~\ref{app:proof-cofat-n})
addresses this case.
\end{proof}

\subsubsection{When does a typical request guarantee a possible one?}
\label{app:typical-possible}

Proposition~\ref{prop:optimal-main} shows that \textsc{cofat} minimizes $\rcond$, a quantity
defined by second-order statistics only. Here we state what this does and does not imply about
whether real data contain the request. Throughout, $\zvec$ is a training sample, $z$-scored, and
$\Rmat=\E[\zvec\zvec^\top]$ is its correlation matrix.

\paragraph{Large atypicality implies rarity (no assumptions).}
\begin{appprop}[Distribution-free tail bound]
\label{prop:tail}
For any distribution of the attributes and any $r>0$,
\[
  \E\bigl[\rho^2(\zvec)\bigr]=d,\qquad
  \Pr\bigl[\rho(\zvec)\ge r\bigr]\le\frac{d}{r^2},\qquad
  \Pr\bigl[\rcond(\zvec)\ge r\bigr]\le\frac{d-1}{r^2}.
\]
\end{appprop}
\begin{proof}
$\E[\rho^2(\zvec)]=\E[\operatorname{tr}(\Rmat^{-1}\zvec\zvec^\top)]
=\operatorname{tr}(\Rmat^{-1}\Rmat)=d$, and Markov's inequality applied to $\rho^2$ gives the
first bound. By Lemma~\ref{lem:split} with $\alpha=z_s$, $\rho^2=z_s^2+\rcond^2$; since
$\E[z_s^2]=1$, $\E[\rcond^2]=d-1$, and Markov's inequality gives the second bound.
\end{proof}
Applied to the empirical distribution of the training set, the bound holds exactly for the share
of real training samples (with an $N{-}1$-normalized $\Rmat$, $\E[\rho^2]=d(N{-}1)/N\le d$). For
example, on lesions ($d{=}34$), \textsc{ofat}-$\mu$'s requests have $\bar\rho_c{=}62.8$
(Table~\ref{tab:radiomics-main-v2}): at most $33/62.8^2<1\%$ of real lesions are as atypical. The
bound is informative only when $r^2\gg d$; it says nothing about requests with small $\rho$.

\paragraph{Small atypicality implies a likely request only under A1--A3.}
We assume (A1) $\E[\zvec_{-s}\mid z_s]$ is linear in $z_s$; (A2) $\zvec$ has an elliptical density
$f(\zvec)=g\bigl(\rho^2(\zvec)\bigr)$ with $g$ strictly decreasing, i.e.\ a single, unimodal
cloud (e.g.\ Gaussian; A2 implies A1); and (A3) $\Rmat$ is the true correlation matrix.

\begin{appprop}[\textsc{cofat} is the most likely request]
\label{prop:likely}
Under A1--A3, the conditional density of the companions given $z_s=\alpha$ is a strictly
decreasing function of $\rcond$:
\[
  p(\cvec_{-s}\mid z_s=\alpha)\;\propto\;g\bigl(\alpha^2+\rcond^2(\cvec)\bigr).
\]
Hence \textsc{cofat} ($\rcond=0$) is the conditional mode, and the most likely companion values
form the sets $\{\rcond\le r\}$. For Gaussian attributes, $\rcond^2\mid z_s=\alpha\sim\chi^2_{d-1}$,
so $\{\rcond\le r\}$ has conditional probability $F_{\chi^2_{d-1}}(r^2)$.
\end{appprop}
\begin{proof}
By A2 and Lemma~\ref{lem:split}, $f(\alpha,\cvec_{-s})=g(\rho^2)=g(\alpha^2+\rcond^2)$, and the
conditional density is proportional to $f(\alpha,\cvec_{-s})$ for fixed $\alpha$. Since $g$ is
strictly decreasing, so is the conditional density in $\rcond$, with its maximum at $\rcond=0$.
For a Gaussian, $\zvec_{-s}\mid z_s=\alpha\sim\mathcal N(\alpha\bvec,\Sig)$, so
$\rcond^2=(\zvec_{-s}-\alpha\bvec)^\top\Sig^{-1}(\zvec_{-s}-\alpha\bvec)\sim\chi^2_{d-1}$.
\end{proof}

\paragraph{What happens when an assumption fails.}
\emph{A2 (single cloud).} Suppose lesions form two subtypes, with a companion $z_2=\pm m+\varepsilon$,
$\varepsilon\sim\mathcal N(0,\sigma^2)$, independent of the target. Then $\bvec=\mathbf 0$ and
\textsc{cofat} requests $z_2=0$ with $\rcond=0$, yet the density there is proportional to
$e^{-m^2/2\sigma^2}$, which is negligible for $m\gg\sigma$: the most typical request lies between
the two groups, where no real lesion exists. Neither \textsc{cofat} nor \textsc{cofat-n} handles
this case; the anomaly rate An.\% detects it.
\emph{A1 (linear relations).} For skewed or curved relations, $\alpha\bvec$ differs from the true
conditional mean and can leave the real support; \textsc{cofat-n} relaxes this assumption via a
Gaussian copula (Appendix~\ref{app:proof-cofat-n}), and Appendix~\ref{app:rho-anomaly} shows where
it matters on our data.
\emph{A3 (well-estimated correlations).}
\begin{appcor}[Effect of an estimated $\Rmat$]
\label{cor:estimation}
If \textsc{cofat} is built from an estimate $\hat\Rmat$ with column $\hat\bvec$, its conditional
atypicality under the true $\Rmat$ is
\[
  \rcond\bigl(\cvec^{\textsc{cofat}}(\hat\Rmat)\bigr)
  =|\alpha|\sqrt{(\hat\bvec-\bvec)^\top\Sig^{-1}(\hat\bvec-\bvec)}.
\]
If every attribute is measured with independent noise of relative variance $\nu$, then
$\hat\bvec=\bvec/(1+\nu)$, and
$\rcond\bigl(\cvec^{\textsc{cofat}}(\hat\Rmat)\bigr)=\frac{\nu}{1+\nu}\,
\rcond\bigl(\cvec^{\textsc{ofat}}\bigr)$.
\end{appcor}
\begin{proof}
Substitute $\cvec_{-s}=\alpha\hat\bvec$ into Lemma~\ref{lem:split}. Under independent noise,
covariances are unchanged and every variance grows by the factor $1{+}\nu$, so each correlation
shrinks by $1/(1{+}\nu)$ and $\hat\bvec-\bvec=-\tfrac{\nu}{1+\nu}\bvec$; for \textsc{ofat}-$\mu$
($\cvec_{-s}=\mathbf 0$), $\rcond=|\alpha|\sqrt{\bvec^\top\Sig^{-1}\bvec}$.
\end{proof}
Measurement noise therefore moves \textsc{cofat} linearly toward \textsc{ofat}-$\mu$, and most at
the extreme sweep levels (large $|\alpha|$). This matches the sensitivity experiment
(Table~\ref{tab:sensitivity}): at $\nu{=}25\%$ the predicted factor $0.2$ gives
$\bar\rho_c\approx12.6$, $0.46$ and $0.86$ for lesions, shape and molecules, against $12.63$,
$0.44$ and $0.86$ measured.
\subsubsection{COFAT-N: Derivation via the Gaussian Copula}
\label{app:proof-cofat-n}

When marginals are non-Gaussian (skewed, bounded, discrete), the linear
conditional mean $\alpha\bvec$ may not match the true conditional
expectation.  COFAT-N corrects for this by working in a Gaussianized
space via the probability-integral transform and a Gaussian copula.

\paragraph{Setup.}
Let $z_1,\dots,z_d$ be the $z$-scored training attributes (zero mean,
unit variance) with possibly non-Gaussian marginals.  Denote the
empirical CDF of attribute $k$ by $\hat F_k$.

\paragraph{Step 1: Transform to Gaussian marginals.}
Apply the probability-integral transform followed by the inverse
standard-normal CDF:
\begin{equation}
  \tilde z_k = \Phi^{-1}\!\bigl(\hat F_k(z_k)\bigr),
  \qquad k=1,\dots,d.
  \label{eq:copula-transform}
\end{equation}
Each $\tilde z_k$ has, by construction, a standard-normal marginal
distribution.  The dependence structure among
$\tilde{\mathbf{z}}=(\tilde z_1,\dots,\tilde z_d)$ is captured by their
correlation matrix $\tilde{\Rmat}$, which defines the Gaussian copula of
the original data~\citep{nelsen2006}.

\paragraph{Step 2: Apply COFAT in the Gaussian space.}
Partition $\tilde{\Rmat}$ with the swept attribute first:
$\tilde{\Rmat}=\bigl[\begin{smallmatrix}1&\tilde\bvec^\top\\
\tilde\bvec&\tilde\Qmat\end{smallmatrix}\bigr]$.
Transform the target value to the Gaussian space:
\begin{equation}
  \tilde\alpha = \Phi^{-1}\!\bigl(\hat F_s(\alpha)\bigr).
  \label{eq:alpha-tilde}
\end{equation}
In this space, the attributes are jointly Gaussian (by the copula
assumption), so the conditional mean is exact:
\begin{equation}
  \E[\tilde{\cvec}_{-s}\mid\tilde c_s=\tilde\alpha]
  =\tilde\alpha\,\tilde\bvec.
  \label{eq:cond-mean-gauss}
\end{equation}
By Proposition~1 applied to $\tilde{\Rmat}$, this choice minimizes
$\rcond$ in the transformed space to zero.

\paragraph{Step 3: Map back to the original space.}
Each companion value $\tilde c_k=\tilde\alpha\,\tilde b_k$ (for $k\neq s$)
is a standard-normal quantile.  Convert it to a probability and invert
through the original empirical CDF:
\begin{equation}
  c_k
  = \hat F_k^{-1}\!\Bigl(\Phi\bigl(\tilde\alpha\,\tilde b_k\bigr)\Bigr),
  \qquad k\neq s.
  \label{eq:cofat-n-formula}
\end{equation}
The complete COFAT-N query is therefore
$\cvec^{\textsc{cofat-n}}=\bigl(\alpha,\;c_1,\dots,c_{s-1},c_{s+1},\dots,c_d\bigr)$
with each companion given by \eqref{eq:cofat-n-formula}.

\paragraph{Properties.}

\begin{enumerate}
\item \textbf{Reduces to COFAT under Gaussian marginals.}
  If every marginal is already Gaussian, $\hat F_k=\Phi$ and the
  transform \eqref{eq:copula-transform} is the identity, so
  $\tilde\alpha=\alpha$, $\tilde\bvec=\bvec$, and
  $c_k=\Phi^{-1}(\Phi(\alpha b_k))=\alpha b_k$, recovering
  Eq.~\ref{eq:cofat-main-2}.

\item \textbf{Respects marginal support.}
  Because each companion is produced by inverting through $\hat F_k^{-1}$,
  COFAT-N values always lie within the observed range of attribute $k$,
  even for bounded or discrete attributes.

\item \textbf{Conditional atypicality.}
  In the Gaussian copula space, $\rcond=0$ (by Proposition~1).  In the
  original space, the back-transformation is nonlinear, so $\rcond>0$ in
  general.  However, COFAT-N inherits the copula's conditional
  dependence structure, which typically yields substantially lower
  $\rcond$ than OFAT-$\mu$ or other designs that ignore correlations.
  The residual atypicality reflects the gap between the Gaussian copula
  model and the true dependence structure.

\item \textbf{COFAT-NS (stochastic variant).}
  Analogously to COFAT-S, one may sample from the full conditional
  in the Gaussian space,
  $\tilde{\cvec}_{-s}=\tilde\alpha\,\tilde\bvec+\boldsymbol{\varepsilon}$
  with
  $\boldsymbol{\varepsilon}\sim\mathcal{N}(\mathbf{0},\,
  \tilde\Qmat-\tilde\bvec\tilde\bvec^\top)$,
  and map each draw back via \eqref{eq:cofat-n-formula}.  This preserves
  diversity while respecting the copula dependence.
\end{enumerate}

\paragraph{Summary of the COFAT-N procedure.}
\begin{enumerate}
  \item Estimate empirical CDFs $\hat F_1,\dots,\hat F_d$ from training data.
  \item Transform all training samples to Gaussian scores via \eqref{eq:copula-transform}.
  \item Estimate the correlation matrix $\tilde{\Rmat}$ of the transformed data.
  \item For a sweep of attribute $s$ at value $\alpha$:
    transform $\tilde\alpha=\Phi^{-1}(\hat F_s(\alpha))$,
    compute conditional mean $\tilde c_k=\tilde\alpha\,\tilde b_k$,
    and invert $c_k=\hat F_k^{-1}(\Phi(\tilde c_k))$ for all $k\neq s$.
\end{enumerate}

\label{app:baselines}
 
We evaluate \textsc{cofat}, \textsc{cofat-s} and \textsc{cofat-n} against seven baselines. All
designs request the target value $c_s=\alpha$, except \textsc{drop-}$c_s$, and differ only in how
they set the companions $\cvec_{-s}$. Below, $S$ denotes the set of target attributes swept in a domain: $S_r$, $S_s$ and $S_m$ are the
three appearance, four shape and three molecular target attributes of Experiments~A, B and~C. All attributes are
$z$-scored on the training set.
\begin{itemize}
\item \textbf{\textsc{ofat}-$\mu$}~\citep{hamby1994}: companions at their training means ($0$ in
  $z$-units).
\item \textbf{\textsc{ofat-med}}~\citep{small1990}: companions at their training medians.
\item \textbf{\textsc{ofat-rand}}~\citep{morris1991}: companions drawn independently from
  $\mathcal N(0,1)$, ignoring the correlation matrix $\Rmat$.
\item \textbf{\textsc{freeze}}~\citep{saltelli2008global}: the other swept attributes of the same
  domain ($S\setminus\{s\}$) are frozen at $0$; the remaining companions are set to their
  conditional mean, as in \textsc{cofat} (Sec.~\ref{sec:cofat-correlation}). For shape, all four
  attributes are in $S_s$, so \textsc{freeze} coincides with \textsc{ofat}-$\mu$ and is not
  reported separately.
\item \textbf{\textsc{k-means}}~\citep{lefusion2025}: $k$-means with $k{=}3$ clusters on the
  training attributes; at each sweep level, the centroid closest to $\alpha$ in coordinate $s$ is
  selected, its companions are copied, and $c_s$ is set to $\alpha$.
\item \textbf{\textsc{knn}}~\citep{blattmann2022}: at each sweep level, the companions are the
  average over the $5$ training samples whose value of attribute $s$ is closest to $\alpha$.
\item \textbf{\textsc{drop-}$c_s$}~\citep{lipsitch2010}: the target is muted, $c_s=0$, while the
  companions keep \textsc{cofat}'s values, $\cvec=(0,\ \alpha\bvec)$. This negative control tests
  whether obedience stems from the target itself or from its companions.
\end{itemize}


\subsection{Additional tables}
\label{app:tables}

\paragraph{Overview of appendix tables.}
The appendix tables are grouped by experiment: Exp.~A (radiomic
appearance, Tables~\ref{tab:red-rf}, \ref{tab:app-radiomics-query},
\ref{tab:radiomics-glcm-v2}, \ref{tab:radiomics-sre-v2}), Exp.~B (shape,
Tables~\ref{tab:red-shape}, \ref{tab:query-shape-4a},
\ref{tab:query-shape-4b}, \ref{tab:shape-elong-v2},
\ref{tab:shape-flat-v2}, \ref{tab:shape-irreg-v2}), and Exp.~C
(molecules, Tables~\ref{tab:red-mol}, \ref{tab:app-molecules-query},
\ref{tab:mol-bertz-v2}, \ref{tab:mol-molmr-v2},
\ref{tab:app-molecules-arm2}). Each group follows the same order.
(i)~A \emph{redundancy table} lists $R_s^2$ for every attribute and checks
the closed forms of Sec.~\ref{sec:method} against the queries actually
passed to the generator: $\rho/|\alpha|$ equals $1$ for \textsc{cofat}
and $1/\sqrt{1-R_s^2}$ for \textsc{ofat}-$\mu$, computed from the training
correlation matrix alone, before any sample is generated.
(ii)~A \emph{query-side table} reports $\rho$ and $\rho_{\mathrm{cond}}$
of every design at each sweep level. (iii)~\emph{Full result tables}, in
the format of Tables~\ref{tab:radiomics-main-v2}--\ref{tab:mol-arm1-v2},
cover the targets not shown in the main text: \texttt{glcm\_contrast} and
\texttt{glrlm\_SRE} (Exp.~A); \texttt{elongation}, \texttt{flatness}, and
\texttt{irregularity} (Exp.~B); and \texttt{BertzCT} and \texttt{MolMR}
(Exp.~C). For Exp.~C, Table~\ref{tab:app-molecules-arm2} additionally
reports the scaffold-anchored sweep per scaffold and descriptor,
including how often the scaffold is kept and extended.


\begin{table}[t]
\centering
\begin{threeparttable}
\caption{\textbf{Radiomics: redundancy and both closed forms.} For each of the three swept attributes: how redundant it is with
its $33$ companions ($R_s^2$) \emph{closed form}
evaluates the proposition ~\ref{prop:optimal-main} ; \emph{observed} builds the actual $34$-vector at each
of the five percentile levels, measures $\rho=\sqrt{\cvec^\top\Rmat^{-1}\cvec}$,
divides by the demand $|\alpha|$, and averages the five ratios --- exactly the
code path the generator's own queries go through, clipping to the model's
$\pm5$ input range included. Agreement between the two columns of each pair is
the check. The first pair is the floor: the best possible request is exactly as
implausible as the demand itself, $\rho(\cvec^\star)/|\alpha|=1$, and stays
there no matter how redundant the attribute becomes. The second pair is the
penalty for freezing the companions instead, $1/\sqrt{1-R_s^2}$, which is the
whole effect size of the correction --- from $12\times$ on
\texttt{glcm\_contrast} to $79\times$ on \texttt{fo\_mean}. Nothing here is
measured off a generated volume; it is arithmetic on the correlation matrix of
the $1080$ real training lesions. $R_s^2$ is given to six decimals.}
\label{tab:red-rf}
\small
\begin{tabular}{lccccc}
\toprule
& & \multicolumn{2}{c}{$\rho(\cvec^\star)/|\alpha|$} & \multicolumn{2}{c}{$\rho(\cvec^{\textsc{ofat-}\mu})  /|\alpha|$} \\
\cmidrule(lr){3-4}\cmidrule(lr){5-6}
attribute & $R_s^2$ & closed form & observed & closed form & observed \\
\midrule
\texttt{fo\_mean} & 0.999839 & 1.00000 & 1.00000 & 78.90919 & 78.90919 \\
\texttt{glcm\_contrast} & 0.993096 & 1.00000 & 1.00000 & 12.03537 & 12.03537 \\
\texttt{glrlm\_SRE} & 0.996069 & 1.00000 & 1.00000 & 15.94984 & 15.94984 \\
\bottomrule
\end{tabular}
\end{threeparttable}
\end{table}

\begin{table*}[t]
\centering
\scriptsize
\setlength{\tabcolsep}{2.2pt}
\renewcommand{\arraystretch}{0.82}
\caption{Radiomics, query side: statistical atypicality $\rho$ and conditional atypicality $\rho_{\mathrm{cond}}$ of each design at each sweep level. 
Lower $\rho$ indicates a more typical request, while lower $\rho_{\mathrm{cond}}$ indicates less atypicality added by the design. 
The row order follows the main results table.}
\label{tab:app-radiomics-query}
\resizebox{\textwidth}{!}{%
\begin{tabular}{lcccccccccccc}
\toprule
& \multicolumn{6}{c}{$\rho\downarrow$ \quad\emph{statistical atypicality}}
& \multicolumn{6}{c}{$\rho_{\mathrm{cond}}\downarrow$ \quad\emph{conditional atypicality}}\\
\cmidrule(lr){2-7}\cmidrule(lr){8-13}
Design & p10 & p25 & p50 & p75 & p90 & mean
& p10 & p25 & p50 & p75 & p90 & mean\\
\midrule

\multicolumn{13}{l}{\textbf{\texttt{fo\_mean}}\quad
$R_s^2=0.999839$, $\rho(\cvec^{\textsc{ofat-}\mu})/|\alpha|=78.91$}\\
\emph{requested }$\alpha$
& $-1.16$ & $-0.68$ & $-0.14$ & $+0.58$ & $+1.43$ & $0.80$
& --- & --- & --- & --- & --- & ---\\
\cmidrule(lr){1-13}

\textsc{ofat-rand}\citep{morris1991}
& 182.0 & 314.7 & 169.5 & 124.3 & 159.9 & 190.06
& 182.0 & 314.7 & 169.5 & 124.3 & 159.9 & 190.05\\
\textsc{ofat-med}\citep{small1990}
& 79.8 & 41.8 & 3.21 & 57.3 & 124.6 & 61.33
& 79.8 & 41.8 & 3.21 & 57.3 & 124.6 & 61.32\\
\textsc{ofat-}$\mu$\citep{hamby1994}
& 91.3 & 53.3 & 10.8 & 45.6 & 112.9 & 62.78
& 91.3 & 53.3 & 10.8 & 45.6 & 112.9 & 62.77\\
\textsc{drop-}$c_s$\citep{lipsitch2010}
& 91.3 & 53.3 & 10.8 & 45.6 & 112.9 & 62.77
& 91.3 & 53.3 & 10.8 & 45.6 & 112.9 & 62.77\\
\textsc{freeze}\citep{saltelli2008global}
& 1.17 & \textbf{0.68} & \textbf{0.14} & \textbf{0.58} & 1.44 & \textbf{0.80}
& 0.15 & 0.09 & 0.02 & 0.07 & 0.18 & 0.10\\
\textsc{k-means}\citep{lefusion2025}
& 56.6 & 18.7 & 18.1 & 65.6 & 2.29 & 32.26
& 56.6 & 18.6 & 18.1 & 65.6 & 1.79 & 32.16\\
\textsc{knn}\citep{blattmann2022}
& 2.02 & 1.29 & 1.01 & 1.17 & 2.06 & 1.51
& 1.65 & 1.10 & 1.00 & 1.02 & 1.48 & 1.25\\
\textsc{cofat} (ours)
& \textbf{1.16} & \textbf{0.68} & \textbf{0.14} & \textbf{0.58} & \textbf{1.43} & \textbf{0.80}
& \textbf{0.00} & \textbf{0.00} & \textbf{0.00} & \textbf{0.00} & \textbf{0.00} & \textbf{0.00}\\
\textsc{cofat-n} (ours)
& 3.15 & 3.57 & 3.21 & 3.37 & 8.84 & 4.43
& 2.93 & 3.51 & 3.21 & 3.32 & 8.72 & 4.34\\
\textsc{cofat-s} (ours)
& 4.79 & 5.54 & 5.07 & 5.82 & 4.89 & 5.22
& 4.65 & 5.50 & 5.06 & 5.79 & 4.68 & 5.14\\

\midrule
\multicolumn{13}{l}{\textbf{\texttt{glcm\_contrast}}\quad
$R_s^2=0.993096$, $\rho(\cvec^{\textsc{ofat-}\mu})/|\alpha|=12.04$}\\
\emph{requested }$\alpha$
& $-1.16$ & $-0.68$ & $-0.11$ & $+0.52$ & $+1.27$ & $0.75$
& --- & --- & --- & --- & --- & ---\\
\cmidrule(lr){1-13}

\textsc{ofat-rand}\citep{morris1991}
& 310.5 & 152.2 & 164.8 & 113.7 & 127.3 & 173.70
& 310.5 & 152.2 & 164.8 & 113.7 & 127.3 & 173.69\\
\textsc{ofat-med}\citep{small1990}
& 12.9 & 7.50 & 3.21 & 8.35 & 17.0 & 9.79
& 12.9 & 7.47 & 3.21 & 8.33 & 16.9 & 9.76\\
\textsc{ofat-}$\mu$\citep{hamby1994}
& 13.9 & 8.20 & 1.34 & 6.29 & 15.2 & 9.00
& 13.9 & 8.17 & 1.33 & 6.27 & 15.2 & 8.96\\
\textsc{drop-}$c_s$\citep{lipsitch2010}
& 13.9 & 8.17 & 1.33 & 6.27 & 15.2 & 8.96
& 13.9 & 8.17 & 1.33 & 6.27 & 15.2 & 8.96\\
\textsc{freeze}\citep{saltelli2008global}
& \textbf{1.16} & \textbf{0.68} & \textbf{0.11} & \textbf{0.52} & \textbf{1.27} & \textbf{0.75}
& 0.11 & 0.06 & 0.01 & 0.05 & 0.12 & 0.07\\
\textsc{k-means}\citep{lefusion2025}
& 10.2 & 4.60 & 2.11 & 3.43 & 6.59 & 5.38
& 10.1 & 4.55 & 2.11 & 3.39 & 6.47 & 5.32\\
\textsc{knn}\citep{blattmann2022}
& 1.47 & 1.20 & 1.26 & 1.19 & 1.82 & 1.39
& 0.92 & 0.99 & 1.26 & 1.07 & 1.31 & 1.11\\
\textsc{cofat} (ours)
& \textbf{1.16} & \textbf{0.68} & \textbf{0.11} & \textbf{0.52} & \textbf{1.27} & \textbf{0.75}
& \textbf{0.00} & \textbf{0.00} & \textbf{0.00} & \textbf{0.00} & \textbf{0.00} & \textbf{0.00}\\
\textsc{cofat-n} (ours)
& 4.19 & 3.53 & 3.21 & 6.24 & 2.87 & 4.01
& 4.03 & 3.47 & 3.21 & 6.22 & 2.58 & 3.90\\
\textsc{cofat-s} (ours)
& 5.56 & 6.03 & 5.48 & 5.93 & 6.76 & 5.95
& 5.44 & 5.99 & 5.48 & 5.90 & 6.64 & 5.89\\

\midrule
\multicolumn{13}{l}{\textbf{\texttt{glrlm\_SRE}}\quad
$R_s^2=0.996069$, $\rho(\cvec^{\textsc{ofat-}\mu})/|\alpha|=15.95$}\\
\emph{requested }$\alpha$
& $-1.19$ & $-0.55$ & $+0.09$ & $+0.65$ & $+1.20$ & $0.74$
& --- & --- & --- & --- & --- & ---\\
\cmidrule(lr){1-13}

\textsc{ofat-rand}\citep{morris1991}
& 451.7 & 258.4 & 310.7 & 160.0 & 386.3 & 313.40
& 451.7 & 258.4 & 310.7 & 160.0 & 386.3 & 313.40\\
\textsc{ofat-med}\citep{small1990}
& 20.7 & 10.9 & 3.21 & 9.37 & 17.8 & 12.40
& 20.7 & 10.8 & 3.21 & 9.34 & 17.8 & 12.38\\
\textsc{ofat-}$\mu$\citep{hamby1994}
& 19.0 & 8.85 & 1.47 & 10.3 & 19.1 & 11.74
& 18.9 & 8.83 & 1.47 & 10.3 & 19.0 & 11.71\\
\textsc{drop-}$c_s$\citep{lipsitch2010}
& 18.9 & 8.83 & 1.47 & 10.3 & 19.0 & 11.71
& 18.9 & 8.83 & 1.47 & 10.3 & 19.0 & 11.71\\
\textsc{freeze}\citep{saltelli2008global}
& 1.20 & 0.56 & \textbf{0.09} & \textbf{0.65} & 1.20 & \textbf{0.74}
& 0.14 & 0.07 & 0.01 & 0.08 & 0.14 & 0.09\\
\textsc{k-means}\citep{lefusion2025}
& 8.38 & 2.72 & 1.58 & 5.41 & 14.1 & 6.44
& 8.30 & 2.66 & 1.58 & 5.37 & 14.1 & 6.39\\
\textsc{knn}\citep{blattmann2022}
& 3.58 & 2.02 & 1.31 & 1.69 & 3.50 & 2.42
& 3.38 & 1.94 & 1.31 & 1.57 & 3.28 & 2.30\\
\textsc{cofat} (ours)
& \textbf{1.19} & \textbf{0.55} & \textbf{0.09} & \textbf{0.65} & \textbf{1.20} & \textbf{0.74}
& \textbf{0.00} & \textbf{0.00} & \textbf{0.00} & \textbf{0.00} & \textbf{0.00} & \textbf{0.00}\\
\textsc{cofat-n} (ours)
& 6.77 & 3.15 & 3.21 & 4.52 & 5.18 & 4.57
& 6.66 & 3.10 & 3.21 & 4.48 & 5.04 & 4.50\\
\textsc{cofat-s} (ours)
& 6.43 & 5.47 & 5.14 & 6.04 & 5.44 & 5.71
& 6.32 & 5.44 & 5.14 & 6.01 & 5.31 & 5.64\\

\bottomrule
\end{tabular}%
}
\end{table*}

\begin{table*}[t]
\centering
\footnotesize
\begin{threeparttable}
\caption{Quantitative results for appearance target \texttt{glcm\_contrast} (Exp. A). \textbf{Bold}~=~best in column.}
\label{tab:radiomics-glcm-v2}
\setlength{\tabcolsep}{2pt}
\renewcommand{\arraystretch}{0.85}
\begin{tabular*}{\linewidth}{@{\extracolsep{\fill}}lrrrrrrrrr@{}}
\toprule
& \multicolumn{3}{c}{Feasibility} & \multicolumn{3}{c}{Obedience}
& \multicolumn{2}{c}{Realism} & Novelty \\
\cmidrule(lr){2-4}\cmidrule(lr){5-7}\cmidrule(lr){8-9}\cmidrule(lr){10-10}
Design & $\bar\rho\!\downarrow$ & $\bar\rho_c\!\downarrow$ & An.\%$\!\downarrow$
& slope$\to\!1$ & bias$\to\!0$ & CCC$\!\uparrow$
& off-M.\%$\to\!5$ & $P_{\mathrm{app}}\!\to\!.68$
& copy\%$\!\downarrow$ \\
\midrule
\textsc{ofat-rand}\citep{morris1991} & 173.7 & 173.7 & 60 & +.65 & +.48 & .22 & \emph{79.1} & .15 & \textbf{0.9} \\
\textsc{ofat-med}\citep{small1990}   & 9.8 & 9.8 & \textbf{0} & +.29 & +.42 & .43 & 3.3 & .69 & 34.9 \\
\textsc{ofat-}$\mu$\citep{hamby1994} & 9.0 & 9.0 & \textbf{0} & +.15 & -.33 & .25 & 4.5 & .61 & 29.5 \\
\textsc{drop-}$c_s$\citep{lipsitch2010} & 9.0 & 9.0 & \textbf{0} & +.42 & -.20 & .68 & 4.5 & .62 & 29.2 \\
\textsc{freeze}\citep{saltelli2008global} & \textbf{0.8} & 0.07 & \textbf{0} & \textbf{+.69} & -.20 & \textbf{.90} & \emph{8.4} & .61 & 28.6 \\
\textsc{k-means}\citep{lefusion2025} & 5.4 & 5.3 & \textbf{0} & +.34 & \textbf{+.01} & .49 & 4.0 & .65 & 30.1 \\
\textsc{knn}\citep{blattmann2022}    & 1.4 & 1.1 & \textbf{0} & +.46 & +.16 & .68 & 3.0 & .66 & 33.2 \\
\midrule
\textsc{cofat} (ours)   & \textbf{0.8} & \textbf{0.0} & \textbf{0} & +.60 & -.20 & .85 & \textbf{4.9} & .62 & 28.1 \\
\textsc{cofat-n} (ours) & 4.0 & 3.9 & \textbf{0} & +.44 & +.45 & .59 & 3.4 & \textbf{.69} & 31.3 \\
\textsc{cofat-s} (ours) & 6.0 & 5.9 & 100 & +1.72 & -.10 & .63 & \emph{88.3} & .12 & \textbf{0.9} \\
\bottomrule
\end{tabular*}
\end{threeparttable}
\end{table*}

\begin{table*}[t]
\centering
\footnotesize
\begin{threeparttable}
\caption{Quantitative results for appearance target \texttt{glrlm\_SRE} (Exp. A). \textbf{Bold}~=~best in column.}
\label{tab:radiomics-sre-v2}
\setlength{\tabcolsep}{2pt}
\renewcommand{\arraystretch}{0.85}
\begin{tabular*}{\linewidth}{@{\extracolsep{\fill}}lrrrrrrrrr@{}}
\toprule
& \multicolumn{3}{c}{Feasibility} & \multicolumn{3}{c}{Obedience}
& \multicolumn{2}{c}{Realism} & Novelty \\
\cmidrule(lr){2-4}\cmidrule(lr){5-7}\cmidrule(lr){8-9}\cmidrule(lr){10-10}
Design & $\bar\rho\!\downarrow$ & $\bar\rho_c\!\downarrow$ & An.\%$\!\downarrow$
& slope$\to\!1$ & bias$\to\!0$ & CCC$\!\uparrow$
& off-M.\%$\to\!5$ & $P_{\mathrm{app}}\!\to\!.68$
& copy\%$\!\downarrow$ \\
\midrule
\textsc{ofat-rand}\citep{morris1991} & 313.4 & 313.4 & 100 & -.60 & -.40 & -.41 & \emph{96.6} & .13 & \textbf{1.6} \\
\textsc{ofat-med}\citep{small1990}   & 12.4 & 12.4 & \textbf{0} & -.70 & +1.03 & -.49 & \emph{16.5} & .46 & 20.4 \\
\textsc{ofat-}$\mu$\citep{hamby1994} & 11.7 & 11.7 & \textbf{0} & -.11 & +.35 & -.19 & \emph{25.9} & .47 & 23.3 \\
\textsc{drop-}$c_s$\citep{lipsitch2010} & 11.7 & 11.7 & 80 & +1.32 & +.87 & .64 & \emph{30.1} & .41 & 16.5 \\
\textsc{freeze}\citep{saltelli2008global} & \textbf{0.7} & 0.09 & 80 & +.88 & +.35 & .89 & \emph{20.1} & .53 & 24.7 \\
\textsc{k-means}\citep{lefusion2025} & 6.4 & 6.4 & \textbf{0} & +.16 & +.31 & .28 & \emph{9.5} & .56 & 22.6 \\
\textsc{knn}\citep{blattmann2022}    & 2.4 & 2.3 & \textbf{0} & +.61 & +.32 & .78 & \textbf{3.8} & .60 & 30.9 \\
\midrule
\textsc{cofat} (ours)   & \textbf{0.7} & \textbf{0.0} & 80 & +.78 & \textbf{+.05} & \textbf{.96} & \textbf{3.8} & .62 & 32.7 \\
\textsc{cofat-n} (ours) & 4.6 & 4.5 & \textbf{0} & +.40 & +.54 & .52 & 3.5 & \textbf{.68} & 33.7 \\
\textsc{cofat-s} (ours) & 5.7 & 5.6 & 80 & \textbf{+.93} & -.08 & .64 & \emph{57.3} & .25 & 5.6 \\
\bottomrule
\end{tabular*}
\end{threeparttable}
\end{table*}


\begin{table}[t]
\centering
\begin{threeparttable}
\caption{\textbf{Shape: redundancy and both closed forms.} The four dials the shape flow is conditioned on.
\texttt{volume} is omitted: it is not a conditioning input --- it is supplied at each query and is fixed at all percentiles. \emph{closed form} evaluates the proposition ~\ref{prop:optimal-main}; \emph{observed} builds the actual
five-dial vector at each of the five percentile levels the generator sweeps,
measures $\rho=\sqrt{\cvec^\top\Rmat^{-1}\cvec}$, divides by the demand
$|\alpha|$, and averages the five ratios. The first pair is the floor,
$\rho(\cvec^\star)/|\alpha|=1$ however redundant the dial; the second is the
penalty for freezing the other four, $1/\sqrt{1-R_s^2}$, here from
$1.49\times$ on \texttt{elongation} to $2.85\times$ on \texttt{sphericity}.
These are not the $34$-attribute numbers: scored against the full radiomics
vocabulary the ratios are far larger, because the redundancy is carried by
texture companions this five-dial space does not contain. Nothing here is
measured off a generated volume.}
\label{tab:red-shape}
\small
\begin{tabular}{lccccc}
\toprule
& & \multicolumn{2}{c}{$\rho(\cvec^\star)/|\alpha|$} & \multicolumn{2}{c}{$\rho(\cvec^{\textsc{ofat-}\mu})/|\alpha|$} \\
\cmidrule(lr){3-4}\cmidrule(lr){5-6}
attribute & $R_s^2$ & closed form & observed & closed form & observed \\
\midrule
\texttt{sphericity} & 0.877251 & 1.00000 & 1.00000 & 2.85424 & 2.85424 \\
\texttt{irregularity} & 0.856781 & 1.00000 & 1.00000 & 2.64241 & 2.64241 \\
\texttt{flatness} & 0.665493 & 1.00000 & 1.00000 & 1.72901 & 1.72901 \\
\texttt{elongation} & 0.551095 & 1.00000 & 1.00000 & 1.49253 & 1.49253 \\
\bottomrule
\end{tabular}
\end{threeparttable}
\end{table}

\begin{table}
\centering
\caption{\textbf{Shape, query side: atypicality across sweep levels.}
For \texttt{sphericity} and \texttt{elongation}, $\rho$ is the statistical atypicality of the whole request
and $\rho_{\mathrm{cond}}$ the conditional atypicality added by the design, in Mahalanobis units.}
\label{tab:query-shape-4a}
\scriptsize
\setlength{\tabcolsep}{3pt}
\resizebox{\textwidth}{!}{
\begin{tabular}{lcccccccccccc}
\toprule
& \multicolumn{6}{c}{$\rho\ \downarrow$ --- statistical atypicality}
& \multicolumn{6}{c}{$\rho_{\mathrm{cond}}\ \downarrow$ --- conditional atypicality} \\
\cmidrule(lr){2-7}\cmidrule(lr){8-13}
design & $p_{10}$ & $p_{25}$ & $p_{50}$ & $p_{75}$ & $p_{90}$ & mean
& $p_{10}$ & $p_{25}$ & $p_{50}$ & $p_{75}$ & $p_{90}$ & mean \\
\midrule

\multicolumn{13}{l}{\emph{swept: \texttt{sphericity}} \quad
$R_s^2 = 0.8773$ \emph{(4-dial)}, $\alpha \in [-1.49, 1.19]$} \\

\textsc{ofat-rand}\citep{morris1991}
& 3.95 & 2.70 & 3.71 & 5.07 & 3.60 & 3.81
& 3.65 & 2.61 & 3.71 & 5.01 & 3.39 & 3.68 \\

\textsc{ofat-med}\citep{small1990}
& 5.17 & 2.93 & 0.63 & 1.39 & 2.56 & 2.53
& 4.95 & 2.84 & 0.60 & 1.16 & 2.26 & 2.36 \\

\textsc{ofat-}$\mu$\citep{hamby1994}
& 4.25 & 1.99 & 0.51 & 2.19 & 3.40 & 2.47
& 3.98 & 1.87 & 0.48 & 2.05 & 3.19 & 2.31 \\

\textsc{drop-}$c_s$\citep{lipsitch2010}
& 3.98 & 1.87 & 0.48 & 2.05 & 3.19 & 2.31
& 3.98 & 1.87 & 0.48 & 2.05 & 3.19 & 2.31 \\

\textsc{freeze}\citep{saltelli2008global}
& 1.49 & 0.70 & 0.18 & 0.77 & 1.19 & 0.87
& 0.00 & 0.00 & 0.00 & 0.00 & 0.00 & 0.00 \\

\textsc{k-means}\citep{lefusion2025}
& 2.22 & 1.70 & 1.33 & 0.92 & 1.92 & 1.62
& 1.64 & 1.55 & 1.32 & 0.51 & 1.51 & 1.31 \\

\textsc{knn}\citep{blattmann2022}
& 1.61 & 1.33 & 0.57 & 0.81 & 1.46 & 1.15
& 0.62 & 1.13 & 0.54 & 0.25 & 0.84 & 0.68 \\

\textbf{\textsc{cofat}}
& \textbf{1.49} & \textbf{0.70} & \textbf{0.18} & \textbf{0.77} & \textbf{1.19} & \textbf{0.87}
& \textbf{0.00} & \textbf{0.00} & \textbf{0.00} & \textbf{0.00} & \textbf{0.00} & \textbf{0.00} \\

\textbf{\textsc{cofat-n}}
& 1.56 & 1.25 & 0.63 & 0.86 & 1.46 & 1.15
& 0.47 & 1.04 & 0.60 & 0.39 & 0.84 & 0.67 \\

\textbf{\textsc{cofat-s}}
& 1.79 & 1.81 & 1.16 & 1.64 & 2.54 & 1.79
& 1.00 & 1.67 & 1.15 & 1.45 & 2.24 & 1.50 \\

\midrule
\multicolumn{13}{l}{\emph{swept: \texttt{elongation}} \quad
$R_s^2 = 0.5511$ \emph{(4-dial)}, $\alpha \in [-1.42, 1.17]$} \\

\textsc{ofat-rand}\citep{morris1991}
& 4.96 & 2.37 & 3.93 & 3.35 & 2.20 & 3.36
& 4.75 & 2.29 & 3.92 & 3.26 & 1.87 & 3.22 \\

\textsc{ofat-med}\citep{small1990}
& 2.24 & 1.11 & 0.63 & 1.21 & 1.80 & 1.40
& 1.73 & 0.93 & 0.60 & 0.96 & 1.37 & 1.12 \\

\textsc{ofat-}$\mu$\citep{hamby1994}
& 2.12 & 0.91 & 0.28 & 1.10 & 1.75 & 1.23
& 1.58 & 0.67 & 0.21 & 0.82 & 1.30 & 0.91 \\

\textsc{drop-}$c_s$\citep{lipsitch2010}
& 1.58 & 0.67 & 0.21 & 0.82 & 1.30 & 0.91
& 1.58 & 0.67 & 0.21 & 0.82 & 1.30 & 0.91 \\

\textsc{freeze}\citep{saltelli2008global}
& 1.42 & 0.61 & 0.19 & 0.74 & 1.17 & 0.83
& 0.00 & 0.00 & 0.00 & 0.00 & 0.00 & 0.00 \\

\textsc{k-means}\citep{lefusion2025}
& 1.48 & 1.12 & 2.15 & 0.83 & 1.27 & 1.37
& 0.39 & 0.94 & 2.14 & 0.37 & 0.49 & 0.87 \\

\textsc{knn}\citep{blattmann2022}
& 1.46 & 0.66 & 0.29 & 0.92 & 1.19 & 0.90
& 0.33 & 0.26 & 0.23 & 0.54 & 0.18 & 0.31 \\

\textbf{\textsc{cofat}}
& \textbf{1.42} & \textbf{0.61} & \textbf{0.19} & \textbf{0.74} & \textbf{1.17} & \textbf{0.83}
& \textbf{0.00} & \textbf{0.00} & \textbf{0.00} & \textbf{0.00} & \textbf{0.00} & \textbf{0.00} \\

\textbf{\textsc{cofat-n}}
& 1.55 & 0.89 & 0.63 & 0.90 & 1.25 & 1.04
& 0.61 & 0.65 & 0.60 & 0.51 & 0.43 & 0.56 \\

\textbf{\textsc{cofat-s}}
& 1.80 & 1.77 & 1.74 & 0.83 & 2.93 & 1.81
& 1.10 & 1.66 & 1.73 & 0.38 & 2.69 & 1.51 \\

\bottomrule
\end{tabular}%
}
\end{table}

\begin{table}
\centering
\caption{\textbf{Shape, query side: atypicality across sweep levels.}
For \texttt{flatness} and \texttt{irregularity}, $\rho$ is the statistical atypicality of the whole request
and $\rho_{\mathrm{cond}}$ the conditional atypicality added by the design, in Mahalanobis units.}
\label{tab:query-shape-4b}
\scriptsize
\setlength{\tabcolsep}{3pt}
\resizebox{\textwidth}{!}{
\begin{tabular}{lcccccccccccc}
\toprule
& \multicolumn{6}{c}{$\rho\ \downarrow$ --- statistical atypicality}
& \multicolumn{6}{c}{$\rho_{\mathrm{cond}}\ \downarrow$ --- conditional atypicality} \\
\cmidrule(lr){2-7}\cmidrule(lr){8-13}
design & $p_{10}$ & $p_{25}$ & $p_{50}$ & $p_{75}$ & $p_{90}$ & mean
& $p_{10}$ & $p_{25}$ & $p_{50}$ & $p_{75}$ & $p_{90}$ & mean \\
\midrule

\multicolumn{13}{l}{\emph{swept: \texttt{flatness}} \quad
$R_s^2 = 0.6655$ \emph{(4-dial)}, $\alpha \in [-1.38, 1.23]$} \\

\textsc{ofat-rand}\citep{morris1991}
& 3.83 & 2.71 & 6.04 & 6.29 & 3.88 & 4.55
& 3.57 & 2.61 & 6.04 & 6.25 & 3.68 & 4.43 \\

\textsc{ofat-med}\citep{small1990}
& 2.62 & 1.55 & 0.63 & 1.33 & 2.07 & 1.64
& 2.22 & 1.36 & 0.62 & 1.09 & 1.67 & 1.39 \\

\textsc{ofat-}$\mu$\citep{hamby1994}
& 2.39 & 1.26 & 0.14 & 1.32 & 2.13 & 1.45
& 1.95 & 1.03 & 0.11 & 1.08 & 1.73 & 1.18 \\

\textsc{drop-}$c_s$\citep{lipsitch2010}
& 1.95 & 1.03 & 0.11 & 1.08 & 1.73 & 1.18
& 1.95 & 1.03 & 0.11 & 1.08 & 1.73 & 1.18 \\

\textsc{freeze}\citep{saltelli2008global}
& 1.38 & 0.73 & 0.08 & 0.76 & 1.23 & 0.84
& 0.00 & 0.00 & 0.00 & 0.00 & 0.00 & 0.00 \\

\textsc{k-means}\citep{lefusion2025}
& 1.50 & 2.08 & 1.10 & 0.80 & 1.36 & 1.37
& 0.58 & 1.94 & 1.09 & 0.24 & 0.59 & 0.89 \\

\textsc{knn}\citep{blattmann2022}
& 1.41 & 0.86 & 0.26 & 0.86 & 1.31 & 0.94
& 0.28 & 0.46 & 0.24 & 0.40 & 0.46 & 0.37 \\

\textbf{\textsc{cofat}}
& \textbf{1.38} & \textbf{0.73} & \textbf{0.08} & \textbf{0.76} & \textbf{1.23} & \textbf{0.84}
& \textbf{0.00} & \textbf{0.00} & \textbf{0.00} & \textbf{0.00} & \textbf{0.00} & \textbf{0.00} \\

\textbf{\textsc{cofat-n}}
& 1.54 & 1.06 & 0.63 & 0.87 & 1.26 & 1.07
& 0.69 & 0.77 & 0.62 & 0.42 & 0.27 & 0.56 \\

\textbf{\textsc{cofat-s}}
& 2.99 & 2.23 & 2.95 & 3.70 & 1.62 & 2.70
& 2.65 & 2.11 & 2.95 & 3.62 & 1.06 & 2.48 \\

\midrule

\multicolumn{13}{l}{\emph{swept: \texttt{irregularity}} \quad
$R_s^2 = 0.8568$ \emph{(4-dial)}, $\alpha \in [-0.80, 1.27]$} \\

\textsc{ofat-rand}\citep{morris1991}
& 3.37 & 2.34 & 1.68 & 4.05 & 3.24 & 2.93
& 3.27 & 2.25 & 1.64 & 4.04 & 2.98 & 2.84 \\

\textsc{ofat-med}\citep{small1990}
& 1.72 & 1.30 & 0.63 & 1.24 & 3.80 & 1.74
& 1.52 & 1.14 & 0.52 & 1.21 & 3.59 & 1.60 \\

\textsc{ofat-}$\mu$\citep{hamby1994}
& 2.11 & 1.68 & 0.92 & 0.74 & 3.35 & 1.76
& 1.95 & 1.55 & 0.86 & 0.68 & 3.10 & 1.63 \\

\textsc{drop-}$c_s$\citep{lipsitch2010}
& 1.95 & 1.55 & 0.86 & 0.68 & 3.10 & 1.63
& 1.95 & 1.55 & 0.86 & 0.68 & 3.10 & 1.63 \\

\textsc{freeze}\citep{saltelli2008global}
& 0.80 & 0.63 & 0.35 & 0.28 & 1.27 & 0.67
& 0.00 & 0.00 & 0.00 & 0.00 & 0.00 & 0.00 \\

\textsc{k-means}\citep{lefusion2025}
& 1.04 & 0.80 & 0.87 & 1.11 & 2.13 & 1.19
& 0.67 & 0.48 & 0.79 & 1.07 & 1.71 & 0.95 \\

\textsc{knn}\citep{blattmann2022}
& 1.46 & 0.79 & 0.58 & 1.36 & 1.59 & 1.16
& 1.22 & 0.48 & 0.46 & 1.33 & 0.96 & 0.89 \\

\textbf{\textsc{cofat}}
& \textbf{0.80} & \textbf{0.63} & \textbf{0.35} & \textbf{0.28} & \textbf{1.27} & \textbf{0.67}
& \textbf{0.00} & \textbf{0.00} & \textbf{0.00} & \textbf{0.00} & \textbf{0.00} & \textbf{0.00} \\

\textbf{\textsc{cofat-n}}
& 1.46 & 0.86 & 0.63 & 1.25 & 1.56 & 1.15
& 1.22 & 0.58 & 0.52 & 1.22 & 0.91 & 0.89 \\

\textbf{\textsc{cofat-s}}
& 1.78 & 1.96 & 1.11 & 1.76 & 1.88 & 1.70
& 1.59 & 1.85 & 1.05 & 1.74 & 1.39 & 1.52 \\

\bottomrule
\end{tabular}
}
\end{table}


\begin{table*}[t]
\centering
\footnotesize
\begin{threeparttable}
\caption{Quantitative results for shape target \texttt{elongation} (Exp. B).
\textbf{Bold}~=~best in column.}
\label{tab:shape-elong-v2}
\setlength{\tabcolsep}{2pt}
\renewcommand{\arraystretch}{0.85}
\begin{tabular*}{\linewidth}{@{\extracolsep{\fill}}lrrrrrrrrr@{}}
\toprule
& \multicolumn{3}{c}{Feasibility} & \multicolumn{4}{c}{Obedience}
& \multicolumn{1}{c}{Realism} & \multicolumn{1}{c}{Novelty} \\
\cmidrule(lr){2-4}\cmidrule(lr){5-8}\cmidrule(lr){9-9}\cmidrule(lr){10-10}
Design & $\bar\rho\!\downarrow$ & $\bar\rho_{\mathrm{c}}\!\downarrow$ & An.\%$\!\downarrow$
& slope$\!\uparrow$ & bias$\!\downarrow$ & CCC$\!\uparrow$ & drift$\!\downarrow$
& off-M.\% & copy\%$\!\downarrow$ \\
\midrule
\textsc{ofat-rand}\citep{morris1991} & 3.36 & 3.22 & 20 & .00 & .50 & .00 & 0.66 & 21.2 & \textbf{18.2} \\
\textsc{ofat-med}\citep{small1990} & 1.40 & 1.12 & 0 & .11 & .72 & .14 & 0.39 & 0.0 & 59.0 \\
\textsc{ofat-}$\mu$\citep{hamby1994} & 1.23 & 0.91 & 0 & .12 & .61 & .16 & 0.40 & 0.0 & 50.8 \\
\textsc{drop-}$c_s$\citep{lipsitch2010} & 0.91 & 0.91 & 0 & .30 & .60 & .40 & 0.39 & 0.0 & 48.0 \\
\textsc{k-means}\citep{lefusion2025} & 1.37 & 0.87 & 0 & .42 & .46 & .58 & 0.45 & 0.0 & 54.8 \\
\textsc{knn}\citep{blattmann2022} & 0.90 & 0.31 & 0 & .42 & .58 & .54 & \textbf{0.38} & 0.0 & 57.2 \\
\midrule
\textsc{cofat} (ours) & \textbf{0.83} & \textbf{0.00} & 0 & .41 & .58 & .53 & 0.39 & 0.0 & 47.2 \\
\textsc{cofat-n} (ours) & 1.04 & 0.56 & 0 & .43 & .64 & .52 & \textbf{0.38} & 0.0 & 56.4 \\
\textsc{cofat-s} (ours) & 1.81 & 1.51 & 0 & \textbf{.54} & \textbf{.43} & \textbf{.72} & 0.53 & 0.0 & 55.6 \\
\bottomrule
\end{tabular*}
\end{threeparttable}
\end{table*}

\begin{table*}[t]
\centering
\footnotesize
\begin{threeparttable}
\caption{Quantitative results for shape target \texttt{flatness} (Exp. B).
\textbf{Bold}~=~best in column.}
\label{tab:shape-flat-v2}
\setlength{\tabcolsep}{2pt}
\renewcommand{\arraystretch}{0.85}
\begin{tabular*}{\linewidth}{@{\extracolsep{\fill}}lrrrrrrrrr@{}}
\toprule
& \multicolumn{3}{c}{Feasibility} & \multicolumn{4}{c}{Obedience}
& \multicolumn{1}{c}{Realism} & \multicolumn{1}{c}{Novelty} \\
\cmidrule(lr){2-4}\cmidrule(lr){5-8}\cmidrule(lr){9-9}\cmidrule(lr){10-10}
Design & $\bar\rho\!\downarrow$ & $\bar\rho_{\mathrm{c}}\!\downarrow$ & An.\%$\!\downarrow$
& slope$\!\uparrow$ & bias$\!\downarrow$ & CCC$\!\uparrow$ & drift$\!\downarrow$
& off-M.\% & copy\%$\!\downarrow$ \\
\midrule
\textsc{ofat-rand}\citep{morris1991} & 4.55 & 4.43 & 0 & .40 & \textbf{.78} & .41 & 0.74 & 0.0 & 36.4 \\
\textsc{ofat-med}\citep{small1990} & 1.64 & 1.39 & 0 & .40 & .97 & .36 & 0.32 & 0.0 & 55.8 \\
\textsc{ofat-}$\mu$\citep{hamby1994} & 1.45 & 1.18 & 0 & .41 & .82 & .43 & 0.36 & 0.0 & 50.4 \\
\textsc{drop-}$c_s$\citep{lipsitch2010} & 1.18 & 1.18 & 0 & .30 & .88 & .31 & 0.37 & 0.0 & 56.0 \\
\textsc{k-means}\citep{lefusion2025} & 1.37 & 0.89 & 0 & .67 & .85 & .59 & 0.36 & 0.0 & 52.0 \\
\textsc{knn}\citep{blattmann2022} & 0.94 & 0.37 & 0 & \textbf{.68} & .85 & .60 & 0.32 & 0.0 & 53.6 \\
\midrule
\textsc{cofat} (ours) & \textbf{0.84} & \textbf{0.00} & 0 & \textbf{.68} & .80 & \textbf{.62} & 0.35 & 0.0 & 54.8 \\
\textsc{cofat-n} (ours) & 1.07 & 0.56 & 0 & .66 & .88 & .57 & \textbf{0.31} & 0.0 & 55.4 \\
\textsc{cofat-s} (ours) & 2.70 & 2.48 & 0 & .63 & .96 & .50 & 0.65 & 10.6 & \textbf{31.4} \\
\bottomrule
\end{tabular*}
\end{threeparttable}
\end{table*}

\begin{table*}[t]
\centering
\footnotesize
\begin{threeparttable}
\caption{Quantitative results for shape target \texttt{irregularity} (Exp. B).
\textbf{Bold}~=~best in column.}
\label{tab:shape-irreg-v2}
\setlength{\tabcolsep}{2pt}
\renewcommand{\arraystretch}{0.85}
\begin{tabular*}{\linewidth}{@{\extracolsep{\fill}}lrrrrrrrrr@{}}
\toprule
& \multicolumn{3}{c}{Feasibility} & \multicolumn{4}{c}{Obedience}
& \multicolumn{1}{c}{Realism} & \multicolumn{1}{c}{Novelty} \\
\cmidrule(lr){2-4}\cmidrule(lr){5-8}\cmidrule(lr){9-9}\cmidrule(lr){10-10}
Design & $\bar\rho\!\downarrow$ & $\bar\rho_{\mathrm{c}}\!\downarrow$ & An.\%$\!\downarrow$
& slope$\!\uparrow$ & bias$\!\downarrow$ & CCC$\!\uparrow$ & drift$\!\downarrow$
& off-M.\% & copy\%$\!\downarrow$ \\
\midrule
\textsc{ofat-rand}\citep{morris1991} & 2.93 & 2.84 & 80 & .45 & -.34 & .65 & 0.64 & 0.0 & 58.6 \\
\textsc{ofat-med}\citep{small1990} & 1.74 & 1.60 & 80 & .36 & -.39 & .53 & 0.52 & 0.0 & 53.6 \\
\textsc{ofat-}$\mu$\citep{hamby1994} & 1.76 & 1.63 & 100 & .37 & -.35 & .56 & 0.56 & 0.0 & 52.4 \\
\textsc{drop-}$c_s$\citep{lipsitch2010} & 1.63 & 1.63 & 100 & .22 & -.34 & .37 & 0.50 & 0.0 & 54.6 \\
\textsc{k-means}\citep{lefusion2025} & 1.19 & 0.95 & 100 & \textbf{.67} & -.29 & \textbf{.84} & 0.48 & 0.0 & 47.2 \\
\textsc{knn}\citep{blattmann2022} & 1.16 & 0.89 & \textbf{0} & .64 & \textbf{-.28} & \textbf{.84} & 0.51 & 0.0 & 50.2 \\
\midrule
\textsc{cofat} (ours) & \textbf{0.67} & \textbf{0.00} & 100 & .56 & -.32 & .76 & 0.51 & 0.0 & 49.0 \\
\textsc{cofat-n} (ours) & 1.15 & 0.89 & \textbf{0} & .64 & -.29 & .83 & \textbf{0.47} & 0.0 & 49.6 \\
\textsc{cofat-s} (ours) & 1.70 & 1.52 & 80 & .54 & -.38 & .71 & 0.83 & 0.0 & \textbf{46.6} \\
\bottomrule
\end{tabular*}
\end{threeparttable}
\end{table*}


\begin{table}[t]
\centering
\begin{threeparttable}
\caption{\textbf{Molecules: redundancy and both closed forms.} All thirteen ZINC descriptors the decoder is conditioned on,
ordered by redundancy. \emph{closed} evaluates the proposition ~\ref{prop:optimal-main}; \emph{observed}
builds the actual $13$-vector at each of the five percentile levels, measures
$\rho=\sqrt{\cvec^\top\Rmat^{-1}\cvec}$, divides by the demand $|\alpha|$, and
averages the five ratios. The first pair is the floor,
$\rho(\cvec^\star)/|\alpha|=1$ for every descriptor however redundant; the
second is the penalty for freezing the companions, $1/\sqrt{1-R_s^2}$. This is
the domain where the law makes a \emph{within-domain, quantitative} prediction
rather than a demonstration: molecular descriptors are not uniformly entangled
the way radiomics features are --- redundancy here ranges from $0.97$ on
\texttt{HeavyAtoms} down to $0.25$ on \texttt{QED} --- so the ordering of this
column predicts, from the correlation matrix alone and before a single molecule
is generated, which dials the frozen query will break. The three swept dials
(\texttt{HeavyAtoms}, \texttt{BertzCT}, \texttt{MolMR}) are the three most
redundant. Nothing here is measured off a generated molecule;
it is arithmetic on the correlation matrix of the $94{,}513$ ZINC training
molecules.}
\label{tab:red-mol}
\small
\begin{tabular}{lccccc}
\toprule
& & \multicolumn{2}{c}{$\rho(\cvec^\star)/|\alpha|$} & \multicolumn{2}{c}{$\rho(\cvec^{\textsc{ofat-}\mu})/|\alpha|$} \\
\cmidrule(lr){3-4}\cmidrule(lr){5-6}
attribute & $R_s^2$ & closed form & observed & closed form & observed \\
\midrule
\texttt{HeavyAtoms} & 0.9656 & 1.0000 & 1.0000 & 5.3912 & 5.3912 \\
\texttt{BertzCT} & 0.9641 & 1.0000 & 1.0000 & 5.2756 & 5.2756 \\
\texttt{MolMR} & 0.9516 & 1.0000 & 1.0000 & 4.5460 & 4.5460 \\
\texttt{MolWt} & 0.9129 & 1.0000 & 1.0000 & 3.3884 & 3.3884 \\
\texttt{NumAromRings} & 0.9116 & 1.0000 & 1.0000 & 3.3640 & 3.3640 \\
\texttt{TPSA} & 0.8239 & 1.0000 & 1.0000 & 2.3830 & 2.3830 \\
\texttt{NumHAcceptors} & 0.7605 & 1.0000 & 1.0000 & 2.0433 & 2.0433 \\
\texttt{FracCSP3} & 0.7538 & 1.0000 & 1.0000 & 2.0154 & 2.0154 \\
\texttt{NumAliphRings} & 0.6952 & 1.0000 & 1.0000 & 1.8113 & 1.8113 \\
\texttt{MolLogP} & 0.5821 & 1.0000 & 1.0000 & 1.5469 & 1.5469 \\
\texttt{NumRotBonds} & 0.5549 & 1.0000 & 1.0000 & 1.4988 & 1.4988 \\
\texttt{NumHDonors} & 0.5394 & 1.0000 & 1.0000 & 1.4734 & 1.4734 \\
\texttt{QED} & 0.2517 & 1.0000 & 1.0000 & 1.1560 & 1.1560 \\
\bottomrule
\end{tabular}
\end{threeparttable}
\end{table}

\begin{table}[t]
\centering
\caption{\textbf{Molecules, query side: atypicality across sweep levels.}
For \texttt{HeavyAtoms}, \texttt{BertzCT}, and \texttt{MolMR}, $\rho$ is the statistical atypicality of the whole request and $\rho_{\mathrm{cond}}$ the conditional atypicality added by the design, in Mahalanobis units.}
\label{tab:app-molecules-query}
\scriptsize
\resizebox{\textwidth}{!}{
\setlength{\tabcolsep}{3pt}
\begin{tabular}{lcccccccccccc}
\toprule
& \multicolumn{6}{c}{$\rho\ \downarrow$ --- statistical atypicality}
& \multicolumn{6}{c}{$\rho_{\mathrm{cond}}\ \downarrow$ --- conditional atypicality} \\
\cmidrule(lr){2-7}\cmidrule(lr){8-13}
design & $p_{10}$ & $p_{25}$ & $p_{50}$ & $p_{75}$ & $p_{90}$ & mean
& $p_{10}$ & $p_{25}$ & $p_{50}$ & $p_{75}$ & $p_{90}$ & mean \\
\midrule

\multicolumn{13}{l}{\textbf{HeavyAtoms} \quad $R_s^2 = 0.9656$, $\rho(\cvec^{\textsc{ofat-}\mu})/|\alpha|=5.39$, $\alpha \in [-1.37, 1.31]$} \\
\textsc{ofat-rand}\citep{morris1991} & 8.90 & 17.73 & 16.78 & 17.88 & 9.50 & 14.16 & 8.80 & 17.72 & 16.78 & 17.87 & 9.41 & 14.11 \\
\textsc{ofat-med}\citep{small1990} & 7.60 & 4.06 & 1.15 & 3.50 & 7.02 & 4.67 & 7.47 & 4.00 & 1.15 & 3.44 & 6.90 & 4.59 \\
\textsc{ofat-}$\mu$\citep{hamby1994} & 7.36 & 3.75 & 0.14 & 3.48 & 7.09 & 4.36 & 7.23 & 3.68 & 0.13 & 3.42 & 6.97 & 4.29 \\
\textsc{drop-}$c_s$\citep{lipsitch2010} & 7.23 & 3.68 & 0.13 & 3.42 & 6.97 & 4.29 & 7.23 & 3.68 & 0.13 & 3.42 & 6.97 & 4.29 \\
\textsc{freeze}\citep{saltelli2008global} & 5.49 & 2.80 & 0.10 & 2.59 & 5.29 & 3.26 & 5.32 & 2.71 & 0.10 & 2.51 & 5.13 & 3.15 \\
\textsc{k-means}\citep{lefusion2025} & 2.14 & 2.26 & 0.67 & 3.26 & 1.62 & 1.99 & 1.65 & 2.15 & 0.67 & 3.20 & 0.94 & 1.72 \\
\textsc{knn}\citep{blattmann2022} & 1.41 & 0.75 & 0.44 & 0.70 & 1.39 & 0.94 & 0.37 & 0.27 & 0.43 & 0.27 & 0.45 & 0.36 \\
\textbf{\textsc{cofat}} & \textbf{1.37} & \textbf{0.70} & \textbf{0.03} & \textbf{0.64} & \textbf{1.31} & \textbf{0.81} & \textbf{0.00} & \textbf{0.00} & \textbf{0.00} & \textbf{0.00} & \textbf{0.00} & \textbf{0.00} \\
\textsc{cofat-n} & 1.84 & 2.69 & 1.18 & 1.49 & 1.90 & 1.82 & 1.23 & 2.60 & 1.18 & 1.35 & 1.37 & 1.55 \\
\textsc{cofat-s} & 4.65 & 2.96 & 2.30 & 2.55 & 3.51 & 3.20 & 4.45 & 2.88 & 2.30 & 2.47 & 3.25 & 3.07 \\

\midrule
\multicolumn{13}{l}{\textbf{BertzCT} \quad $R_s^2 = 0.9641$, $\rho(\cvec^{\textsc{ofat-}\mu})/|\alpha|=5.28$, $\alpha \in [-1.25, 1.34]$} \\
\textsc{ofat-rand}\citep{morris1991} & 13.40 & 14.39 & 7.42 & 7.23 & 12.24 & 10.93 & 13.34 & 14.37 & 7.42 & 7.20 & 12.16 & 10.90 \\
\textsc{ofat-med}\citep{small1990} & 6.93 & 4.14 & 1.15 & 3.22 & 6.88 & 4.46 & 6.81 & 4.08 & 1.15 & 3.16 & 6.75 & 4.39 \\
\textsc{ofat-}$\mu$\citep{hamby1994} & 6.60 & 3.76 & 0.32 & 3.32 & 7.07 & 4.21 & 6.48 & 3.69 & 0.31 & 3.26 & 6.94 & 4.14 \\
\textsc{drop-}$c_s$\citep{lipsitch2010} & 6.48 & 3.69 & 0.31 & 3.26 & 6.94 & 4.14 & 6.48 & 3.69 & 0.31 & 3.26 & 6.94 & 4.14 \\
\textsc{freeze}\citep{saltelli2008global} & 2.22 & 1.26 & 0.11 & 1.12 & 2.38 & 1.42 & 1.83 & 1.04 & 0.09 & 0.92 & 1.96 & 1.17 \\
\textsc{k-means}\citep{lefusion2025} & 1.43 & 2.49 & 0.78 & 3.13 & 1.48 & 1.86 & 0.69 & 2.39 & 0.78 & 3.07 & 0.63 & 1.51 \\
\textsc{knn}\citep{blattmann2022} & 1.34 & 0.77 & 0.63 & 0.71 & 1.41 & 0.97 & 0.48 & 0.28 & 0.63 & 0.32 & 0.43 & 0.43 \\
\textbf{\textsc{cofat}} & \textbf{1.25} & \textbf{0.71} & \textbf{0.06} & \textbf{0.63} & \textbf{1.34} & \textbf{0.80} & \textbf{0.00} & \textbf{0.00} & \textbf{0.00} & \textbf{0.00} & \textbf{0.00} & \textbf{0.00} \\
\textsc{cofat-n} & 1.46 & 1.29 & 1.15 & 1.51 & 1.61 & 1.40 & 0.76 & 1.08 & 1.15 & 1.37 & 0.89 & 1.05 \\
\textsc{cofat-s} & 3.22 & 4.20 & 2.86 & 3.37 & 3.37 & 3.40 & 2.97 & 4.14 & 2.86 & 3.31 & 3.09 & 3.27 \\

\midrule
\multicolumn{13}{l}{\textbf{MolMR} \quad $R_s^2 = 0.9516$, $\rho(\cvec^{\textsc{ofat-}\mu})/|\alpha|=4.55$, $\alpha \in [-1.28, 1.28]$} \\
\textsc{ofat-rand}\citep{morris1991} & 12.83 & 9.79 & 8.71 & 13.35 & 12.21 & 11.38 & 12.77 & 9.77 & 8.71 & 13.33 & 12.14 & 11.34 \\
\textsc{ofat-med}\citep{small1990} & 5.80 & 3.13 & 1.15 & 3.27 & 6.02 & 3.87 & 5.66 & 3.06 & 1.15 & 3.21 & 5.89 & 3.79 \\
\textsc{ofat-}$\mu$\citep{hamby1994} & 5.80 & 3.02 & 0.01 & 2.95 & 5.80 & 3.52 & 5.66 & 2.95 & 0.01 & 2.88 & 5.66 & 3.43 \\
\textsc{drop-}$c_s$\citep{lipsitch2010} & 5.66 & 2.95 & 0.01 & 2.88 & 5.66 & 3.43 & 5.66 & 2.95 & 0.01 & 2.88 & 5.66 & 3.43 \\
\textsc{freeze}\citep{saltelli2008global} & 2.26 & 1.18 & 0.01 & 1.15 & 2.26 & 1.37 & 1.87 & 0.97 & 0.00 & 0.95 & 1.87 & 1.13 \\
\textsc{k-means}\citep{lefusion2025} & 1.76 & 1.99 & 0.59 & 2.64 & 1.60 & 1.71 & 1.21 & 1.87 & 0.59 & 2.56 & 0.96 & 1.44 \\
\textsc{knn}\citep{blattmann2022} & 1.31 & 0.72 & 0.43 & 0.70 & 1.33 & 0.89 & 0.29 & 0.26 & 0.43 & 0.25 & 0.36 & 0.32 \\
\textbf{\textsc{cofat}} & \textbf{1.28} & \textbf{0.67} & \textbf{0.00} & \textbf{0.65} & \textbf{1.28} & \textbf{0.77} & \textbf{0.00} & \textbf{0.00} & \textbf{0.00} & \textbf{0.00} & \textbf{0.00} & \textbf{0.00} \\
\textsc{cofat-n} & 1.55 & 1.57 & 1.15 & 1.11 & 2.62 & 1.60 & 0.88 & 1.42 & 1.15 & 0.89 & 2.28 & 1.32 \\
\textsc{cofat-s} & 4.26 & 2.36 & 3.96 & 2.51 & 3.55 & 3.33 & 4.07 & 2.26 & 3.96 & 2.42 & 3.31 & 3.20 \\
\bottomrule
\end{tabular}
}
\end{table}

\begin{table*}[t]
\centering
\footnotesize
\caption{Quantitative results for molecule target \texttt{BertzCT} (Exp. C). \textbf{Bold}~=~best in column.}
\label{tab:mol-bertz-v2}
\setlength{\tabcolsep}{2pt}
\renewcommand{\arraystretch}{0.85}
\begin{tabular*}{\linewidth}{@{\extracolsep{\fill}}lrrrrrrcrr@{}}
\toprule
& \multicolumn{3}{c}{Feasibility} & \multicolumn{4}{c}{Obedience}
& Realism & Novelty \\
\cmidrule(lr){2-4}\cmidrule(lr){5-8}\cmidrule(lr){9-9}\cmidrule(lr){10-10}
Design & $\bar\rho\!\downarrow$ & $\bar\rho_c\!\downarrow$ & An.\%$\!\downarrow$ & slope$\to\!1$ & bias$\to\!0$ &
CCC$\uparrow$ & lv & valid\%\,($p_{10}/p_{90}$)$\uparrow$ & copy\%$\!\downarrow$ \\
\midrule
\textsc{ofat-rand}\citep{morris1991} & 10.9 & 10.9 & 80 & --- & --- & --- & \emph{0/5} & \emph{0/0} & --- \\
\textsc{ofat-med}\citep{small1990} & 4.5 & 4.4 & 0 & +.10 & -.10 & .16 & \emph{4/5} & \emph{2/6} & 11.2 \\
\textsc{ofat-}$\mu$\citep{hamby1994} & 4.2 & 4.1 & 0 & -.00 & -.47 & -.00 & 5/5 & 5/8 & 11.2 \\
\textsc{drop-}$c_s$\citep{lipsitch2010} & 4.1 & 4.1 & 0 & +.65 & -.24 & .87 & 5/5 & 9/6 & 13.3 \\
\textsc{freeze}\citep{saltelli2008global} & 1.7 & 1.5 & 0 & +.97 & \textbf{-.00} & \textbf{.99} & 5/5 & 91/32 & 14.4 \\
\textsc{k-means}\citep{lefusion2025} & 1.9 & 1.5 & 0 & +.90 & \textbf{+.00} & .97 & 5/5 & 89/58 & 13.7 \\
\textsc{knn}\citep{blattmann2022} & 1.0 & 0.4 & 0 & +.94 & +.13 & \textbf{.99} & 5/5 & 88/61 & 13.8 \\
\midrule
\textsc{cofat} (ours) & \textbf{0.8} & \textbf{0.0} & 0 & +.93 & +.06 & \textbf{.99} & 5/5 & \textbf{93}/63 & 15.5 \\
\textsc{cofat-n} (ours) & 1.4 & 1.1 & 0 & \textbf{+.98} & +.09 & \textbf{.99} & 5/5 & 90/\textbf{64} & 14.1 \\
\textsc{cofat-s} (ours) & 3.4 & 3.3 & 0 & +.94 & -.10 & .98 & 5/5 & 65/24 & \textbf{8.9} \\
\bottomrule
\end{tabular*}
\end{table*}

\begin{table*}[t]
\centering
\footnotesize
\caption{Quantitative results for molecule target \texttt{MolMR} (Exp. C). \textbf{Bold}~=~best in column.}
\label{tab:mol-molmr-v2}
\setlength{\tabcolsep}{2pt}
\renewcommand{\arraystretch}{0.85}
\begin{tabular*}{\linewidth}{@{\extracolsep{\fill}}lrrrrrrcrr@{}}
\toprule
& \multicolumn{3}{c}{Feasibility} & \multicolumn{4}{c}{Obedience}
& Realism & Novelty \\
\cmidrule(lr){2-4}\cmidrule(lr){5-8}\cmidrule(lr){9-9}\cmidrule(lr){10-10}
Design & $\bar\rho\!\downarrow$ & $\bar\rho_c\!\downarrow$ & An.\%$\!\downarrow$ & slope$\to\!1$ & bias$\to\!0$ &
CCC$\uparrow$ & lv & valid\%\,($p_{10}/p_{90}$)$\uparrow$ & copy\%$\!\downarrow$ \\
\midrule
\textsc{ofat-rand}\citep{morris1991} & 11.4 & 11.3 & 100 & --- & --- & --- & \emph{0/5} & \emph{0/0} & --- \\
\textsc{ofat-med}\citep{small1990} & 3.9 & 3.8 & 40 & +.56 & -.13 & .81 & \emph{4/5} & \emph{46/0} & 8.1 \\
\textsc{ofat-}$\mu$\citep{hamby1994} & 3.5 & 3.4 & 40 & +.38 & -.33 & .64 & \emph{4/5} & \emph{41/0} & 8.4 \\
\textsc{drop-}$c_s$\citep{lipsitch2010} & 3.4 & 3.4 & 40 & +.25 & -.13 & .37 & \emph{4/5} & \emph{0/39} & 8.2 \\
\textsc{freeze}\citep{saltelli2008global} & 2.7 & 2.6 & 40 & +.81 & \textbf{+.02} & .97 & 5/5 & 44/6 & \textbf{9.2} \\
\textsc{k-means}\citep{lefusion2025} & 1.7 & 1.4 & \textbf{0} & +.94 & +.12 & \textbf{.99} & 5/5 & 80/60 & 10.3 \\
\textsc{knn}\citep{blattmann2022} & 0.9 & 0.3 & \textbf{0} & +.95 & +.10 & \textbf{.99} & 5/5 & 82/63 & 12.5 \\
\midrule
\textsc{cofat} (ours) & \textbf{0.8} & \textbf{0.0} & \textbf{0} & \textbf{+.98} & +.07 & \textbf{.99} & 5/5 & 82/70 & 14.4 \\
\textsc{cofat-n} (ours) & 1.6 & 1.3 & \textbf{0} & +.95 & +.13 & \textbf{.99} & 5/5 & \textbf{91}/\textbf{76} & 15.2 \\
\textsc{cofat-s} (ours) & 3.3 & 3.2 & \textbf{0} & +.85 & +.05 & .94 & 5/5 & 49/51 & 11.0 \\
\bottomrule
\end{tabular*}
\end{table*}

\begin{table}[t]
\centering
\caption{\textbf{Molecules, Arm 2: scaffold-anchored controllability across three descriptors.}
Obedience, validity, and anchor retention are reported for \texttt{HeavyAtoms}, \texttt{BertzCT}, and \texttt{MolMR}.}
\label{tab:app-molecules-arm2}
\footnotesize
\setlength{\tabcolsep}{3pt}
\begin{tabular}{lcccccc}
\toprule
& \multicolumn{3}{c}{obedience} & realism & \multicolumn{2}{c}{anchor honoured?} \\
\cmidrule(lr){2-4}\cmidrule(lr){5-5}\cmidrule(lr){6-7}
design & slope $\to\!1$ & bias $\to\!0$ & CCC $\uparrow$ & valid \% $\uparrow$ & kept \% & grew \% \\
\midrule

\multicolumn{7}{l}{\textbf{HeavyAtoms}} \\
\multicolumn{7}{l}{\quad anchor \texttt{C1CCNCC1}} \\
\textbf{\textsc{cofat}} & +0.98 & +0.07 & \textbf{0.99} {\scriptsize[0.97,0.99]} & \textbf{29} & 100 & 98 \\
\textsc{ofat-}$\mu$\citep{hamby1994} & +1.98 & -0.26 & 0.76 {\scriptsize[0.66,0.84]} & 8 & 80 & 56 \\
\addlinespace[2pt]
\multicolumn{7}{l}{\quad anchor \texttt{c1cncnc1} \emph{(CCC indistinguishable)}} \\
\textbf{\textsc{cofat}} & +1.00 & +0.15 & 0.98 {\scriptsize[0.97,0.99]} & \textbf{79} & 100 & 100 \\
\textsc{ofat-}$\mu$\citep{hamby1994} & +1.21 & +0.06 & 0.98 {\scriptsize[0.94,1.00]} & 32 & 100 & 79 \\
\addlinespace[2pt]
\multicolumn{7}{l}{\quad anchor \texttt{C1COCCN1} \emph{(CCC indistinguishable)}} \\
\textbf{\textsc{cofat}} & +0.91 & +0.21 & 0.96 {\scriptsize[0.95,0.97]} & \textbf{60} & 100 & 100 \\
\textsc{ofat-}$\mu$\citep{hamby1994} & +1.40 & +0.07 & 0.94 {\scriptsize[0.90,0.98]} & 17 & 80 & 66 \\
\addlinespace[2pt]
\multicolumn{7}{l}{\quad anchor \texttt{c1ccccc1} \emph{(CCC indistinguishable)}} \\
\textbf{\textsc{cofat}} & +0.97 & +0.25 & 0.95 {\scriptsize[0.93,0.96]} & \textbf{71} & 100 & 100 \\
\textsc{ofat-}$\mu$\citep{hamby1994} & +1.38 & +0.19 & 0.92 {\scriptsize[0.88,0.94]} & 26 & 80 & 60 \\
\addlinespace[2pt]
\multicolumn{7}{l}{\quad anchor \texttt{c1ccc2scnc2c1} \emph{(CCC indistinguishable)}} \\
\textbf{\textsc{cofat}} & +0.85 & +0.28 & 0.92 {\scriptsize[0.90,0.93]} & \textbf{65} & 100 & 95 \\
\textsc{ofat-}$\mu$\citep{hamby1994} & +0.67 & -0.07 & 0.91 {\scriptsize[0.30,0.99]} & 23 & 100 & 73 \\

\midrule
\multicolumn{7}{l}{\textbf{BertzCT}} \\
\multicolumn{7}{l}{\quad anchor \texttt{C1CCNCC1}} \\
\textbf{\textsc{cofat}} & +0.82 & -0.16 & \textbf{0.92} {\scriptsize[0.88,0.95]} & \textbf{26} & 100 & 99 \\
\textsc{ofat-}$\mu$\citep{hamby1994} & -0.05 & -0.88 & -0.05 {\scriptsize[-0.21,0.12]} & 16 & 100 & 93 \\
\addlinespace[2pt]
\multicolumn{7}{l}{\quad anchor \texttt{c1cncnc1}} \\
\textbf{\textsc{cofat}} & +0.89 & +0.01 & \textbf{0.98} {\scriptsize[0.98,0.99]} & \textbf{84} & 100 & 100 \\
\textsc{ofat-}$\mu$\citep{hamby1994} & +0.17 & -0.55 & 0.20 {\scriptsize[0.06,0.35]} & 45 & 100 & 95 \\
\addlinespace[2pt]
\multicolumn{7}{l}{\quad anchor \texttt{C1COCCN1}} \\
\textbf{\textsc{cofat}} & +0.90 & -0.02 & \textbf{0.98} {\scriptsize[0.97,0.99]} & \textbf{62} & 100 & 100 \\
\textsc{ofat-}$\mu$\citep{hamby1994} & -0.07 & -0.69 & -0.08 {\scriptsize[-0.30,0.17]} & 25 & 100 & 98 \\
\addlinespace[2pt]
\multicolumn{7}{l}{\quad anchor \texttt{c1ccccc1}} \\
\textbf{\textsc{cofat}} & +0.90 & +0.08 & \textbf{0.98} {\scriptsize[0.97,0.99]} & \textbf{76} & 100 & 100 \\
\textsc{ofat-}$\mu$\citep{hamby1994} & -0.04 & -0.60 & -0.05 {\scriptsize[-0.15,0.08]} & 41 & 100 & 99 \\
\addlinespace[2pt]
\multicolumn{7}{l}{\quad anchor \texttt{c1ccc2scnc2c1}} \\
\textbf{\textsc{cofat}} & +0.68 & +0.52 & \textbf{0.75} {\scriptsize[0.73,0.77]} & \textbf{58} & 100 & 96 \\
\textsc{ofat-}$\mu$\citep{hamby1994} & -0.03 & -0.25 & -0.05 {\scriptsize[-0.17,0.10]} & 35 & 100 & 87 \\

\midrule
\multicolumn{7}{l}{\textbf{MolMR}} \\
\multicolumn{7}{l}{\quad anchor \texttt{C1CCNCC1}} \\
\textbf{\textsc{cofat}} & +0.97 & +0.03 & \textbf{0.99} {\scriptsize[0.97,0.99]} & \textbf{25} & 100 & 98 \\
\textsc{ofat-}$\mu$\citep{hamby1994} & +0.40 & -0.32 & 0.58 {\scriptsize[0.35,0.75]} & 16 & 80 & 78 \\
\addlinespace[2pt]
\multicolumn{7}{l}{\quad anchor \texttt{c1cncnc1}} \\
\textbf{\textsc{cofat}} & +1.00 & +0.03 & \textbf{0.99} {\scriptsize[0.99,1.00]} & \textbf{80} & 100 & 100 \\
\textsc{ofat-}$\mu$\citep{hamby1994} & +0.33 & -0.24 & 0.58 {\scriptsize[0.46,0.68]} & 49 & 100 & 100 \\
\addlinespace[2pt]
\multicolumn{7}{l}{\quad anchor \texttt{C1COCCN1}} \\
\textbf{\textsc{cofat}} & +0.93 & +0.08 & \textbf{0.98} {\scriptsize[0.97,0.99]} & \textbf{59} & 100 & 100 \\
\textsc{ofat-}$\mu$\citep{hamby1994} & +0.36 & -0.28 & 0.61 {\scriptsize[0.44,0.75]} & 30 & 100 & 100 \\
\addlinespace[2pt]
\multicolumn{7}{l}{\quad anchor \texttt{c1ccccc1}} \\
\textbf{\textsc{cofat}} & +0.96 & +0.21 & \textbf{0.96} {\scriptsize[0.94,0.97]} & \textbf{71} & 100 & 100 \\
\textsc{ofat-}$\mu$\citep{hamby1994} & +0.47 & -0.02 & 0.73 {\scriptsize[0.62,0.81]} & 40 & 80 & 80 \\
\addlinespace[2pt]
\multicolumn{7}{l}{\quad anchor \texttt{c1ccc2scnc2c1}} \\
\textbf{\textsc{cofat}} & +0.87 & +0.43 & \textbf{0.86} {\scriptsize[0.84,0.88]} & \textbf{62} & 100 & 95 \\
\textsc{ofat-}$\mu$\citep{hamby1994} & +0.35 & +0.06 & 0.55 {\scriptsize[0.41,0.67]} & 39 & 100 & 95 \\
\bottomrule
\end{tabular}
\end{table}

\end{document}